\documentclass{article} 
\usepackage{iclr2027_conference,times}

\usepackage{amsmath,amsfonts,bm}

\def\1{\bm{1}}

\DeclareMathAlphabet{\mathsfit}{\encodingdefault}{\sfdefault}{m}{sl}
\SetMathAlphabet{\mathsfit}{bold}{\encodingdefault}{\sfdefault}{bx}{n}

\usepackage{titlesec}
\usepackage{cuted}
\usepackage{hyperref}
\hypersetup{hidelinks}
\usepackage{url}
\usepackage{graphicx}
\usepackage{subcaption}
\usepackage{colortbl}
\definecolor{resultblue}{RGB}{33,102,172}
\usepackage{tikz}
\usetikzlibrary{arrows.meta,decorations.pathreplacing}
\usepackage{placeins}
\usepackage{wrapfig}
\usepackage{flafter}
\usepackage[normalem]{ulem}
\usepackage{amsmath,amssymb,amsthm,mathtools}
\DeclareMathSizes{7.5}{7}{5}{5}
\DeclareMathSizes{8.5}{8}{6}{5}
\newtheorem{lemma}{Lemma}[section]
\usepackage{booktabs}  
\usepackage{tabularx} 
\theoremstyle{plain}
\usepackage{array}
\usepackage{xltabular}
\theoremstyle{remark}
\newcolumntype{Y}{>{\centering\arraybackslash}X}
\usepackage{booktabs}
\usepackage{capt-of}
\usepackage{longtable}
\usepackage{algorithm}
\usepackage{algpseudocode}
\usepackage{needspace}
\theoremstyle{definition}
\theoremstyle{definition}
\theoremstyle{plain}
\usepackage{soul}
\usepackage{xcolor}

\theoremstyle{plain}

\newtheorem{theorem}{Theorem}[section]
\newtheorem{corollary}[theorem]{Corollary}
\newtheorem{proposition}[theorem]{Proposition}

\theoremstyle{definition}
\newtheorem{assumption}{Assumption}[section]
\newtheorem{definition}[theorem]{Definition}

\theoremstyle{remark}
\newtheorem{remark}{Remark}

\title{Value Before Disclosure: Data Valuation\\under Local Differential Privacy}

\author{Hongyue Wang\textsuperscript{1}\qquad
        Hanfang Yang\textsuperscript{1,*}\qquad
        Yuheng Ma\textsuperscript{2,*}\\
\textsuperscript{1}School of Statistics, Renmin University of China\\
\textsuperscript{2}School of Statistics, East China Normal University\\
\texttt{\href{mailto:wanghy04@ruc.edu.cn}{wanghy04@ruc.edu.cn}, \href{mailto:hyang@ruc.edu.cn}{hyang@ruc.edu.cn}, \href{mailto:yhma@sfs.ecnu.edu.cn}{yhma@sfs.ecnu.edu.cn}}\\
\textsuperscript{*}Corresponding authors.}
\hypersetup{
  pdftitle={Value Before Disclosure: Data Valuation under Local Differential Privacy},
  pdfauthor={Hongyue Wang, Hanfang Yang, Yuheng Ma}
}

\iclrfinalcopy

\begin{document}

\maketitle
\raggedbottom
\makeatletter
\setlength{\@fptop}{0pt}
\setlength{\@fpsep}{12pt plus 2pt minus 2pt}
\setlength{\@fpbot}{0pt plus 1fil}
\makeatother

\begin{abstract}
Data privacy is a critical concern in data valuation.
Assessing a record's task-dependent value before purchase often requires access to potentially sensitive information.
We propose \textsc{PIVOTS}, a local differential privacy (LDP) framework that lets providers estimate their contributions without first disclosing their raw records.
The buyer uses one locally randomized report from each provider and validation data to construct a broadcast valuation function that each provider evaluates on its retained record to estimate its value.
 Theoretically, we establish mean-squared-error upper bounds and matching minimax lower bounds when validation data are sufficiently abundant.
We also consider settings in which some non-sensitive features remain public, developing a corresponding valuation method and providing theoretical guarantees that quantify the resulting gain in valuation accuracy brought by partial feature disclosure.
Experiments on synthetic and real-world data demonstrate accurate valuation under privacy constraints and substantial improvements in downstream task performance.

\end{abstract}

\addtocontents{toc}{\protect\setcounter{tocdepth}{-10}}

\section{Introduction}
\label{sec:introduction}

Machine learning systems draw on data from many sources, yet individual records can contribute very differently to a given task.
A useful record can improve a target model, while a redundant or corrupted one can add little or even harm it \citep{ghorbani2019data,jia2019towards}.
Data valuation measures these task-dependent contributions to guide data acquisition and compensation to data providers \citep{agarwal2019marketplace}.
In a standard data-pricing workflow, the buyer first estimates the contribution of each seller's record to its task, taking other candidate records into account, then offers a price.
Such estimation requires the buyer to acquire sufficient information from the seller.

Direct disclosure of a sensitive record allows the buyer to inspect its contents and assess its likely usefulness before making an offer, exposing the seller's private information and potentially weakening its bargaining position (Figure~\ref{fig:valuation-raw-data}).
However, without information about the candidate pool, the buyer cannot account for redundancy among records and may therefore misprice them (Figure~\ref{fig:valuation-blind-offer}).
To address the challenge of valuing data while limiting disclosure, prior work has used established privacy-preserving techniques, including differential privacy \citep{wang2023privacy, sim2023incentives} and cryptographic methods \citep{zheng2023secure, peng2025reliable}.
However, these methods either rely on a trusted central curator or require the deployment of encryption protocols.
For buyers purchasing individual records from a large, dispersed user population, these requirements may be impractical.
This motivates our research question: \emph{Can a seller estimate the value of its own record before disclosing it to any other party?}

In this work, we answer this question by proposing \textsc{PIVOTS} (\textbf{P}rovider-side pr\textbf{IV}ate valuati\textbf{O}n with \textbf{T}knn-\textbf{S}hapley), a data valuation framework that enables local data valuation with guaranteed privacy protection.
The buyer announces the task and the valuation rule.
Each provider then sends one locally randomized report that satisfy the requirement of local differential privacy (LDP).
The buyer aggregates the reports into a summary of the candidate pool, which, together with validation data, yields a function that maps each provider's retained record to an estimated value and is then broadcast to the providers.
Each provider applies the function to its retained record to estimate the record's value locally, then decides whether to transact (Figure~\ref{fig:valuation-private-choice}).

We summarize our contribution as follows:
\begin{itemize}
\item We formalize locally private data valuation as a provider-side estimation problem and propose a framework that lets providers estimate their own value before raw disclosure. We also discuss settings in which some non-sensitive features remain public (Sections~\ref{sec:setup}--\ref{sec:method}).
\item We propose \textsc{PIVOTS}, a non-interactive locally differentially private valuation method that requires only one randomized report per provider, accommodates different settings of public and private features, and enables providers to obtain reliable value estimates locally without disclosing their raw records (Section~\ref{sec:method}).
\item Under mild distributional assumptions, we derive upper bounds on the mean squared error of our valuation.
Matching minimax lower bounds show that the resulting rates are optimal for the specified reporting protocols (Section~\ref{sec:theory}).
\item We conduct experiments on synthetic and real datasets to examine theoretical error trends and evaluate value recovery, corruption detection, and downstream performance after data selection. Our method significantly outperforms naive baselines (Section~\ref{sec:experiments}).
\end{itemize}

\begin{figure}[H]
\centering
\vskip -0.05in
\renewcommand{\thesubfigure}{\Alph{subfigure}}
\begin{subfigure}[t]{.28\linewidth}
\centering
\resizebox{.8\linewidth}{!}{\input{fig/valuation-exchange-a.tex}}
\caption{Raw-data disclosure.}
\label{fig:valuation-raw-data}
\end{subfigure}\hfill
\begin{subfigure}[t]{.28\linewidth}
\centering
\resizebox{.8\linewidth}{!}{\input{fig/valuation-exchange-b.tex}}
\caption{Blind offer.}
\label{fig:valuation-blind-offer}
\end{subfigure}\hfill
\begin{subfigure}[t]{.42\linewidth}
\centering
\resizebox{.8\linewidth}{!}{\input{fig/valuation-exchange-c.tex}}
\caption{PIVOTS framework. }
\label{fig:valuation-private-choice}
\end{subfigure}
\vskip -0.05in
\caption{Examples of data valuation framework.
In (A), raw information disclosure exposes provider records before a price is known.
In (B), a blind server sends the same offer without information of the candidate data pool, where all three providers hold similar records and should therefore receive lower prices because of redundancy.
In \textsc{PIVOTS} (C), providers send locally randomized information, the server aggregates and returns a pricing rule, and each provider uses its retained record to estimate its own value locally.
}
\vskip -0.05in
\label{fig:ldp-valuation-overview}
\end{figure}

\section{Preliminaries}
\label{sec:setup}

\subsection{Data valuation}
\label{subsec:valuation-target}

Let $D=\{z_i\}_{i=1}^{N}$ denote a fixed candidate dataset held by $N$ providers, where provider $i$ holds $z_i=(x_i,y_i)\in[0,1]^d\times\{0,1\}$.
The buyer holds a validation set $D^{(\mathrm{val})}=\{z_j^{(\mathrm{val})}\}_{j=1}^{M}$ of i.i.d. samples from a distribution $Q$, independently of $D$.
Data valuation aims to assign each record $z_i$ a value reflecting its contribution to the performance of a buyer's task, as evaluated under $Q$.

Shapley-based valuation is a well-established framework for assigning values to training records \citep{ghorbani2019data,jia2019towards}.
It measures each record's contribution by averaging its marginal effect on a specified learning utility across training subsets.
This averaging captures how a record's value depends on the other available records, including redundancy and complementarity, rather than evaluating it in isolation.
Subsequent work on KNN-Shapley and TKNN-Shapley shows that Shapley values for nearest-neighbor utilities can be computed or approximated efficiently \citep{jia2019efficient,wang2023privacy}.
This tractability makes Shapley-based valuation a practical starting point for the locally private strategy developed below.

\Needspace{8\baselineskip}
\begingroup
\setlength{\abovedisplayskip}{4pt plus 2pt minus 2pt}
\setlength{\belowdisplayskip}{4pt plus 2pt minus 2pt}
\setlength{\parskip}{4pt}
\paragraph{Shapley value.}

Let $D_{-i}$ be $D$ with provider $i$'s indexed record removed, and let $|A|$ denote the number of records in $A$.
For any utility function $U$ defined on subsets of $D$, the Shapley value of provider $i$'s record is
\begin{equation}
\phi_i(D_{-i}; U) = \frac{1}{N} \sum_{k=1}^{N} \binom{N-1}{k-1}^{-1} \sum_{A\subseteq D_{-i}, |A|=k-1} \bigl[U(A\cup\{z_i\}) - U(A)\bigr].
\label{eq:shapley}
\end{equation}
In (\ref{eq:shapley}), $\binom{N-1}{k-1}^{-1}$ averages the marginal gain $U(A\cup\{z_i\})-U(A)$ over all subsets $A\subseteq D_{-i}$ of size $k-1$.
For any evaluation point $v$, let $U_v(A)$ be the utility of a training subset $A$ evaluated at $v$.
Write $\phi_i(v):=\phi_i(D_{-i};U_v)$.
The noise-free validation-sample value is $\widehat\Phi_i:=M^{-1}\sum_{j=1}^M\phi_i(z_j^{(\mathrm{val})})$.
It uses the unrandomized candidate records and is an analytical benchmark rather than a value available to the buyer.
Its population counterpart, conditional on the realized $D$, is
\begin{equation}
\Phi_i^\star = \int \phi_i(v)\, Q(dv) = \mathbb{E}_{v\sim Q}\bigl[\phi_i(v)\bigr].
\label{eq:population-shapley}
\end{equation}
Equation (\ref{eq:population-shapley}) averages over the buyer's evaluation distribution $Q$ while holding $D$ fixed.
It measures a candidate record's expected contribution to future evaluations with other candidates available.

\paragraph{KNN and TKNN-Shapley.}

Direct evaluation of (\ref{eq:shapley}) is computationally prohibitive for large $N$, as it sums over all $2^{N-1}$ subsets of $D_{-i}$.
For $k$-nearest-neighbor utilities, \citet{jia2019efficient} and \citet{wang2023knnnote} provide efficient algorithms for exact and approximate KNN-Shapley computation.
The exact algorithms sort training records by distance to each validation point and compute their values recursively.

We use TKNN-Shapley as the basis of our method because its threshold-based formulation is amenable to locally private estimation.
For each validation point, the TKNN utility evaluates a training subset using only its records within distance $\tau$ of that point \citep{wang2023privacy}.
Specifically, let $z^{(\mathrm{val})}=(x^{(\mathrm{val})},y^{(\mathrm{val})})$ be a validation point and fix a threshold $\tau>0$.
Let $\mathrm{NB}_{x^{(\mathrm{val})},\tau}(A)=\{(x,y)\in A:\|x-x^{(\mathrm{val})}\|_2\le\tau\}$ denote the records of $A$ within distance $\tau$ of $x^{(\mathrm{val})}$.
The pointwise TKNN utility is
\begin{equation}
v^{\texttt{TKNN}}_{z^{(\mathrm{val})}}(A) =
\begin{cases}
\frac{1}{2}, & |\mathrm{NB}_{x^{(\mathrm{val})},\tau}(A)|=0,\\[2mm]
\displaystyle \frac{1}{|\mathrm{NB}_{x^{(\mathrm{val})},\tau}(A)|} \sum_{(x,y)\in\mathrm{NB}_{x^{(\mathrm{val})},\tau}(A)} \mathbf{1}[y=y^{(\mathrm{val})}], & |\mathrm{NB}_{x^{(\mathrm{val})},\tau}(A)|>0.
\end{cases}
\label{eq:tknn-utility}
\end{equation}
Substituting this utility for $U_v$ in (\ref{eq:shapley}) yields the pointwise TKNN-Shapley value $\phi_i(v)$.
Given $z_i$, $\phi_i(v)$ depends on the other records only through the neighbor count and the matching-label count.
Thus, pointwise value estimation reduces to computing these two counts. 
This count-based formulation will later allow us to cast pointwise value estimation under LDP as the well-studied problem of private count estimation \citep{kairouz2016discrete,wang2017frequency,bassily2019linear}.

\subsection{Local Differential Privacy}
\label{subsec:privacy-protocol}

We now define local differential privacy, which we later use to formally establish the privacy guarantees of our reporting mechanisms.

\begin{definition}[$\alpha$-local differential privacy ($\alpha$-LDP)]
\label{def:alpha-ldp}
Let $\mathcal Z=[0,1]^d\times\{0,1\}$.
For $\alpha>0$, a randomized mechanism $\mathcal M$ is $\alpha$-LDP if, for every $z,z'\in\mathcal Z$ and every measurable output event $E$,
\begin{equation}
\Pr\{\mathcal M(z)\in E\}
\le e^\alpha\Pr\{\mathcal M(z')\in E\}.
\label{eq:alpha-ldp}
\end{equation}
\end{definition}

For any $z,z'$ and report event $E$ with positive probability, (\ref{eq:alpha-ldp}) and its reverse bound the likelihood ratio for $E$ between $e^{-\alpha}$ and $e^\alpha$.
Thus, any observed report changes the relative odds of $z$ and $z'$ by at most $e^\alpha$, giving the provider plausible deniability.
In this paper, we only consider non-interactive LDP: each provider sends one report based only on its own $z_i$, without using other providers' messages.
Sequentially interactive and fully interactive protocols are outside our scope.

The LDP guarantee above protects every component of a record, which can be stronger than needed when some features are public or not sensitive \citep{krichene2024publicfeatures,chua2024semisensitive,ma2026publicfeatures}.
To accommodate such settings, we also study \emph{semi-LDP}, which protects the label and designated private features while allowing the remaining features to be released, and investigate whether this selective protection improves data valuation accuracy.

\par\endgroup
\begin{definition}[$\alpha$-semi-LDP]
\label{def:semi-feature-ldp}
Suppose there is a publicly known split of the feature coordinates with $s\in\{0,\ldots,d\}$ private coordinates and $d-s$ public coordinates.
Write $z=(x^{\mathrm{priv}},x^{\mathrm{pub}},y)\in\mathcal Z$, where $x^{\mathrm{priv}}\in[0,1]^s$ and $x^{\mathrm{pub}}\in[0,1]^{d-s}$.
A mechanism $\mathcal M$ is $\alpha$-semi-LDP if for every $z=(x^{\mathrm{priv}},x^{\mathrm{pub}},y),z'=(x'^{\mathrm{priv}},x^{\mathrm{pub}},y')\in\mathcal Z$ and every measurable output event $E$,
\begin{equation}
\Pr\{\mathcal M(z)\in E\}
\le e^\alpha\Pr\{\mathcal M(z')\in E\}.
\label{eq:semi-feature-ldp}
\end{equation}
\end{definition}

The privacy guarantee compares report distributions as $(x^{\mathrm{priv}},y)$ varies while $x^{\mathrm{pub}}$ is held fixed and treated as public.
This definition includes Label LDP \citep{xu2023locallabel,zhao2025limits} when $s=0$ and Full LDP when $s=d$ as special cases.

\section{Methodology of PIVOTS}
\label{sec:method}

In this section, we present the methodology of \textsc{PIVOTS}.
Section~\ref{subsec:count-representation} expresses pointwise TKNN-Shapley through two counts and bounds its sensitivity to them.
Section~\ref{subsec:plugin-estimator} constructs histogram counts and estimates them from one private report per provider.
Section~\ref{subsec:reporting-mechanisms} stabilizes these estimates and forms the final valuation.
Section~\ref{subsec:buyer-privacy} discusses how to protect the buyer's validation data.

\subsection{A sample-level local-count representation}
\label{subsec:count-representation}

The exact, non-private sample value is $\widehat\Phi_i=M^{-1}\sum_{t=1}^M\phi_i(z_t^{(\mathrm{val})})$.
To compute this value, we first express the contribution at one validation point through local counts.
Fix $v=(u,r)$, with feature vector $u$ and label $r\in\{0,1\}$, and set $I_k(u)=\mathbf{1}[\|x_k-u\|_2\le\tau]$ and $R_k(u,r)=I_k(u)\mathbf{1}[y_k=r]$.
The leave-one-out neighborhood counts are $C_{-i}(u)=\sum_{k\ne i}I_k(u)$, the number of other neighbors, and $S_{-i}(u,r)=\sum_{k\ne i}R_k(u,r)$, the number of those neighbors whose labels match $r$.

To compute $\phi_i(v)$, consider $i$'s marginal gain in a uniformly random order of the providers.
Non-neighbors do not affect the TKNN utility, so $\phi_i(v)=0$ if $I_i(u)=0$.
If $I_i(u)=1$, let $\pi=(\pi_1,\ldots,\pi_{C_{-i}(u)})$ list the other neighbors in their order, and let $m$ be the number appearing before $i$.
The $C_{-i}(u)+1$ possible values of $m$ are equally likely.
When $m=0$, adding $i$ changes the utility from $1/2$ to $R_i(u,r)$, giving a marginal gain of $R_i(u,r)-1/2$.
When $m\ge1$, its marginal gain is
\[
\frac{R_i(u,r)+\sum_{\ell=1}^{m}R_{\pi_\ell}(u,r)}{m+1}
-\frac{\sum_{\ell=1}^{m}R_{\pi_\ell}(u,r)}{m}
=\frac{R_i(u,r)-m^{-1}\sum_{\ell=1}^{m}R_{\pi_\ell}(u,r)}{m+1}.
\]
For $m\ge1$, the first $m$ neighbors form a uniformly chosen subset of the $C_{-i}(u)$ other neighbors, so their expected matching-label fraction is $S_{-i}(u,r)/C_{-i}(u)$.
Averaging over $m$ gives the exact TKNN-Shapley value \citep[Theorem~13]{wang2023privacy}.
The detailed derivation is in Appendix~\ref{app:closed-form}.
Specifically, $\phi_i(v)=G(I_i(u),R_i(u,r),C_{-i}(u),S_{-i}(u,r))$, where, for feasible inputs $I\in\{0,1\}$, $R\in\{0,I\}$, and $0\le S\le C$,
\begin{equation}
G(I,R,C,S)=\begin{cases}
0, & I=0,\\[1mm]
R-1/2, & I=1,\ C=0,\\[2mm]
\displaystyle\frac{1}{C+1}\left[R-\frac12+\sum_{m=1}^{C}\frac{R-S/C}{m+1}\right], & I=1,\ C\ge1.
\end{cases}
\label{eq:count-map}
\end{equation}

Equation~(\ref{eq:count-map}) makes valuation a plug-in problem: at each validation point, $\phi_i(v)$ is obtained by inserting $I_i(u),R_i(u,r),C_{-i}(u),S_{-i}(u,r)$ into $G$.
Given the buyer's validation information, provider $i$ can compute $I_i(u)$ and $R_i(u,r)$ exactly from its retained record.
The two leave-one-out counts depend on other providers' records and must be estimated under the privacy protocol.

\begin{lemma}
\label{lem:count-stability}
Write $H_a=\sum_{\ell=1}^{a}1/\ell$. Fix $I\in\{0,1\}$ and $R\in\{0,I\}$.
We have $|G(I,R,C,S)|\le I/2$. Moreover, for nonnegative integer counts $0\le S\le C$ and $0\le S'\le C'$,
\begin{equation}
\bigl|G(I,R,C',S')-G(I,R,C,S)\bigr|
\le
\frac{2I H_{1+\min\{C,C'\}}}{(1+\min\{C,C'\})^2}
\bigl(|C'-C|+|S'-S|\bigr).
\label{eq:count-stability}
\end{equation}
\end{lemma}

Lemma~\ref{lem:count-stability} bounds the change in $G$ by the common factor $2I H_{1+\min\{C,C'\}}/(1+\min\{C,C'\})^2$ times the linear count-error term $|C'-C|+|S'-S|$, so accurate estimates of both counts give accurate pointwise values.

\Needspace{5\baselineskip}
\subsection{Histogram counts and private estimation}
\label{subsec:plugin-estimator}
In TKNN (\ref{eq:tknn-utility}), each validation point $v=(u,r)$ defines its own radius-$\tau$ neighborhood around $u$.
Privatizing the corresponding indicators separately for every query would accumulate privacy loss \citep{kroll2021density}.
Instead, a fixed histogram lets each provider send one locally private report that can be reused across queries \citep{berrett2021consistent,gyorfi2025rate,ma2024publicclassification,ma2026publicfeatures}.
We construct histogram counterparts of the exact local counts $C_{-i}(u)$ and $S_{-i}(u,r)$, then estimate them from locally private reports.
We present the method under the semi-LDP framework of Definition~\ref{def:semi-feature-ldp}, which also covers LDP as a special case.
For $s>0$, choose a histogram bandwidth $0<h\le1$ with $h^{-1}\in\mathbb N$ and partition $[0,1]^s$ into $h^{-s}$ axis-aligned cells $A_\ell^{\mathrm{priv}}$ of side length $h$, indexed by $\ell\in\{1, \ldots, h^{-s}\}$.
Assign boundary points deterministically and let $g_\ell$ be the center of cell $\ell$.
Let $\ell_k$ be the index of the cell containing $x_k^{\mathrm{priv}}$.
The cell-label histogram has count $\sum_{k=1}^N\mathbf1\{\ell_k=\ell,y_k=r\}$ for cell $\ell$ and label $r\in\{0,1\}$.
For $0<s<d$, these cell indices are combined with each record's exact public coordinates $x_k^{\mathrm{pub}}$ when answering a query.
Consider a validation point $v=(u,r)$, where $u=(u^{\mathrm{priv}},u^{\mathrm{pub}})\in\mathcal X$ and $r\in\{0,1\}$.
For $a\in[0,1]^{d-s}$, define the histogram neighborhood and its membership indicator by
\[
\mathcal N_\tau(u,a)=\bigl\{\ell:\|g_\ell-u^{\mathrm{priv}}\|_2^2+\|a-u^{\mathrm{pub}}\|_2^2\le\tau^2\bigr\},\qquad
I_{k,h}(u)=\mathbf1\{\ell_k\in\mathcal N_\tau(u,x_k^{\mathrm{pub}})\}.
\]
{For Full LDP ($s=d$), replace $u^{\mathrm{priv}}$ in
$\mathcal N_\tau(u,a)$ by its cell center on the same grid
and omit the public-coordinate term.}
In the private coordinates, $\ell_k$ locates the histogram cell and its center $g_{\ell_k}$ replaces $x_k^{\mathrm{priv}}$.
This turns neighborhood membership into a selection of fixed histogram cells, with a surrogate private-coordinate distance. 
Every point in a private cell lies within $\sqrt{s}h/2$ of its center. For Full LDP, we take $h\le\tau$. 
For $0<s<d$, we take $h\le\tau/\sqrt{s}$ so this distance error is at most $\tau/2$.
Given this neighborhood rule, let $R_{k,h}(u,r)=I_{k,h}(u)\mathbf1\{y_k=r\}$ and define the sample counts
\begin{equation}
\label{eq:histogram-statistic}
C_{-i,h}(u)=\sum_{k\ne i}I_{k,h}(u),\qquad
S_{-i,h}(u,r)=\sum_{k\ne i}R_{k,h}(u,r),
\end{equation}
which approximate $C_{-i}(u)$ and $S_{-i}(u,r)$.
Each provider sends one private report to estimate the histogram counts in \eqref{eq:histogram-statistic}.
For $s>0$, provider $k$ releases its public coordinates $x_k^{\mathrm{pub}}$ and
\begin{equation}
\widetilde W_{k,\ell,r}=\mathbf1\{\ell_k=\ell,y_k=r\}+\xi_{k,\ell,r},\qquad
\xi_{k,\ell,r}\overset{\mathrm{i.i.d.}}\sim\operatorname{Lap}(2/\alpha),
\label{eq:semi-report}
\end{equation}
for every $\ell\in[h^{-s}]$, $r\in\{0,1\}$.
For candidate $i$ and query $u$, the private versions of \eqref{eq:histogram-statistic} are
\begin{align}
\widetilde C^{\mathrm{raw}}_{-i,h}(u)
:=\sum_{k\ne i}\sum_{\ell\in\mathcal N_\tau(u,x_k^{\mathrm{pub}})}\sum_{r'=0}^1\widetilde W_{k,\ell,r'},  \quad
\widetilde S^{\mathrm{raw}}_{-i,h}(u,r)
:=\sum_{k\ne i}\sum_{\ell\in\mathcal N_\tau(u,x_k^{\mathrm{pub}})}\widetilde W_{k,\ell,r}.
\label{eq:raw-count-reconstruction}
\end{align}

We now show that these two statistics satisfy LDP. The final valuation uses only post-processing of these statistics and therefore inherits the same guarantee.

\begin{proposition}[Privacy of reconstructed counts]
\label{prop:hyb-privacy}
The mechanism in (\ref{eq:raw-count-reconstruction}) are $\alpha$-semi-LDP with respect to each provider $k\ne i$.
When no features are public ($s=d$), they are $\alpha$-LDP.
\end{proposition}

\noindent
\begin{minipage}[t]{.49\linewidth}
\vspace{0pt}
\subsection{Stabilized plug-in valuation}
\label{subsec:reporting-mechanisms}
When a neighborhood contains few or no records, privacy noise can dominate the estimated counts in (\ref{eq:raw-count-reconstruction}) and make the plug-in value unstable (Lemma~\ref{lem:count-stability}).
We apply a stabilization trick by mixing the private counts with a positive volume reference.
For a real number $t$, define $\operatorname{trunc}(t,a,b)=\min\{b,\max\{a,t\}\}$.
Define the volume-reference count $C_{\mathrm{vol}}(u):=\allowbreak{(N-1)}h^s\int_{[0,1]^{d-s}}|\mathcal N_\tau(u,a)|\,da$, which is $(N-1)$ times the volume of feature locations where a training record would be counted as a neighbor of $u$ under the histogram rule.
\end{minipage}\hfill
\begin{minipage}[t]{.482\linewidth}
\vspace{0pt}
\setlength{\intextsep}{0pt}
\begin{algorithm}[H]
\captionsetup{font=small,hypcap=false,justification=raggedright,singlelinecheck=false}
\caption{\textsc{PIVOTS} (Provider-side private valuation with TKNN-Shapley)}
\label{alg:pivot}
\fontsize{9}{9.35}\selectfont
\begin{algorithmic}[1]
\Statex \textcolor{blue!70!black}{\textbf{\# User side: private reporting}}
\For{each provider $k$}
\State Send $x_k^{\textrm{pub}}$ and the statistics in (\ref{eq:semi-report}).
\EndFor
\Statex \textcolor{red!70!black}{\textbf{\# Server side: aggregation and broadcast}}
\State Aggregate as in (\ref{eq:raw-count-reconstruction}). Broadcast these summaries and the validation set $D^{(\mathrm{val})}$.
\Statex {\textbf{\# User side: local valuation}}
\For{each provider $i$}
\State Compute $\widetilde\Phi_i$ from $z_i$, the summaries, and $D^{(\mathrm{val})}$ using (\ref{eq:population-plugin}).
\EndFor
\end{algorithmic}
\end{algorithm}
\end{minipage}\par
This quantity can be computed explicitly without privacy concerns.
Set the weight $\omega=\min\{1/4,p_-/\sqrt{(N-1)\alpha^2\tau^d h^s}\}$.
The cap $1/4$ leaves at least three quarters of the weight on the truncated private count.
The second term shrinks the reference weight as $(N-1)\alpha^2\tau^dh^s$ grows, keeping the squared mixing error at the private count-noise variance scale (Appendix~\ref{app:common-upper}).
Here $p_->0$ is a conservative public lower bound on the feature density $p_X$, as specified later in Assumption~\ref{ass:valuation-distributions}. Such a bound may be justified, for example, by prior domain knowledge.
We mix the total count and fit the label count as follows:
\begin{equation}
\begin{aligned}
\widetilde C_{-i,h}(u)&=\Bigl\lfloor(1-\omega)\operatorname{trunc}\bigl(\widetilde C^{\mathrm{raw}}_{-i,h}(u),0,N-1\bigr)+\omega C_{\mathrm{vol}}(u)+1/2\Bigr\rfloor,\\
\widetilde S_{-i,h}(u,1)&=\operatorname*{arg\,min}_{a\in \{0, \ldots, \widetilde C_{-i,h}(u)\}}
\Bigl\{(a-\widetilde S^{\mathrm{raw}}_{-i,h}(u,1))^2+(\widetilde C_{-i,h}(u)-a-\widetilde S^{\mathrm{raw}}_{-i,h}(u,0))^2\Bigr\}.
\end{aligned}
\label{eq:stabilized-counts}
\end{equation}
Set $\widetilde S_{-i,h}(u,0)=\widetilde C_{-i,h}(u)-\widetilde S_{-i,h}(u,1)$.
Using these counts, provider $i$ evaluates
\begin{equation}
\widetilde\phi_i(v)=G(I_{i,h}(u),R_{i,h}(u,r),\widetilde C_{-i,h}(u),\widetilde S_{-i,h}(u,r)),\qquad
\widetilde\Phi_i=M^{-1}\sum_{t=1}^M\widetilde\phi_i(v_t).
\label{eq:population-plugin}
\end{equation}
The full protocol is summarized in Algorithm~\ref{alg:pivot}.

\subsection{Privacy of the Buyer Side}
\label{subsec:buyer-privacy}

The preceding protocol protects providers' records, but the validation information sent to them can reveal the buyer's data.
We discuss the alternative choice where the buyer also gets to keep its privacy.
We propose to histogramize the validation set using the same partition $\{A_\ell^{\textrm{priv}}\}$.
Depending on the buyer's privacy requirements, this histogram can be released under central DP \citep{dwork2006calibrating} or LDP \citep{berrett2021consistent}.

Specifically, let $b(u_t)$ denote the cell containing validation feature $u_t$, with center $g_{b(u_t)}$.
Define its cell-label counts by $V_{b,r}:=\sum_{t=1}^M\mathbf1\{b(u_t)=b\}\mathbf1\{r_t=r\}$.
If each validation feature is evaluated at its cell center, grouping the pointwise values in (\ref{eq:population-plugin}) by cell and label gives
\begin{equation}
\begin{aligned}
\widetilde\Phi_i^{\mathrm{val\text{-}hist}}
:=\frac1M\sum_{t=1}^M\widetilde\phi_i\bigl((g_{b(u_t)},r_t)\bigr)
=\frac1M\sum_b\sum_{r\in\{0,1\}}V_{b,r}\,\widetilde\phi_i\bigl((g_b,r)\bigr).
\end{aligned}
\label{eq:buyer-private-valuation}
\end{equation}
Here each $\widetilde\phi_i((g_b,r))$ is computed from the provider-side counts by (\ref{eq:population-plugin}).
The validation set enters this gridded valuation only through $V_{b,r}$.
If $\widetilde V_{b,r}$ is a private estimate of $V_{b,r}$, replacing each $V_{b,r}$ by $\widetilde V_{b,r}$ in (\ref{eq:buyer-private-valuation}) defines $\widetilde\Phi_i^{\mathrm{buyer}}$.
Since $|G|\le1/2$ by Lemma~\ref{lem:count-stability},
\[
\bigl|\widetilde\Phi_i^{\mathrm{buyer}}-\widetilde\Phi_i^{\mathrm{val\text{-}hist}}\bigr|
\le\frac{1}{2M}\sum_b\sum_{r\in\{0,1\}}|\widetilde V_{b,r}-V_{b,r}|.
\]
Thus, an accurate private validation histogram estimate gives an accurate valuation estimate.

\section{Theoretical Guarantees}
\label{sec:theory}

In this section, we establish theoretical guarantees for \textsc{PIVOTS}.
We first derive finite-sample mean-squared-error upper bounds.
We then give the resulting rates and matching lower bounds.
In addition, Appendix~\ref{app:auc-stability} relates valuation error to ranking AUC.

\subsection{General upper bound}
For the theoretical analysis, we take $0<\tau\le1$ and $0<\alpha\le\bar\alpha<\infty$ for fixed $\bar\alpha$, and impose the following sampling and feature-density conditions.

\begin{assumption}[\textbf{Sampling and feature densities}]
\label{ass:valuation-distributions}
The candidate records are i.i.d. from $P$.
The feature marginals of $P$ and $Q$ have densities $p_X$ and $q_X$ on $[0,1]^d$ satisfying $0<p_-\le p_X(x)\le p_+<\infty$ and $0\le q_X(x)\le q_+<\infty$ a.e.
Write $\mathcal P$ and $\mathcal Q$ for the corresponding distribution classes.
\end{assumption}

\Needspace{10\baselineskip}
For the realized-pool target $\Phi_i^\star$ in (\ref{eq:population-shapley}), we consider the conditional mean-squared error
\[
\mathcal R_i:=\mathbb E\bigl[(\widetilde\Phi_i-\Phi_i^\star)^2\mid z_i\bigr].
\]
The expectation averages over the other candidate records, private noise, and the validation samples.
Let $L_N=\log(e+N\tau^d)$. The following theorem bounds this risk.
\begin{theorem}
\label{thm:common-upper}
Under Assumption~\ref{ass:valuation-distributions}, for $N\ge2$ and $M\ge1$, Algorithm \ref{alg:pivot} satisfies
\begin{equation}
\begin{aligned}
\mathcal R_i\lesssim{}\frac{L_N^2}{N^2}\Biggl[\frac1{N\alpha^2\tau^dh^s}
+\frac1{M\tau^d}
+\begin{cases}
0, & s = 0,\\[2pt]
\displaystyle\left(\frac h\tau\right)^2+\frac{h}{N\tau^{d+1}},
& s>0.
\end{cases}\Biggr]
+\left(\tau^{2d}+\frac{\tau^d}{M}\right)e^{-cN\tau^d}.
\end{aligned}
\label{eq:common-upper}
\end{equation}
\end{theorem}
The upper bound has four terms.
The first two terms in (\ref{eq:common-upper}) apply in all privacy notions. The \emph{private-count error} $1/(N\alpha^2\tau^dh^s)$ captures privacy noise and stabilization.
The \emph{validation-sampling error} $1/(M\tau^d)$ comes from averaging over $M$ validation points when only an $O(\tau^d)$ fraction can be neighbors of provider $i$.
When $s>0$, replacing private features by cell centers shifts neighborhoods by order $h$, giving the squared \emph{grid bias} $(h/\tau)^2$.
Random training records crossing the shifted boundary contribute the \emph{boundary fluctuation} $h/(N\tau^{d+1})$. When $s=0$, all features are public, so no feature discretization is needed, and neither of these two terms appear.
The final remainder $(\tau^{2d}+\tau^d/M)e^{-cN\tau^d}$ arises from unusual events on the sample space and can be exponentially small when $\tau$ is not too small.

\subsection{Bandwidth selection and resulting rates}
For $s>0$, write $t=h/\tau$. The leading terms are $t^2$ and $1/(N\alpha^2\tau^{d+s}t^s)$.
Balancing them gives $t\asymp(N\alpha^2\tau^{d+s})^{-1/(s+2)}$.
This gives the best bandwidth order within the stated upper bound.
\begin{proposition}[\textbf{Rates after bandwidth optimization}]
\label{prop:optimized-rate}\label{cor:unified-rate}
Under the conditions of Theorem~\ref{thm:common-upper}, suppose $M\gtrsim N$ and $N\alpha^2\tau^{d+s}\to\infty$.
For $s>0$, choose $h=\bigl\lceil\tau^{-1}(N\alpha^2\tau^{d+s})^{1/(s+2)}\bigr\rceil^{-1}$.
For all sufficiently large $N$, Algorithm \ref{alg:pivot} satisfies
\begin{equation}
\mathcal R_i\lesssim\frac{L_N^2}{N^2}(N\alpha^2\tau^{d+s})^{-2/(s+2)}.
\label{eq:optimized-upper}
\end{equation}
\end{proposition}
The balancing condition implies $h/\tau\to0$ and $N\tau^d\to\infty$. Thus, the rare-event term becomes negligible automatically.
We next establish a matching lower bound, showing that the rate in Proposition~\ref{prop:optimized-rate} is optimal for a given $\tau$ under the specified reporting protocols.

\begin{theorem}[\textbf{Lower bound at the selected resolutions}]
\label{thm:common-lower}
Under the conditions of Proposition~\ref{prop:optimized-rate},  there exists a fixed $z_i\in(0,1)^d\times\{0,1\}$ such that, for all sufficiently large $N$,
\begin{equation}
\inf_{\widehat{\Phi}}\sup_{P\in\mathcal P,Q\in\mathcal Q}
\mathbb E_{P,Q}[(\widehat{\Phi}-\Phi_i^\star)^2\mid z_i]
\gtrsim\frac{L_N^2}{N^2}(N\alpha^2\tau^{d+s})^{-2/(s+2)}.
\label{eq:common-lower}
\end{equation}
{For $s>0$, fix the cell-label reports with independent
$\operatorname{Lap}(2/\alpha)$ noise and the regular grid
$h^{-1}=\lceil\tau^{-1}(N\alpha^2\tau^{d+s})^{1/(s+2)}\rceil$,
subject to $h\le\tau$ for Full LDP and
$h\le\tau/\sqrt{s}$ for Semi-LDP.
For $s=0$, fix binary randomized response without a grid.
The infimum is over estimators, with the reporting mechanism
and grid held fixed.}
\end{theorem}

The polynomial error decreases as $N$, $\alpha$, or $\tau$ increases: more records and larger neighborhoods improve count estimation, while a larger privacy budget reduces report noise.
For fixed $\alpha,\tau,d$ with $M\gtrsim N$, the polynomial $N$-exponent decreases from $3$ at $s=0$ (Label LDP) through $2+2/(s+2)$ for $0<s<d$ (Semi-LDP) to $2+2/(d+2)$ at $s=d$ (LDP), quantifying the cost of privatizing more feature coordinates.

The threshold also matters if the goal is a smooth nonparametric valuation functional rather than the $\tau$-TKNN-Shapley value itself.
For $v=(u,r)$, the TKNN utility in (\ref{eq:tknn-utility}) averages $\mathbf1[Y=r]$ within a radius-$\tau$ neighborhood when it is nonempty, just as a local-constant nonparametric regression estimator averages responses to estimate $P(Y=r\mid X=u)$.
Under a suitable smoothness assumption, shrinking $\tau$ can reduce this regression approximation bias, but fewer neighbors increase the leading private estimation error in (\ref{eq:optimized-upper}).
To transfer the regression approximation error to a smooth valuation target, one must bound how utility approximation affects the Shapley average over training subsets.
With such a bound, choosing $\tau$ balances squared approximation error against estimation error, with $h$ chosen conditional on $\tau$.
Although the present guarantees address only estimation of the TKNN-Shapley target at a given $\tau$, they provide a foundation for analyzing smooth valuation functionals once the approximation error is controlled.

\section{Experiments}
\label{sec:experiments}

\subsection{Simulation Study}
\label{subsec:simulation}

\paragraph{Simulation setup.}
We use the 2-dimensional model $X\sim\mathrm{Unif}([0,1]^2)$ and $Y\mid X\sim\mathrm{Bernoulli}(\tfrac12+.05\sum_{j=1}^{2}\sin(2\pi X_j))$.
Across label LDP ($s=0$), semi-LDP ($s=1$), and full LDP ($s=2$), we vary $\alpha\in\{1,2,3,4\}$ and $N\in\{2^{11},\ldots,2^{16}\}$ with $M=1024N$ and $\tau_N=N^{-1/8}$.
The validation-size experiment fixes $N=32768$ and varies $M$.
We report mean squared error (MSE) relative to the realized non-private TKNN-Shapley values, averaged over 200 outer repetitions.
Appendix~\ref{app:simulation} gives the full experiment details and additional simulation results. 

\begin{figure}[H]
\centering
\vskip -0.1in
\includegraphics[width=\linewidth]{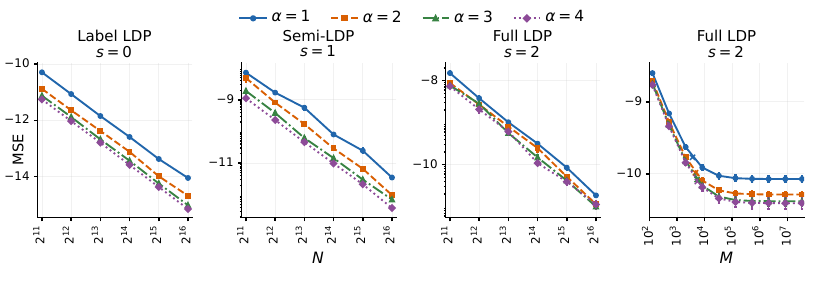}
\vskip -0.2in
\caption{\textbf{Simulation results across $\alpha$, $N$, $M$, and $s$.} Each point shows the mean MSE over 200 repetitions with $\pm1$ outer standard error bars which are visually negligible.}
\label{fig:sim-main-2d}
\vskip -0.1in
\end{figure}

\paragraph{Simulation results.}
In the first three panels of Figure~\ref{fig:sim-main-2d}, MSE falls across the entire $N$ range in every disclosure regime. At each displayed $(N,\alpha)$, label LDP has the lowest MSE, semi-LDP lies between label LDP and full LDP, and full LDP has the highest MSE.
Increasing $\alpha$ generally shifts the curves downward, although the gain is more modest under full LDP in this setting. 
The nearly straight log--log $N$ curves show polynomial-like decay and agree qualitatively with the benefit of fewer private feature coordinates in Proposition~\ref{prop:optimized-rate}.
In the rightmost panel, the $\alpha$ curves are close when $M$ is small.
Yet, as $M$ increases, they separate and flatten at $\alpha$-dependent levels. This indicates that validation sampling initially dominates, whereas further validation data have little effect once training-side error dominates, as reflected by the $1/(M\tau^d)$ term in Theorem~\ref{thm:common-upper}. 

\FloatBarrier

\subsection{Real-Data Experiments}
\label{subsec:real-data}

\paragraph{Setting and tasks.}
We evaluate private data selection and its effect on downstream prediction on nine binary-classification datasets with $25\%$ label or feature corruption under full LDP, semi-LDP, and label LDP. We compare \textsc{PIVOTS} with a naive method, LDP-KNN, which privatizes records directly before applying KNN-Shapley (Appendix~\ref{app:realdata-setup}). Both methods use the same data splits and corruption realizations.

For data selection, we measure top-$10\%$ overlap between each private ranking and its own non-private counterpart on the same corrupted pool: non-private TKNN-Shapley for PIVOTS and non-private KNN-Shapley for LDP-KNN. We also report corruption-detection AUROC using negative private values as the score, against the known corrupted index.
For downstream prediction, we select the {$\tilde\Phi_i>0$} candidate records by estimated private value and report the resulting classifier's balanced accuracy on clean test data. Table~\ref{tab:real-data-main} reports $\alpha=1$.
Appendix~\ref{app:real-data} gives the experimental protocol and full results for $\alpha\in\{1,2,3,4\}$.
\begin{table}[!ht]
\centering
\captionsetup{hypcap=false,font=footnotesize,skip=2pt}
\caption{\textbf{Real-data results at $\alpha=1$ (\%).} Both corruptions affect $25\%$ of records.
KNN denotes LDP-KNN detailed in Appendix~\ref{app:realdata-setup}. Bold marks the higher private-method mean. Pale blue with $*$ marks a significant difference in a two-sided paired Wilcoxon signed-rank test, after averaging ten privacy runs per split and applying Holm correction across datasets within each comparison (adjusted $p<.05$).}
\label{tab:real-data-main}
\captionsetup[subtable]{font=footnotesize,skip=1pt}
\begin{subtable}{\linewidth}
\centering
\caption{Recovery (own NP-ranking overlap) and detection (AUROC) under full LDP.}
\label{tab:main-recovery}\label{tab:main-detection}
{\scriptsize\setlength{\tabcolsep}{0.8pt}\renewcommand{\arraystretch}{1.05}
\begin{tabular*}{\linewidth}{@{\extracolsep{\fill}}l*{10}{r}@{}}\toprule
 & \multicolumn{5}{c}{Mislabel (25\%)} & \multicolumn{5}{c}{Feature corruption (25\%)} \\
\cmidrule(lr){2-6}\cmidrule(lr){7-11}
 & \multicolumn{2}{c}{Recovery (\%)} & \multicolumn{3}{c}{Detection AUROC (\%)} & \multicolumn{2}{c}{Recovery (\%)} & \multicolumn{3}{c}{Detection AUROC (\%)} \\
\cmidrule(lr){2-3}\cmidrule(lr){4-6}\cmidrule(lr){7-8}\cmidrule(lr){9-11}
Dataset & KNN & PIVOTS & Random & KNN & PIVOTS & KNN & PIVOTS & Random & KNN & PIVOTS \\\midrule
CODRNA & $10.69^{\phantom{*}}$ & \cellcolor{resultblue!10}$\mathbf{21.35}^{*}$ & $50.08^{\phantom{*}}$ & $62.22^{\phantom{*}}$ & \cellcolor{resultblue!10}$\mathbf{67.72}^{*}$ & $8.93^{\phantom{*}}$ & \cellcolor{resultblue!10}$\mathbf{22.81}^{*}$ & $50.13^{\phantom{*}}$ & $51.30^{\phantom{*}}$ & \cellcolor{resultblue!10}$\mathbf{62.49}^{*}$ \\
SVMG1 & $13.32^{\phantom{*}}$ & \cellcolor{resultblue!10}$\mathbf{21.76}^{*}$ & $49.85^{\phantom{*}}$ & $85.11^{\phantom{*}}$ & \cellcolor{resultblue!10}$\mathbf{91.58}^{*}$ & $1.96^{\phantom{*}}$ & \cellcolor{resultblue!10}$\mathbf{20.20}^{*}$ & $49.89^{\phantom{*}}$ & $59.35^{\phantom{*}}$ & \cellcolor{resultblue!10}$\mathbf{75.46}^{*}$ \\
MAGIC & $8.70^{\phantom{*}}$ & \cellcolor{resultblue!10}$\mathbf{19.74}^{*}$ & $50.05^{\phantom{*}}$ & $61.42^{\phantom{*}}$ & \cellcolor{resultblue!10}$\mathbf{64.47}^{*}$ & $1.61^{\phantom{*}}$ & \cellcolor{resultblue!10}$\mathbf{20.04}^{*}$ & $50.06^{\phantom{*}}$ & $42.30^{\phantom{*}}$ & \cellcolor{resultblue!10}$\mathbf{54.81}^{*}$ \\
SKIN & $14.84^{\phantom{*}}$ & $\mathbf{19.17}^{\phantom{*}}$ & $50.47^{\phantom{*}}$ & $93.67^{\phantom{*}}$ & \cellcolor{resultblue!10}$\mathbf{96.95}^{*}$ & $4.29^{\phantom{*}}$ & \cellcolor{resultblue!10}$\mathbf{14.93}^{*}$ & $49.88^{\phantom{*}}$ & $67.93^{\phantom{*}}$ & \cellcolor{resultblue!10}$\mathbf{85.03}^{*}$ \\
PHON & $17.28^{\phantom{*}}$ & \cellcolor{resultblue!10}$\mathbf{26.17}^{*}$ & $50.24^{\phantom{*}}$ & $72.69^{\phantom{*}}$ & $\mathbf{74.28}^{\phantom{*}}$ & $9.71^{\phantom{*}}$ & \cellcolor{resultblue!10}$\mathbf{20.41}^{*}$ & $49.89^{\phantom{*}}$ & $47.36^{\phantom{*}}$ & \cellcolor{resultblue!10}$\mathbf{60.53}^{*}$ \\
WATER & $4.73^{\phantom{*}}$ & \cellcolor{resultblue!10}$\mathbf{23.30}^{*}$ & $50.15^{\phantom{*}}$ & $47.75^{\phantom{*}}$ & \cellcolor{resultblue!10}$\mathbf{51.56}^{*}$ & $1.39^{\phantom{*}}$ & \cellcolor{resultblue!10}$\mathbf{25.58}^{*}$ & $50.08^{\phantom{*}}$ & $50.12^{\phantom{*}}$ & $\mathbf{50.51}^{\phantom{*}}$ \\
CALIF & $11.05^{\phantom{*}}$ & \cellcolor{resultblue!10}$\mathbf{23.30}^{*}$ & $49.92^{\phantom{*}}$ & $62.22^{\phantom{*}}$ & \cellcolor{resultblue!10}$\mathbf{67.78}^{*}$ & $5.51^{\phantom{*}}$ & \cellcolor{resultblue!10}$\mathbf{26.81}^{*}$ & $49.82^{\phantom{*}}$ & $50.24^{\phantom{*}}$ & \cellcolor{resultblue!10}$\mathbf{63.49}^{*}$ \\
HOUSE8L & $5.06^{\phantom{*}}$ & \cellcolor{resultblue!10}$\mathbf{20.61}^{*}$ & $49.85^{\phantom{*}}$ & $63.80^{\phantom{*}}$ & $\mathbf{68.24}^{\phantom{*}}$ & $0.76^{\phantom{*}}$ & \cellcolor{resultblue!10}$\mathbf{24.31}^{*}$ & $50.05^{\phantom{*}}$ & $47.50^{\phantom{*}}$ & \cellcolor{resultblue!10}$\mathbf{62.64}^{*}$ \\
PUMP & $4.72^{\phantom{*}}$ & \cellcolor{resultblue!10}$\mathbf{19.65}^{*}$ & $50.02^{\phantom{*}}$ & $81.73^{\phantom{*}}$ & $\mathbf{83.95}^{\phantom{*}}$ & $0.16^{\phantom{*}}$ & \cellcolor{resultblue!10}$\mathbf{22.45}^{*}$ & $49.95^{\phantom{*}}$ & $55.72^{\phantom{*}}$ & \cellcolor{resultblue!10}$\mathbf{77.90}^{*}$ \\
\bottomrule\end{tabular*}
\par}
\end{subtable}
\vspace{4pt}
\begin{subtable}{\linewidth}
\centering
\caption{Downstream balanced accuracy after {$\tilde\Phi_i>0$} selection under full LDP, semi-LDP, and label LDP.}
\label{tab:main-downstream}
{\scriptsize\setlength{\tabcolsep}{0.8pt}\renewcommand{\arraystretch}{1.05}
\begin{tabular*}{\linewidth}{@{\extracolsep{\fill}}l*{12}{r}@{}}\toprule
 & \multicolumn{6}{c}{Mislabel (25\%)} & \multicolumn{6}{c}{Feature corruption (25\%)} \\
\cmidrule(lr){2-7}\cmidrule(lr){8-13}
 & \multicolumn{2}{c}{Full LDP} & \multicolumn{2}{c}{Semi-LDP} & \multicolumn{2}{c}{Label LDP} & \multicolumn{2}{c}{Full LDP} & \multicolumn{2}{c}{Semi-LDP} & \multicolumn{2}{c}{Label LDP} \\
\cmidrule(lr){2-3}\cmidrule(lr){4-5}\cmidrule(lr){6-7}\cmidrule(lr){8-9}\cmidrule(lr){10-11}\cmidrule(lr){12-13}
Dataset & KNN & PIVOTS & KNN & PIVOTS & KNN & PIVOTS & KNN & PIVOTS & KNN & PIVOTS & KNN & PIVOTS \\\midrule
CODRNA & {$68.43^{\phantom{*}}$}& {\cellcolor{resultblue!10}$\mathbf{89.32}^{*}$}& {$69.69^{\phantom{*}}$}& {\cellcolor{resultblue!10}$\mathbf{89.70}^{*}$}& {$89.34^{\phantom{*}}$}& {$\mathbf{91.28}^{\phantom{*}}$}& {$76.76^{\phantom{*}}$}& {\cellcolor{resultblue!10}$\mathbf{93.92}^{*}$}& {$77.71^{\phantom{*}}$}& {\cellcolor{resultblue!10}$\mathbf{93.84}^{*}$}& {$85.41^{\phantom{*}}$}& {\cellcolor{resultblue!10}$\mathbf{93.81}^{*}$} \\
SVMG1 & {$78.90^{\phantom{*}}$}& {\cellcolor{resultblue!10}$\mathbf{94.31}^{*}$}& {$79.65^{\phantom{*}}$}& {\cellcolor{resultblue!10}$\mathbf{93.91}^{*}$}& {$93.69^{\phantom{*}}$}& {$\mathbf{93.93}^{\phantom{*}}$}& {$84.16^{\phantom{*}}$}& {\cellcolor{resultblue!10}$\mathbf{94.27}^{*}$}& {$81.36^{\phantom{*}}$}& {\cellcolor{resultblue!10}$\mathbf{94.18}^{*}$}& {$91.83^{\phantom{*}}$}& {\cellcolor{resultblue!10}$\mathbf{94.04}^{*}$} \\
MAGIC & {$66.10^{\phantom{*}}$}& {\cellcolor{resultblue!10}$\mathbf{70.47}^{*}$}& {$68.05^{\phantom{*}}$}& {$\mathbf{69.25}^{\phantom{*}}$}& {$\mathbf{75.74}^{\phantom{*}}$}& {$74.18^{\phantom{*}}$}& {$70.10^{\phantom{*}}$}& {$\mathbf{73.01}^{\phantom{*}}$}& {$71.63^{\phantom{*}}$}& {$\mathbf{72.74}^{\phantom{*}}$}& {\cellcolor{resultblue!10}$\mathbf{76.45}^{*}$}& {$74.21^{\phantom{*}}$} \\
SKIN & {$93.25^{\phantom{*}}$}& {$\mathbf{95.18}^{\phantom{*}}$}& {$94.38^{\phantom{*}}$}& {$\mathbf{95.19}^{\phantom{*}}$}& {$93.73^{\phantom{*}}$}& {$\mathbf{95.22}^{\phantom{*}}$}& {$\mathbf{95.03}^{\phantom{*}}$}& {$94.90^{\phantom{*}}$}& {$94.68^{\phantom{*}}$}& {$\mathbf{95.07}^{\phantom{*}}$}& {$91.43^{\phantom{*}}$}& {\cellcolor{resultblue!10}$\mathbf{95.13}^{*}$} \\
PHON & {$73.16^{\phantom{*}}$}& {$\mathbf{73.99}^{\phantom{*}}$}& {$71.23^{\phantom{*}}$}& {$\mathbf{73.61}^{\phantom{*}}$}& {$\mathbf{74.66}^{\phantom{*}}$}& {$74.49^{\phantom{*}}$}& {$74.23^{\phantom{*}}$}& {$\mathbf{74.51}^{\phantom{*}}$}& {$73.00^{\phantom{*}}$}& {$\mathbf{74.47}^{\phantom{*}}$}& {$74.69^{\phantom{*}}$}& {$\mathbf{74.94}^{\phantom{*}}$} \\
WATER & {$50.31^{\phantom{*}}$}& {$\mathbf{50.50}^{\phantom{*}}$}& {$50.47^{\phantom{*}}$}& {$\mathbf{51.06}^{\phantom{*}}$}& {$50.15^{\phantom{*}}$}& {$\mathbf{50.68}^{\phantom{*}}$}& {$\mathbf{50.56}^{\phantom{*}}$}& {$50.53^{\phantom{*}}$}& {$\mathbf{50.78}^{\phantom{*}}$}& {$50.77^{\phantom{*}}$}& {$50.07^{\phantom{*}}$}& {$\mathbf{50.38}^{\phantom{*}}$} \\
CALIF & {$68.29^{\phantom{*}}$}& {\cellcolor{resultblue!10}$\mathbf{78.59}^{*}$}& {$68.17^{\phantom{*}}$}& {\cellcolor{resultblue!10}$\mathbf{76.28}^{*}$}& {$\mathbf{79.91}^{\phantom{*}}$}& {$78.05^{\phantom{*}}$}& {$71.50^{\phantom{*}}$}& {\cellcolor{resultblue!10}$\mathbf{81.32}^{*}$}& {$72.87^{\phantom{*}}$}& {\cellcolor{resultblue!10}$\mathbf{80.63}^{*}$}& {$77.41^{\phantom{*}}$}& {\cellcolor{resultblue!10}$\mathbf{80.32}^{*}$} \\
HOUSE8L & {$67.55^{\phantom{*}}$}& {\cellcolor{resultblue!10}$\mathbf{75.12}^{*}$}& {$68.21^{\phantom{*}}$}& {\cellcolor{resultblue!10}$\mathbf{76.17}^{*}$}& {$78.06^{\phantom{*}}$}& {$\mathbf{78.35}^{\phantom{*}}$}& {$71.21^{\phantom{*}}$}& {\cellcolor{resultblue!10}$\mathbf{77.86}^{*}$}& {$71.57^{\phantom{*}}$}& {\cellcolor{resultblue!10}$\mathbf{78.74}^{*}$}& {$77.35^{\phantom{*}}$}& {\cellcolor{resultblue!10}$\mathbf{78.80}^{*}$} \\
PUMP & {$82.11^{\phantom{*}}$}& {\cellcolor{resultblue!10}$\mathbf{84.70}^{*}$}& {$81.45^{\phantom{*}}$}& {$\mathbf{82.22}^{\phantom{*}}$}& {$\mathbf{86.18}^{\phantom{*}}$}& {$85.42^{\phantom{*}}$}& {$84.10^{\phantom{*}}$}& {$\mathbf{85.49}^{\phantom{*}}$}& {$83.40^{\phantom{*}}$}& {$\mathbf{84.48}^{\phantom{*}}$}& {$85.39^{\phantom{*}}$}& {\cellcolor{resultblue!10}$\mathbf{85.99}^{*}$} \\
\bottomrule\end{tabular*}
\par}
\end{subtable}
\end{table}
\paragraph{Results.}
At $\alpha=1$, PIVOTS has higher mean top-$10\%$ recovery and detection AUROC than LDP-KNN on all nine datasets under full LDP for both corruption types (Table~\ref{tab:real-data-main}).
Under feature corruption, PIVOTS's top-$10\%$ recovery ranges from $14.93\%$ to $26.81\%$, significantly higher than $0.16\%$ to $9.71\%$ for LDP-KNN.
\FloatBarrier
{After selecting records with $\tilde\Phi_i>0$, PIVOTS yields higher mean balanced accuracy than LDP-KNN on all nine datasets with label corruption under both full LDP and semi-LDP. With feature corruption, it leads on seven and eight datasets, respectively}, although not every paired difference is significant after Holm correction.
Under label LDP, PIVOTS leads on {five of nine downstream datasets with label corruption and eight with feature corruption}, and LDP-KNN often has higher mislabel-detection AUROC (Appendix~\ref{app:detection}).
We attribute the difference to the different valuation rules they use---TKNN-Shapley for PIVOTS and KNN-Shapley for LDP-KNN.
Thus, these comparisons do not isolate the effect of private estimation from that of the valuation rule.
\FloatBarrier
\begingroup

\ifdefined\hypersetup
  \hypersetup{citecolor=black,linkcolor=black,urlcolor=black}
\fi
\subsection{{Ablation Study}}
\paragraph{Task.}
Privacy noise can turn positive neighborhood counts into zero estimates, distorting the resulting Shapley values.
To examine the role of joint count fitting and stabilization, we compare \textsc{PIVOTS}, direct plug-in estimation, and joint count fitting without stabilization on nine clean binary-classification datasets, using the same privacy reports, thresholds, and grids.
Across candidate-pool sizes $N$, we report MSE against exact non-private TKNN-Shapley values and the false-zero rate, namely the fraction of nonempty leave-one-out neighborhoods estimated as empty.
Due to space limitations, we show PHONEME, SVMG1, MAGIC, and SKIN under full LDP with $\alpha=1$.
Appendix~\ref{app:additional-ablation} provides the complete results under full LDP and semi-LDP for $\alpha\in\{1,2,3,4\}$.

\clearpage
\begin{figure}[H]
\centering
\includegraphics[width=\linewidth]{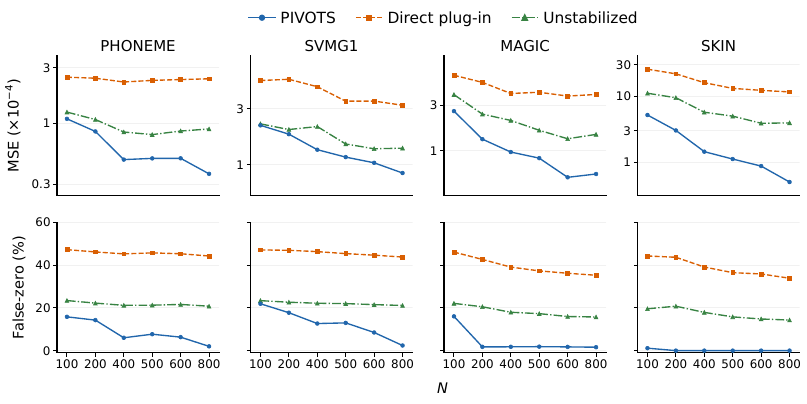}
\captionsetup{font=footnotesize,skip=3pt,labelfont+={color=black},textfont+={color=black}}
\caption{\textbf{Count-estimation ablation on clean real data under full LDP with $\alpha=1$.} Top: valuation MSE. Bottom: false-zero rate. Each point averages 12 data splits and ten privacy reports per split.}
\label{fig:realdata-count-ablation}
\end{figure}
\FloatBarrier
\paragraph{Results.}
In Figure~\ref{fig:realdata-count-ablation}, \textsc{PIVOTS} achieves the lowest mean MSE and false-zero rate across all four displayed datasets and all six candidate-pool sizes.
At $N=800$, it reduces MSE by $73.6\%$--$95.7\%$ relative to direct plug-in estimation and by $38.7\%$--$87.3\%$ relative to joint count fitting without stabilization.
Its false-zero rate is $0\%$--$2.4\%$, compared with $33.8\%$--$44.2\%$ for direct plug-in estimation and $14.3\%$--$21.1\%$ for unstabilized fitting.
Joint count fitting improves upon direct plug-in estimation, while stabilization further suppresses spurious zero counts and improves valuation accuracy.
\par
\endgroup

\section{Conclusion and Discussion}
\label{sec:conclusion}

We introduced \textsc{PIVOTS} for provider-side valuation before raw-data disclosure. Each provider sends one locally private report.
The buyer aggregates these reports into neighborhood statistics, and providers use the broadcast summary with their retained records to estimate their own values. 
The framework accommodates varying numbers of private feature coordinates, including classical LDP when all features are private and label LDP when only labels are private.

Our results show that accurate private valuation is possible: under the stated conditions, the estimation error vanishes at a rate bounded above and below for the specified reporting protocols. Simulations exhibit the predicted improvements as the provider sample size or privacy budget increases. On real data, the resulting rankings support corruption detection and value-guided selection, where PIVOTS outperforms the naive LDP-KNN baseline in most of the cases. 
Our results also quantify the benefit of public features: for fixed privacy budget, neighborhood radius, and ambient dimension, fewer private feature coordinates give a faster asymptotic valuation-error rate.

Our framework also extends privacy protection to the buyer's validation data.
If the buyer already holds a validation set, it can release a cell-label histogram under central DP without exposing individual records. Alternatively, validation participants can also submit locally private cell-label reports, so even the buyer does not see their raw data.

\section*{AI Assistance Disclosure}

In this work, we used generative AI tools to aid and polish writing, produce figures and tables, draft portions of the manuscript, and check mathematical proofs.
The authors reviewed all AI-assisted work and take responsibility for the final content, including all text, claims, proofs, and reported results produced with the aid of generative AI.

\bibliography{iclr2027_conference}
\bibliographystyle{iclr2027_conference}
\clearpage

\appendix

\addtocontents{toc}{\protect\setcounter{tocdepth}{2}}
\begingroup
\renewcommand{\contentsname}{Appendix Contents}
\tableofcontents
\endgroup
\clearpage

\section{Protocol Details and Privacy Guarantees}
\label{sec:hybrid-setup}\label{app:privacy-guarantees}

Let $D=\{z_k\}_{k=1}^N$, where $z_k=(x_k,y_k)\in[0,1]^d\times\{0,1\}$.
Fix a provider $i$ and its retained record $z_i$.
Write $x=(x^{\mathrm{priv}},x^{\mathrm{pub}})$ for a fixed, publicly known
coordinate split, with $s$ private coordinates and $d-s$ public coordinates.
Here $s=d$ gives Full LDP, $0<s<d$ gives Semi-LDP, and $s=0$
gives Label LDP. In particular, the semi-LDP construction below applies
to every integer $d\ge2$ and $1\le s\le d-1$.
The label is protected in every regime. The designated-public-feature
interpretation agrees with the model of \citet{ma2026publicfeatures}.

All preprocessing, coordinate splits, thresholds, grids, and tie rules are
deterministic public design choices fixed before reporting. All distances below are computed in the same
publicly specified coordinate system. The validation sample
$D^{(\mathrm{val})}=\{v_t\}_{t=1}^M$ is non-sensitive. Write a validation
record as $v=(u,r)$, where $u\in[0,1]^d$ and $r\in\{0,1\}$.

For a fixed threshold $\tau>0$, let
\begin{equation}
 \begin{aligned}
 I_k(u)&=\mathbf1\{\|x_k-u\|_2\le\tau\},&
 R_k(u,r)&=I_k(u)\mathbf1\{y_k=r\},\\
 C_{-i}(u)&=\sum_{k\ne i}I_k(u),&
 S_{-i}(u,r)&=\sum_{k\ne i}R_k(u,r).
 \end{aligned}
 \label{eq:hyb-exact-counts}
\end{equation}
The subscript $-i$ indicates that provider $i$ is excluded. A bar denotes the
expectation over $D_{-i}$ conditional on $z_i$; in particular,
$\overline C_{-i}(u)=(N-1)P_X(\|X-u\|_2\le\tau)$ and
$\overline S_{-i}(u,r)=(N-1)P(\|X-u\|_2\le\tau,Y=r)$.
For the algebraic bounds below, write the sum in (\ref{eq:count-map}) equivalently using $H_a=\sum_{j=1}^a j^{-1}$:
\begin{equation}
 G(I,R,C,S)=
 \begin{cases}
  R-I/2, & C=0,\\[1mm]
  \displaystyle
  \frac{RH_{C+1}-I\{(S/C)(H_{C+1}-1)+1/2\}}{C+1}, & C\ge1.
 \end{cases}
 \label{eq:hyb-G}
\end{equation}
The exact TKNN-Shapley value at $v$ is
$\phi_i(v)=G(I_i(u),R_i(u,r),C_{-i}(u),S_{-i}(u,r))$, using the empty-coalition
utility $1/2$. This is a local-count form of the TKNN-Shapley rule
\citep{wang2023privacy}. The target remains
\begin{equation}
 \Phi_i^\star=\int\phi_i(v)\,Q(dv).
 \label{eq:hyb-target}
\end{equation}
For each realized $D$, this integral averages over the validation
population only. The target is not replaced by its expectation over $D$.

\begin{assumption}[Sampling and feature densities]
\label{ass:hyb-density}
Conditional on the fixed $z_i$, the other $N-1$ records are i.i.d. from $P$.
The $M$ validation records are i.i.d. from $Q$, independently of the
training records and reporting randomness. The feature densities satisfy
\[
 0<p_-\le p_X\le p_+<\infty,\qquad 0\le q_X\le q_+<\infty
 \quad\text{a.e. on }[0,1]^d.
\]
We take $p_-\le1\le p_+$ and $q_+\ge1$, as required for the corresponding
density classes to be nonempty. No smoothness of either conditional
label distribution is assumed.
As in Assumption~\ref{ass:valuation-distributions}, denote these classes
by $\mathcal P$ and $\mathcal Q$.
\end{assumption}

The lower bound on $p_X$ makes the expected exact and approximate
neighborhood counts comparable to $(N-1)\tau^d$, including at the cube
boundary. No regularity of $P(Y=1\mid X=x)$ is needed: the geometric
approximation moves a neighborhood boundary rather than smoothing the
conditional label function.

Throughout, $d,p_-,p_+,q_+$ and $\bar\alpha<\infty$ are fixed,
$0<\alpha\le\bar\alpha$, $0<\tau\le1$, $N\ge2$, and $M\ge1$.
All implicit constants depend only on these fixed quantities.
For Full LDP assume $h^{-1}\in\mathbb N$ and $0<h\le\tau$.
For the exact-query Semi-LDP construction assume
\begin{equation}
 h^{-1}\in\mathbb N,\qquad 0<h\le\frac{\tau}{\sqrt{s}}.
 \label{eq:hyb-semi-bandwidth}
\end{equation}
This last condition is a sufficient geometric resolution condition, not a
privacy requirement or a restriction on $d$ and $s$. It guarantees
uniformly positive approximate-neighborhood volume even at the boundary.
It holds eventually for the rate-selected grid below and therefore does
not change the asymptotic exponent. Label LDP uses no grid.

\Needspace{5\baselineskip}
\subsection{Full LDP: the original full-dimensional Laplace report}

Partition $[0,1]^d$ into regular cells $A_j$ of side length $h$, with
centers $g_j$ and a deterministic boundary assignment. Let $j_k$ be the
cell of $x_k$, $b=b(u)$ the cell of $u$, and
\[
 \mathcal N_\tau(b)=\{j:\|g_j-g_b\|_2\le\tau\}.
\]
Provider $k$ sends
\begin{equation}
 \widetilde W_{k,j,r}=\mathbf1\{j_k=j,y_k=r\}+\xi_{k,j,r},
 \qquad \xi_{k,j,r}\stackrel{\mathrm{i.i.d.}}\sim
 \operatorname{Lap}(2/\alpha),\qquad r\in\{0,1\}.
 \label{eq:hyb-full-report}
\end{equation}
Every coordinate is randomized, including zero-signal coordinates.
The buyer forms $\widetilde T_{j,r}=\sum_k\widetilde W_{k,j,r}$, and provider $i$ computes
\begin{equation}
 \widetilde Y_r(u)=\sum_{j\in\mathcal N_\tau(b)}(\widetilde T_{j,r}-\widetilde W_{i,j,r}),
 \qquad I_{k,h}(u)=\mathbf1\{j_k\in\mathcal N_\tau(b)\}.
 \label{eq:hyb-full-reconstruction}
\end{equation}
Thus the Full-LDP reporting and neighborhood conventions are unchanged.

\subsection{Semi-LDP: private bins and exact public coordinates}

Partition $[0,1]^s$ into regular private cells $A_\ell^{\mathrm{priv}}$
of side $h$ and centers $g_\ell$. Let $\ell_k$ index the private cell
containing $x_k^{\mathrm{priv}}$. Provider $k$ sends its exact
$x_k^{\mathrm{pub}}$ and the vector
\begin{equation}
 \widetilde W_{k,\ell,r}
 =\mathbf1\{\ell_k=\ell,y_k=r\}+\xi_{k,\ell,r},
 \qquad \xi_{k,\ell,r}\stackrel{\mathrm{i.i.d.}}\sim
 \operatorname{Lap}(2/\alpha).
 \label{eq:hyb-semi-report}
\end{equation}
No public coordinate is binned. The validation coordinate $u$ is also
used exactly. For an exact public vector $a\in[0,1]^{d-s}$, define
\begin{equation}
 \mathcal N_\tau(u,a)=
 \left\{\ell:
   \|g_\ell-u^{\mathrm{priv}}\|_2^2
    +\|a-u^{\mathrm{pub}}\|_2^2\le\tau^2
 \right\}.
 \label{eq:hyb-mixed-neighborhood}
\end{equation}
The buyer evaluates query-specific aggregates
\begin{equation}
 \widetilde T_r(u)=\sum_{k=1}^N\sum_{\ell\in\mathcal N_\tau(u,x_k^{\mathrm{pub}})}
                  \widetilde W_{k,\ell,r}.
 \label{eq:hyb-semi-aggregate}
\end{equation}
Provider $i$ removes its entire corresponding report contribution:
\begin{align}
 \widetilde Y_r(u)
 &=\widetilde T_r(u)-\sum_{\ell\in\mathcal N_\tau(u,x_i^{\mathrm{pub}})}\widetilde W_{i,\ell,r},
 \label{eq:hyb-semi-reconstruction}\\
 I_{k,h}(u)
 &=\mathbf1\!\left\{
   \|g_{\ell_k}-u^{\mathrm{priv}}\|_2^2
   +\|x_k^{\mathrm{pub}}-u^{\mathrm{pub}}\|_2^2\le\tau^2
 \right\}.
 \label{eq:hyb-semi-indicator}
\end{align}
The latent index $\ell_k$ is used only to define the unobserved
noise-free count and the provider's own indicator. The buyer does not
observe $\ell_k$: it computes (\ref{eq:hyb-semi-aggregate}) by summing
all selected coordinates of the noisy vector.

For both feature-private regimes, write
\begin{equation}
 R_{k,h}(u,r)=I_{k,h}(u)\mathbf1\{y_k=r\},\qquad
 C_{-i,h}(u)=\sum_{k\ne i}I_{k,h}(u),\qquad
 S_{-i,h}(u,r)=\sum_{k\ne i}R_{k,h}(u,r).
 \label{eq:hyb-approx-counts}
\end{equation}
Complete self-report subtraction gives
\begin{equation}
 \mathbb E_W[\widetilde Y_r(u)\mid D]=S_{-i,h}(u,r).
 \label{eq:hyb-unbiased-counts}
\end{equation}
Removing only the true self-label, rather than the complete selected
noisy self-report, would not implement this estimator.

\Needspace{6\baselineskip}
\subsection{Label LDP: private label channels and exact neighborhoods}

Set $p_\alpha=(1+e^\alpha)^{-1}$. Independently across providers, send
$(x_k,\widetilde y_k)$, where
\begin{equation}
 \Pr(\widetilde y_k=y_k\mid z_k)=1-p_\alpha,\qquad
 \Pr(\widetilde y_k=1-y_k\mid z_k)=p_\alpha.
 \label{eq:hyb-rr}
\end{equation}
This is binary randomized response; the frequency-reconstruction principle
is standard in LDP estimation \citep{wang2017frequency}.
Define the post-processed channels
\begin{equation}
 \widetilde W_{k,1}=\frac{\widetilde y_k-p_\alpha}{1-2p_\alpha},\qquad
 \widetilde W_{k,0}=1-\widetilde W_{k,1}.
 \label{eq:hyb-rr-debias}
\end{equation}
The alternative Laplace implementation releases
\begin{equation}
 \widetilde W_{k,1}=y_k+\xi_k,\qquad \xi_k\overset{\mathrm{i.i.d.}}\sim\operatorname{Lap}(1/\alpha),
 \qquad \widetilde W_{k,0}=1-\widetilde W_{k,1}.
 \label{eq:hyb-label-laplace}
\end{equation}
Choose one of these mechanisms before reporting, and use its channels in the same reconstruction and fit below.
Do not clip the individual channels before aggregation.
For bookkeeping only, put $I_{k,h}=I_k$, $R_{k,h}=R_k$,
$C_{-i,h}=C_{-i}$, and $S_{-i,h}=S_{-i}$ in this regime; no bandwidth is used. Reconstruct
\begin{equation}
 \widetilde Y_r(u)=\sum_{k\ne i}I_k(u)\widetilde W_{k,r},\qquad
 \widetilde Y_0(u)+\widetilde Y_1(u)=C_{-i}(u).
 \label{eq:hyb-label-counts}
\end{equation}
In particular,
\begin{equation}
 \begin{aligned}
 \mathbb E_W[\widetilde Y_1(u)\mid D]&=S_{-i}(u,1),\\
 \operatorname{Var}_W(\widetilde Y_1(u)\mid D)
 &=C_{-i}(u)\begin{cases}
 e^\alpha/(e^\alpha-1)^2,&\text{randomized response},\\
 2/\alpha^2,&\text{Laplace report}.
 \end{cases}
 \end{aligned}
 \label{eq:hyb-rr-moments}
\end{equation}
The indicator and the total count are exact; only the label count is
privately reconstructed.

\subsection{Feasible fitting, stabilization, and local evaluation}

Let $B_h(u)=\{x:I_h(x,u)=1\}$ denote the approximate feature neighborhood
specified above. For $s>0$, retain the same geometric-reference idea,
but use the volume of the actual neighborhood:
\begin{equation}
 C_{\mathrm{vol}}(u)=(N-1)\operatorname{Leb}_d(B_h(u)),\qquad
 \omega=\min\left\{\frac14,
       \frac{p_-}{\sqrt{(N-1)\alpha^2\tau^dh^s}}\right\}.
 \label{eq:hyb-anchor}
\end{equation}
For Full LDP this is exactly
$C_{\mathrm{vol}}(u)=(N-1)|\mathcal N_\tau(b)|h^d$.
For Semi-LDP it is instead
\begin{align}
 C_{\mathrm{vol}}(u)
 &=(N-1)h^s\int_{[0,1]^{d-s}}|\mathcal N_\tau(u,a)|\,da
 \label{eq:hyb-semi-anchor}\\
 &=(N-1)h^s\sum_\ell
  \operatorname{Leb}_{d-s}\!\left\{a\in[0,1]^{d-s}:
    \|g_\ell-u^{\mathrm{priv}}\|_2^2+
    \|a-u^{\mathrm{pub}}\|_2^2\le\tau^2\right\}.
 \nonumber
\end{align}
This reference is deterministic at a fixed query and equals the expected
neighborhood count only under a uniform feature density.
It differs in general from the population means
$\overline C_{-i,h}(u)=\mathbb E_{D_{-i}}C_{-i,h}(u)=(N-1)P_X(B_h(u))$ and
$\overline S_{-i,h}(u,r)=\mathbb E_{D_{-i}}S_{-i,h}(u,r)=(N-1)P(X\in B_h(u),Y=r)$.
The theorem concerns this exact geometric reference, not an unspecified
numerical approximation to it.
The reference and the expected true count are both of order
$\mu=(N-1)\tau^d$, although they need not be equal under a nonuniform
feature density. Indeed, $p_-C_{\mathrm{vol}}(u)\le\overline C_{-i,h}(u)
\le p_+C_{\mathrm{vol}}(u)$. Mixing therefore introduces bias. The factor
$p_-$ makes the weight conservative for the specified density class; with
the chosen $\omega$, its contribution to mean squared count error is at most of
order $\mu/(\alpha^2h^s)$, matching the raw report-noise order in
(\ref{eq:hyb-raw-common}); see (\ref{eq:hyb-total-error}).
The same geometric reference limits the effect of rare severe
underestimation of the truncated raw total.

The raw channel $\widetilde Y_r(u)$ here equals $\widetilde S^{\mathrm{raw}}_{-i,h}(u,r)$ in the main text.
Suppress $u$ below. For $s>0$, truncate the raw total before mixing:
\begin{align}
 \widetilde C_{-i,h}
 &=\left\lfloor(1-\omega)\operatorname{trunc}(\widetilde Y_0+\widetilde Y_1,0,N-1)+\omega C_{\mathrm{vol}}+\frac12\right\rfloor,
 \label{eq:hyb-total-fit}\\
 \widetilde S_{-i,h}(1)
 &\in\underset{a\in\{0,\ldots,\widetilde C_{-i,h}\}}{\arg\min}
 \bigl[(a-\widetilde Y_1)^2+
       (\widetilde C_{-i,h}-a-\widetilde Y_0)^2\bigr],
 \qquad \widetilde S_{-i,h}(0)=\widetilde C_{-i,h}-\widetilde S_{-i,h}(1).
 \label{eq:hyb-label-fit}
\end{align}
Ties in (\ref{eq:hyb-label-fit}) use the smaller $a$.
Since both the truncated raw total and $C_{\mathrm{vol}}$ lie in $[0,N-1]$, all final counts are feasible.
For Label LDP, set $\widetilde C_{-i,h}=C_{-i}$ and apply only
(\ref{eq:hyb-label-fit}). Its objective is twice
$(a-\widetilde Y_1)^2$, since the two raw channels sum to $C_{-i}$.
There is no total-count mixing in this regime.

Each provider locally evaluates
\begin{equation}
 \widetilde\phi_i(u,r)
 =G\bigl(I_{i,h}(u),R_{i,h}(u,r),\widetilde C_{-i,h}(u),\widetilde S_{-i,h}(u,r)\bigr),
 \qquad
 \widetilde\Phi_i=\frac1M\sum_{t=1}^M\widetilde\phi_i(v_t).
 \label{eq:hyb-estimator}
\end{equation}
The $C=0$ branch of $G$ is always used when needed; no query is discarded.

\paragraph{Broadcast and information boundary.}
Under Full LDP the original training aggregate and validation histogram
suffice. Under Semi-LDP the buyer instead broadcasts each
non-sensitive validation record $(u,r)$ and its query aggregates
$(\widetilde T_0(u),\widetilde T_1(u))$; each provider performs
(\ref{eq:hyb-semi-reconstruction}) locally. Under Label LDP the buyer
broadcasts $(u,r)$, $\sum_k I_k(u)$, and $\sum_k I_k(u)\widetilde W_{k,1}$.
Provider $i$ subtracts $I_i(u)$ and $I_i(u)\widetilde W_{i,1}$, respectively.
A coarse validation histogram alone does not implement exact-query
Semi-LDP or Label evaluation. The same once-generated reports are
reused for all queries.
The modified query broadcasts do not claim the original grid-histogram
communication cost or a constant communication cost.

\begin{proof}[Proof of Proposition~\ref{prop:hyb-privacy}]
For $s>0$, the unnoised cell--label report is one-hot. Two such vectors with the same public features have $\ell_1$ distance at most $2$, so adding independent $\operatorname{Lap}(2/\alpha)$ noise to every coordinate gives a report-density ratio at most $e^\alpha$. This includes the Full-LDP endpoint $s=d$, where there are no public features. For fixed $i$ and $k\ne i$, the entire collection of reconstructed counts is a post-processing of $k$'s report and the other providers' independent reports, using only public design and non-sensitive validation queries. It therefore inherits the same bound, without additional privacy loss across queries. For the Label-LDP endpoint $s=0$, binary randomized response has likelihood ratio at most $e^\alpha$; the alternative Laplace label channel has sensitivity $1$ and the same bound. Conditional on $z_i$, the local valuation $\widetilde\Phi_i$ also inherits the bound with respect to each $k\ne i$ by post-processing.
\end{proof}

The valuation uses $z_i$ without randomization and stays local to provider $i$; releasing it does not, by this proposition alone, protect $i$'s own record.

\section{Local-count representation and stability}
\label{sec:hyb-stability}\label{app:tknn}\label{app:closed-form}\label{app:count-stability}

\begin{lemma}[Representation and count stability]
\label{lem:hyb-stability}
The exact TKNN-Shapley value is given by (\ref{eq:hyb-G}).
For $I\in\{0,1\}$, $R\in\{0,I\}$ and feasible nonnegative integer counts,
\begin{align}
 |G(I,R,C,S)|
 &\le I\frac{H_{C+1}-1/2}{C+1}\le\frac I2,
 \label{eq:hyb-amplitude}\\
 |G(I,R,C',S')-G(I,R,C,S)|
 &\le\frac{2I H_{1+\min\{C,C'\}}}{(1+\min\{C,C'\})^2}
       (|C'-C|+|S'-S|).
 \label{eq:hyb-count-stability}
\end{align}
\end{lemma}
\begin{proof}
A non-neighbor is a dummy player. Restricting a uniformly random player
permutation to provider $i$ and its $C_{-i}(u)$ other threshold neighbors gives a
uniform permutation of these $C_{-i}(u)+1$ players. If $I_i(u)=0$ the value is zero.
If $I_i(u)=1$, provider $i$ is equally likely to occupy any of the
$C_{-i}(u)+1$ positions. With no preceding neighbor, the marginal contribution is
$R_i(u,r)-1/2$. With $m\ge1$ preceding neighbors, their expected fraction of
matching labels is $S_{-i}(u,r)/C_{-i}(u)$, so the expected marginal is
$(R_i(u,r)-S_{-i}(u,r)/C_{-i}(u))/(m+1)$. Consequently, when $C_{-i}(u)\ge1$,
\[
 \phi_i(v)=\frac1{C_{-i}(u)+1}\left[R_i(u,r)-\frac12+
       \left(R_i(u,r)-\frac{S_{-i}(u,r)}{C_{-i}(u)}\right)
       \sum_{m=1}^{C_{-i}(u)}\frac1{m+1}\right],
\]
which is (\ref{eq:hyb-G}); $C_{-i}(u)=0$ gives the other branch.
In the remaining algebra, $C,S$ denote generic inputs of $G$.

The case $I=0$ is immediate. For $I=1$, maximize the absolute value of
(\ref{eq:hyb-G}) over $R\in\{0,1\}$ and $S\in[0,C]$ to obtain the first
inequality in (\ref{eq:hyb-amplitude}). The second follows from
$H_{C+1}-1\le C/2$.
For $C\ge1$,
\begin{align*}
 G(I,R,C,S+1)-G(I,R,C,S)
 &=-I\frac{H_{C+1}-1}{C(C+1)},\\
 G(I,R,C+1,S)-G(I,R,C,S)
 &=-\frac{G(I,R,C,S)}{C+2}
   +\frac{R-IS/(C+1)}{(C+2)^2}
   +\frac{IS(H_{C+1}-1)}{C(C+1)(C+2)}.
\end{align*}
The first increment has magnitude at most $IH_{C+1}/(C+1)^2$ because
$H_{C+1}\le C+1$. Using (\ref{eq:hyb-amplitude}), $S\le C$, and
$|R-IS/(C+1)|\le I$ bounds the second increment by
\[
 \frac{I(2H_{C+1}-1)}{(C+1)(C+2)}+\frac I{(C+2)^2}
 \le\frac{2IH_{C+1}}{(C+1)^2}.
\]
At $C=0$, necessarily $S=0$, and the increment to $(1,0)$ is $(I-R)/4$,
which also satisfies this bound.
If $C\le C'$, first increase $C$ to $C'$ while holding $S$ fixed, then
move $S$ to $S'$ at total $C'$. Every intermediate state is feasible.
The sequence $H_{a+1}/(a+1)^2$ is decreasing, so telescoping proves
(\ref{eq:hyb-count-stability}). Exchange the two pairs when $C>C'$.
\end{proof}

\section{Detailed Statistical Guarantees and Proofs}
\label{sec:hyb-guarantees}\label{app:statistical-proofs}

Write $L_N=\log(e+N\tau^d)$ and
$\mathcal R_i=\mathbb E[(\widetilde\Phi_i-\Phi_i^\star)^2\mid z_i]$.
The expectation includes the other training records, reports, and validation
sample. It does not average the training dataset out of the target.

\begin{theorem}[Upper bounds for the specified reports]
\label{thm:hyb-upper}
Under Assumption~\ref{ass:hyb-density},
the Full LDP and Semi-LDP estimators, with $s>0$, satisfy
\begin{equation}
 \mathcal R_i\lesssim\frac{L_N^2}{N^2}
 \left[\left(\frac h\tau\right)^2+\frac{h}{N\tau^{d+1}}
       +\frac1{N\alpha^2\tau^dh^s}+\frac1{M\tau^d}\right]
 +\left(\tau^{2d}+\frac{\tau^d}{M}\right)e^{-cN\tau^d}.
 \label{eq:hyb-upper-feature}
\end{equation}
The exact-neighborhood Label estimator, using either randomized response or the Laplace label report, satisfies
\begin{equation}
 \mathcal R_i\lesssim\frac{L_N^2}{N^2}
 \left[\frac1{N\alpha^2\tau^d}+\frac1{M\tau^d}\right]
 +\left(\tau^{2d}+\frac{\tau^d}{M}\right)e^{-cN\tau^d}.
 \label{eq:hyb-upper-label}
\end{equation}
No discretization term appears for Label LDP. The constant $c>0$ has only the allowed dependence.
\end{theorem}

\begin{corollary}[Rates at the selected resolutions]
\label{cor:hyb-rates}
Under the conditions of Theorem~\ref{thm:hyb-upper}, suppose $M\gtrsim N$
and $N\alpha^2\tau^{d+s}\to\infty$.
All conclusions hold for sufficiently large $N$. For $s>0$, choose
\[
 h_0=\tau(N\alpha^2\tau^{d+s})^{-1/(s+2)},\qquad
 h=1/\lceil h_0^{-1}\rceil.
\]
Label LDP has no grid. Then
\begin{equation}
 \mathcal R_i\lesssim\frac{L_N^2}{N^2}
       (N\alpha^2\tau^{d+s})^{-2/(s+2)}.
 \label{eq:hyb-selected-rate}
\end{equation}
In particular, Full LDP, Semi-LDP, and Label LDP correspond respectively to
\[
 \frac{L_N^2}{N^2}(N\alpha^2\tau^{2d})^{-2/(d+2)},\qquad
 \frac{L_N^2}{N^2}(N\alpha^2\tau^{d+s})^{-2/(s+2)},\qquad
 \frac{L_N^2}{N^2}(N\alpha^2\tau^d)^{-1}.
\]
\end{corollary}

\begin{theorem}[Lower bounds for the prescribed reporting experiments]
\label{thm:hyb-lower}
Fix one of the reports above and, for $s>0$, its admissible private grid.
There is a fixed $z_i\in(0,1)^d\times\{0,1\}$ such that, whenever
$(N-1)\tau^d$ exceeds a sufficiently large fixed constant, for every
$M\ge1$,
\begin{equation}
 \inf_{T}\sup_{P\in\mathcal P,\,Q\in\mathcal Q}
 \mathbb E_{P,Q}\bigl[(T-\Phi_i^\star)^2\mid z_i\bigr]
 \gtrsim\frac{L_N^2}{N^2}
       \min\left\{1,\frac1{N\alpha^2\tau^dh^s}\right\}.
 \label{eq:hyb-lower-general}
\end{equation}
Here $\mathcal P,\mathcal Q$ are the classes in
Assumption~\ref{ass:hyb-density}; when $s=0$, the notation $h^s$ means
$1$ and does not introduce a grid. The estimator may use all individual
prescribed reports, designated public features, its observed $z_i$, and
the validation sample, rather than only the buyer's aggregates.

Under the growth and resolution conditions of
Corollary~\ref{cor:hyb-rates}, the right-hand side of
(\ref{eq:hyb-lower-general}) is of order
\begin{equation}
 \frac{L_N^2}{N^2}(N\alpha^2\tau^{d+s})^{-2/(s+2)}.
 \label{eq:hyb-lower-selected}
\end{equation}
Thus the leading rates match for these specified reporting protocols at
the selected resolutions when $M\gtrsim N$. This is not a lower bound
for each finite-sample upper-bound term, including validation sampling,
and does not optimize over other reporting mechanisms or, in the
feature-private cases, other grids.
\end{theorem}

\subsection{Proof of the upper bounds}
\label{sec:hyb-upper-proof}\label{app:common-upper}

\begin{proof}[Proof of Theorem~\ref{thm:hyb-upper}]
Fix $z_i$ and suppress it from expectations. Let
\[
 \mu=(N-1)\tau^d,\qquad
 c_0=p_-\,2^{-d}d^{-d/2}.
\]
The extra $2^{-d}$ relative to the full-grid volume bound accommodates
the exact-query semi-LDP geometry. Constants denoted by $K,c>0$
may change between lines and have only the dependence stated above.
When the query $u$ is fixed, we omit it from count arguments where convenient.
Let
$\widehat\phi_{i,h}(v)=G(I_{i,h},R_{i,h},C_{-i,h},S_{-i,h}(r))$.
Under Label LDP, $\widehat\phi_{i,h}=\phi_i$ identically.

\paragraph{Step 1: Geometry, support, and boundary counts.}
Write
$B(u,t)=\{x\in[0,1]^d:\|x-u\|_2\le t\}$ and let $\upsilon_d$
be the volume of the Euclidean unit ball.
The box with coordinate half-width $\tau/\sqrt d$ centered at $u$,
intersected with the cube, is contained in $B(u,\tau)$.
Every side has length at least $\tau/\sqrt d$, so
\begin{equation}
 d^{-d/2}\tau^d\le\operatorname{Leb}_d(B(u,\tau))
                   \le\upsilon_d\tau^d.
 \label{eq:hyb-exact-volume}
\end{equation}

For Full LDP put $q=h^{-1}$ and identify cells with indices in
$\{0,\ldots,q-1\}^d$. At an index $b_j$, the number of indices within
integer distance $t$ in one coordinate is
\[
 1+\min\{t,b_j\}+\min\{t,q-1-b_j\}
 \ge\min\{q,t+1\}.
\]
It is also at most $2t+1$. Hence, with $J_b=|\mathcal N_\tau(b)|$,
\[
 \left[\min\left\{q,\left\lfloor\frac{\tau}{\sqrt d\,h}\right\rfloor+1
              \right\}\right]^d
 \le J_b\le(2\lfloor\tau/h\rfloor+1)^d.
\]
Both entries of the minimum are at least $\tau/(\sqrt d\,h)$,
and $2\lfloor\tau/h\rfloor+1\le3\tau/h$. Therefore
\begin{equation}
 d^{-d/2}\tau^d\le J_bh^d
     =\operatorname{Leb}_d(B_h(u))\le3^d\tau^d.
 \label{eq:hyb-full-volume}
\end{equation}
This argument includes boundary cells.

For Semi-LDP, replacing only $x^{\mathrm{priv}}$ by its cell
center moves the feature vector by at most $\sqrt{s}h/2$. Consequently,
\begin{equation}
 \left|\bigl\|(g_{\ell(x)},x^{\mathrm{pub}})-u\bigr\|_2
                        -\|x-u\|_2\right|\le\frac{\sqrt{s}h}{2},
 \qquad
 B(u,\tau/2)\subseteq B_h(u)\subseteq B(u,3\tau/2),
 \label{eq:hyb-semi-sandwich}
\end{equation}
where the inclusions use (\ref{eq:hyb-semi-bandwidth}).
Applying (\ref{eq:hyb-exact-volume}) to radius $\tau/2$ gives
\begin{equation}
 2^{-d}d^{-d/2}\tau^d
 \le\operatorname{Leb}_d(B_h(u))
 \le\upsilon_d(3\tau/2)^d.
 \label{eq:hyb-semi-volume}
\end{equation}
This verifies both the mixed-neighborhood mass and the revised anchor;
no public-coordinate histogram is used.

Combining the density bounds with these volume bounds yields, for all
regimes (with $B_h=B$ under Label LDP),
\begin{equation}
 \begin{gathered}
 c_0\tau^d\le P_X(B(u,\tau))\le K\tau^d,\qquad
 c_0\tau^d\le P_X(B_h(u))\le K\tau^d,\\
 2^{-d}d^{-d/2}\mu\le C_{\mathrm{vol}}(u)\le K\mu\quad(s>0).
 \end{gathered}
 \label{eq:hyb-mass}
\end{equation}

For Full LDP the two endpoint displacements change the distance by at
most $\sqrt d\,h$; for Semi-LDP use
(\ref{eq:hyb-semi-sandwich}). Thus in either feature-private regime,
\[
 B_h(u)\mathbin\triangle B(u,\tau)
 \subseteq A_h(u):=
 \{x\in[0,1]^d:|\|x-u\|_2-\tau|\le\sqrt d\,h\}.
\]
Writing $a_+=\max\{a,0\}$, polar integration and $h\le\tau$ give
\begin{align}
 \operatorname{Leb}_d(A_h(u))
 &\le\upsilon_d\bigl[(\tau+\sqrt d\,h)^d-(\tau-\sqrt d\,h)_+^d\bigr]
 \nonumber\\
 &\le 2d^{3/2}\upsilon_d h(\tau+\sqrt d\,h)^{d-1}
 \lesssim\tau^{d-1}h.
 \label{eq:hyb-shell}
\end{align}
Keeping $x_i$ fixed and varying the validation location gives
\begin{equation}
 Q_X(I_i+I_{i,h}>0)\lesssim\tau^d,\qquad
 Q_X(I_i\ne I_{i,h})\lesssim\tau^{d-1}h\quad(s>0).
 \label{eq:hyb-support}
\end{equation}
For Label LDP the second probability is zero, and the first bound still
holds. These are deterministic support bounds conditional on $z_i$.

For $s>0$, let $C_{-i,\partial}(u)=\sum_{k\ne i}\mathbf1\{x_k\in A_h(u)\}$.
Then $|C_{-i,h}(u)-C_{-i}(u)|\le C_{-i,\partial}(u)$ and $|S_{-i,h}(u,r)-S_{-i}(u,r)|\le C_{-i,\partial}(u)$.
This binomial variable has mean at most $K\mu h/\tau$ and variance no
larger than its mean. Hence
\begin{equation}
 \sup_{u,r}\mathbb E\bigl[(C_{-i,h}(u)-C_{-i}(u))^2+(S_{-i,h}(u,r)-S_{-i}(u,r))^2\bigr]
 \lesssim \mu\frac h\tau+\mu^2\left(\frac h\tau\right)^2.
 \label{eq:hyb-boundary-counts}
\end{equation}
Both errors are exactly zero for Label LDP.

\paragraph{Step 2: Raw-noise and stabilized-count errors.}
At a fixed $u$ let $Z_r=\widetilde Y_r(u)-S_{-i,h}(u,r)$.
Complete self-report subtraction implies
$\mathbb E_W[Z_r\mid D]=0$.
Under Full LDP the number of independent Laplace terms in each channel is
$(N-1)J_b$. Under Semi-LDP it is
\[
 K(u)=\sum_{k\ne i}|\mathcal N_\tau(u,x_k^{\mathrm{pub}})|.
\]
Use $K(u)=(N-1)J_b$ for Full LDP also. In either case
\begin{equation}
 \mathbb E_W[Z_0^2+Z_1^2\mid D]=\frac{16K(u)}{\alpha^2}.
 \label{eq:hyb-laplace-moments}
\end{equation}
For Semi-LDP, a selected private center lies in a coordinate box
of side $2\tau$, so its number is at most
$(2\tau/h+1)^s\le3^s(\tau/h)^s$.
No center can be selected unless
$\|x_k^{\mathrm{pub}}-u^{\mathrm{pub}}\|_2\le\tau$.
The public marginal density is at most $p_+$, without assuming independence
between private and public coordinates. Consequently,
\begin{align}
 \mathbb E K(u)
 &\le3^s(\tau/h)^s(N-1)
       P_X(\|X^{\mathrm{pub}}-u^{\mathrm{pub}}\|_2\le\tau)
 \nonumber\\
 &\le3^s(\tau/h)^s(N-1)p_+(2\tau)^{d-s}
 \lesssim\mu h^{-s}.
 \label{eq:hyb-semi-noise-count}
\end{align}
The Full-LDP counterpart follows from (\ref{eq:hyb-full-volume}).
For either Label mechanism, $Z_0=-Z_1$ and
\begin{equation}
 \mathbb E_W[Z_1^2\mid D]
  \le\frac{2C_{-i}(u)}{\alpha^2},
 \label{eq:hyb-rr-noise}
\end{equation}
For randomized response, $e^\alpha/(e^\alpha-1)^2=1/[4\sinh^2(\alpha/2)]\le\alpha^{-2}$; the Laplace variance is $2\alpha^{-2}$.
Thus, in all regimes,
\begin{equation}
 \sup_u\mathbb E(Z_0^2+Z_1^2)\lesssim\frac{\mu}{\alpha^2h^s},
 \label{eq:hyb-raw-common}
\end{equation}
with $h^0=1$ only as a notation convention.

For $s>0$, let $\widetilde C_{-i,h}^{\mathrm{tr}}=
\operatorname{trunc}(\widetilde Y_0+\widetilde Y_1,0,N-1)$.
Since $C_{-i,h}\in[0,N-1]$, truncation cannot increase its distance from the true count:
\begin{equation}
 |\widetilde C_{-i,h}^{\mathrm{tr}}-C_{-i,h}|
 \le|Z_0+Z_1|.
 \label{eq:hyb-trunc-error}
\end{equation}

Because $C_{-i,h}$ is an integer, nearest-integer rounding in
(\ref{eq:hyb-total-fit}) gives the deterministic inequality
\begin{equation}
 |\widetilde C_{-i,h}-C_{-i,h}|
 \le2|\widetilde C_{-i,h}^{\mathrm{tr}}-C_{-i,h}|+2\omega|C_{\mathrm{vol}}-C_{-i,h}|.
 \label{eq:hyb-mix-error}
\end{equation}
Since $C_{-i,h}$ is binomial at fixed $u$ and $C_{\mathrm{vol}}$ is deterministic,
\[
 \mathbb E(C_{\mathrm{vol}}-C_{-i,h})^2
  =\operatorname{Var}(C_{-i,h})+(C_{\mathrm{vol}}-\overline C_{-i,h})^2
  \lesssim\mu+\mu^2.
\]
This holds for nonuniform densities: both
$\operatorname{Leb}(B_h)$ and $P_X(B_h)$ are $O(\tau^d)$, and equality
between them is not required. If $\mu\ge1$, then
\begin{equation}
 \omega^2\mathbb E(C_{\mathrm{vol}}-C_{-i,h})^2
 \le\frac{p_-^2\mathbb E(C_{\mathrm{vol}}-C_{-i,h})^2}{\mu\alpha^2h^s}
 \lesssim\frac{\mu}{\alpha^2h^s},\qquad
 \sup_u\mathbb E(\widetilde C_{-i,h}-C_{-i,h})^2
 \lesssim\frac{\mu}{\alpha^2h^s}.
 \label{eq:hyb-total-error}
\end{equation}

Completing the square in (\ref{eq:hyb-label-fit}), its minimizer is a
nearest feasible integer to
\[
 S_{-i,h}(1)+\frac{\widetilde C_{-i,h}-C_{-i,h}+Z_1-Z_0}{2}.
\]
Although $S_{-i,h}(1)$ need not be feasible after the total-count fit,
$S_{-i,h}(1)\wedge\widetilde C_{-i,h}$ is feasible. Comparing with that point gives
\begin{align*}
 |\widetilde S_{-i,h}(1)-S_{-i,h}(1)|
 &\le(S_{-i,h}(1)-\widetilde C_{-i,h})_+
                 +|\widetilde C_{-i,h}-C_{-i,h}+Z_1-Z_0|\\
 &\le2|\widetilde C_{-i,h}-C_{-i,h}|+|Z_1-Z_0|,\\
 |\widetilde S_{-i,h}(0)-S_{-i,h}(0)|
 &\le3|\widetilde C_{-i,h}-C_{-i,h}|+|Z_1-Z_0|.
\end{align*}
Combining these inequalities with (\ref{eq:hyb-total-error}) gives
\begin{equation}
 \sup_{u,r}\mathbb E\bigl[(\widetilde C_{-i,h}-C_{-i,h})^2+
                         (\widetilde S_{-i,h}(r)-S_{-i,h}(r))^2\bigr]
 \lesssim\frac{\mu}{\alpha^2h^s}\qquad(s>0,\ \mu\ge1).
 \label{eq:hyb-fitted-common}
\end{equation}
For Label LDP, $\widetilde C_{-i,h}=C_{-i}$ and the noise-free sample label count $S_{-i}$ is feasible.
Nearest-feasible-integer optimality yields
$|\widetilde S_{-i,h}(1)-S_{-i}(u,1)|\le2|Z_1|$, with the same error magnitude for label
$0$. Thus the sharper bound is
\begin{equation}
 \mathbb E_W[(\widetilde S_{-i,h}(r)-S_{-i}(u,r))^2\mid D]
 \le\frac{8C_{-i}(u)}{\alpha^2}.
 \label{eq:hyb-label-fitted}
\end{equation}
This also implies the common bound with $h^0=1$.

\paragraph{Step 3: Small-count events and stabilization.}
First suppose $\mu<8/c_0$. Feasibility and
(\ref{eq:hyb-amplitude}) give
\[
 |\Phi_i^\star|\le\tfrac12 Q_X(I_i=1),\qquad
 |\widetilde\Phi_i|\le\frac1{2M}\sum_{t=1}^M I_{i,h}(u_t).
\]
The indicators in the last sum are i.i.d. conditional on $z_i$, so
(\ref{eq:hyb-support}) implies
\[
 \mathcal R_i\lesssim\tau^{2d}+\frac{\tau^d}{M}.
\]
Since $N\tau^d\le2\mu<16/c_0$, this is bounded by a fixed multiple of
$(\tau^{2d}+\tau^d/M)e^{-cN\tau^d}$ for any fixed $c>0$.
Thus both claimed bounds hold in this regime. Below assume $\mu\ge8/c_0$.

At a fixed query define
\[
 E_0(u)=\{C_{-i}(u)\ge c_0\mu/2,\ C_{-i,h}(u)\ge c_0\mu/2\},\qquad
 E(u)=E_0(u)\cap\{\widetilde C_{-i,h}(u)\ge c_0\mu/8\}.
\]
These are pointwise events, not a uniform-in-query concentration event.
The binomial lower-tail inequality and (\ref{eq:hyb-mass}) give
\begin{equation}
 \sup_u\Pr(E_0(u)^c)\le2e^{-c_0\mu/8}.
 \label{eq:hyb-true-tail}
\end{equation}
Under Label LDP, $\widetilde C_{-i,h}=C_{-i,h}=C_{-i}$, so $E=E_0$ and there is no
noise-induced total-count underestimation event.

For $s>0$, on $E_0$ we have $C_{-i,h}\ge4$.
If $Z_0+Z_1\ge-c_0\mu/8$, then $\widetilde Y_0+\widetilde Y_1\ge C_{-i,h}/2$;
truncation at $N-1$ preserves this lower bound because $C_{-i,h}\le N-1$.
Thus $\widetilde C_{-i,h}^{\mathrm{tr}}\ge C_{-i,h}/2$, and (\ref{eq:hyb-total-fit}) gives
$\widetilde C_{-i,h}\ge3C_{-i,h}/8-1/2\ge C_{-i,h}/4\ge c_0\mu/8$.
Therefore
\begin{equation}
 E_0(u)\cap E(u)^c\subseteq\{Z_0+Z_1<-c_0\mu/8\}.
 \label{eq:hyb-underestimate-event}
\end{equation}

Conditional on $D$, $Z_0+Z_1$ is a sum of $2K(u)$ independent
$\operatorname{Lap}(2/\alpha)$ variables. For $|t|\le\alpha/4$,
\[
 \log\mathbb E_W[e^{t(Z_0+Z_1)}\mid D]
 =-2K(u)\log(1-4t^2/\alpha^2)
 \le16K(u)t^2/\alpha^2.
\]
Exponential Markov inequality with
$t=\min\{\alpha^2x/(32K(u)),\alpha/4\}$ implies, if $K(u)>0$,
\begin{equation}
 \Pr_W(Z_0+Z_1\le-x\mid D)
 \le\exp\!\left[-\min\left\{
     \frac{\alpha^2x^2}{64K(u)},\frac{\alpha x}{8}\right\}\right].
 \label{eq:hyb-laplace-tail}
\end{equation}
If $K(u)=0$, the probability is zero for $x>0$.
Under Full LDP, $K(u)\le3^d\mu h^{-d}$ deterministically.
Under Semi-LDP, the number of providers with
$\|x_k^{\mathrm{pub}}-u^{\mathrm{pub}}\|_2\le\tau$ is binomial,
with mean at most $p_+2^{d-s}(N-1)\tau^{d-s}$.
For a binomial variable $L$, $\log\mathbb E e^L\le(e-1)\mathbb EL$.
Apply this inequality to that public-neighborhood count and use
(\ref{eq:hyb-semi-noise-count}) pointwise. For a sufficiently large fixed
$K$, this gives
\begin{equation}
 \Pr\{K(u)>K\mu h^{-s}\}
 \le e^{-c(N-1)\tau^{d-s}}\le e^{-c\mu}.
 \label{eq:hyb-public-tail}
\end{equation}
For Full LDP the event is empty after increasing $K$.
Using (\ref{eq:hyb-laplace-tail}) with $x=c_0\mu/8$ on the complementary
event, and $\alpha\le\bar\alpha$, proves
\begin{equation}
 \sup_u\Pr(E_0(u)\cap E(u)^c)
 \lesssim e^{-c\mu}+e^{-c\min\{\mu\alpha^2h^s,\mu\alpha\}}
 \lesssim e^{-c\mu\alpha^2h^s}.
 \label{eq:hyb-underestimate-tail}
\end{equation}

The reference provides a deterministic magnitude bound, not just a
probability bound. From (\ref{eq:hyb-total-fit}) and (\ref{eq:hyb-mass}),
\[
 1+\widetilde C_{-i,h}\ge\omega C_{\mathrm{vol}}+\frac12
       \ge\frac{1+\omega\mu}{2^{d+1}d^{d/2}}.
\]
The harmonic envelope and its monotonicity consequently give
\begin{equation}
 |\widetilde\phi_i(u,r)|
 \lesssim I_{i,h}(u)\frac{\log(e+\mu)}{\omega\mu}.
 \label{eq:hyb-stabilized-amplitude}
\end{equation}
For example, use $H_m\le1+\log m$ and the decreasing function
$(1+\log t)/t$ for $t\ge1$; when $\omega\mu\le1$, the global bound
$|\widetilde\phi_i|\le I_{i,h}/2$ already suffices.
Finally, $\omega^{-2}=\max\{16,\mu\alpha^2h^s/p_-^2\}$, so
\begin{equation}
 \omega^{-2}\sup_u\Pr(E_0(u)\cap E(u)^c)
 \lesssim\min\left\{1,\frac1{\mu\alpha^2h^s}\right\}.
 \label{eq:hyb-tail-amplitude-product}
\end{equation}
To see this, put $t=\mu\alpha^2h^s$ only for this scalar calculation:
both $\max\{16,t/p_-^2\}e^{-ct}$ and
$t\max\{16,t/p_-^2\}e^{-ct}$ are bounded on $(0,\infty)$,
with constants depending on the fixed $p_->0$.

\paragraph{Step 4: Risk decomposition and privacy contribution.}
Conditional on $D$ and the underlying once-generated reports $W$,
$\widetilde\phi_i(\cdot)$ is a fixed function. Query-specific broadcasts
merely evaluate this function; they do not fit a new function to the
validation sample. Therefore
\begin{align}
 \mathcal R_i
 &=\mathbb E\left(\int(\widetilde\phi_i-\phi_i)\,dQ\right)^2
   +\frac1M\mathbb E\operatorname{Var}_{v\sim Q}
                    (\widetilde\phi_i(v)\mid D,W)
 \nonumber\\
 &\le2\mathbb E\left(\int(\widetilde\phi_i-\widehat\phi_{i,h})\,dQ\right)^2
    +2\mathbb E\left(\int(\widehat\phi_{i,h}-\phi_i)\,dQ\right)^2
    +\frac1M\mathbb E\int\widetilde\phi_i^2\,dQ.
 \label{eq:hyb-risk-decomposition}
\end{align}
On $E(u)$, Lemma~\ref{lem:hyb-stability} gives
\begin{align}
 |\widetilde\phi_i-\widehat\phi_{i,h}|\mathbf1_E
 &\lesssim I_{i,h}\frac{\log(e+\mu)}{\mu^2}
       (|\widetilde C_{-i,h}-C_{-i,h}|+|\widetilde S_{-i,h}(r)-S_{-i,h}(r)|),
 \label{eq:hyb-good-error}\\
 |\widetilde\phi_i|\mathbf1_E
 &\lesssim I_{i,h}\frac{\log(e+\mu)}{\mu}.
 \label{eq:hyb-good-amplitude}
\end{align}
Cauchy--Schwarz over the deterministic support of $I_{i,h}$, followed by
(\ref{eq:hyb-fitted-common}) and (\ref{eq:hyb-support}), yields for $s>0$
\begin{align}
 \mathbb E\left(\int(\widetilde\phi_i-\widehat\phi_{i,h})\mathbf1_E\,dQ\right)^2
 &\lesssim\frac{\log^2(e+\mu)\tau^{2d}}{\mu^4}
                         \frac\mu{\alpha^2h^s}
 \lesssim\frac{\log^2(e+\mu)}{N^2\mu\alpha^2h^s}.
 \label{eq:hyb-good-privacy}
\end{align}
On $E_0^c$, use $|\widetilde\phi_i-\widehat\phi_{i,h}|\le I_{i,h}$ and
(\ref{eq:hyb-true-tail}), giving a contribution at most
$K\tau^{2d}e^{-c\mu}$ to the squared integral.
On $E_0\cap E^c$, the true $C_{-i,h}$ is large, so
(\ref{eq:hyb-stabilized-amplitude}) bounds the difference by
$K I_{i,h}\log(e+\mu)/(\omega\mu)$.
Cauchy--Schwarz and (\ref{eq:hyb-tail-amplitude-product}) give
\[
 \mathbb E\left(\int(\widetilde\phi_i-\widehat\phi_{i,h})
               \mathbf1_{E_0\cap E^c}\,dQ\right)^2
 \lesssim\frac{\log^2(e+\mu)}{N^2}
             \min\left\{1,\frac1{\mu\alpha^2h^s}\right\}.
\]
Splitting into the three disjoint events and using
$(a+b+c)^2\le3(a^2+b^2+c^2)$ proves
\begin{equation}
 \mathbb E\left(\int(\widetilde\phi_i-\widehat\phi_{i,h})\,dQ\right)^2
 \lesssim\frac{\log^2(e+\mu)}{N^2\mu\alpha^2h^s}
                      +\tau^{2d}e^{-c\mu}\qquad(s>0).
 \label{eq:hyb-privacy-final}
\end{equation}
For Label LDP the underestimation event is absent. Using
(\ref{eq:hyb-label-fitted}) in the same good-event calculation
instead gives
\begin{equation}
 \mathbb E\left(\int(\widetilde\phi_i-\phi_i)\,dQ\right)^2
 \lesssim\frac{\log^2(e+\mu)}{N^2\mu\alpha^2}
                      +\tau^{2d}e^{-c\mu}.
 \label{eq:hyb-label-privacy-final}
\end{equation}
No independence between errors at different validation locations is used.

\paragraph{Step 5: Discretization and validation contributions.}
For $s>0$, on $E_0$ first change the self-indicators at fixed approximate
counts, and then change the counts while holding the exact self-indicators.
Lemma~\ref{lem:hyb-stability} gives
\[
 \begin{aligned}
 |\widehat\phi_{i,h}-\phi_i|\mathbf1_{E_0}
 &\lesssim\frac{\log(e+\mu)}\mu|I_{i,h}-I_i|\\
 &\quad+I_i\frac{\log(e+\mu)}{\mu^2}
   (|C_{-i,h}(u)-C_{-i}(u)|+|S_{-i,h}(u,r)-S_{-i}(u,r)|).
 \end{aligned}
\]
The deterministic mismatch bound in (\ref{eq:hyb-support}), followed by
Cauchy--Schwarz and (\ref{eq:hyb-boundary-counts}), gives
\begin{align}
 \mathbb E\left(\int(\widehat\phi_{i,h}-\phi_i)\mathbf1_{E_0}\,dQ\right)^2
 &\lesssim\frac{\log^2(e+\mu)}{\mu^2}(\tau^{d-1}h)^2
 \nonumber\\[-1mm]
 &\quad+\frac{\log^2(e+\mu)\tau^{2d}}{\mu^4}
       \left[\mu\frac h\tau+\mu^2\left(\frac h\tau\right)^2\right]
 \nonumber\\
 &\lesssim\frac{\log^2(e+\mu)}{N^2}
       \left[\left(\frac h\tau\right)^2+\frac h{\mu\tau}\right].
 \label{eq:hyb-discretization-good}
\end{align}
This proof uses the histogram self-indicators $I_{i,h},R_{i,h}$.
If individual validation queries are available to provider $i$, replacing only these self-indicators by $I_i,R_i$ removes the first term in the pointwise bound above; the same risk upper bound follows, with no self-indicator mismatch contribution.
The histogram approximation of the leave-one-out counts remains.
On $E_0^c$, use the amplitude bound on the union of the two supports and
(\ref{eq:hyb-true-tail}). Thus the full squared discretization integral
is bounded by (\ref{eq:hyb-discretization-good}) plus
$K\tau^{2d}e^{-c\mu}$. Under Label LDP it is identically zero.

For validation variance, (\ref{eq:hyb-good-amplitude}) gives
\[
 \frac1M\mathbb E\int\widetilde\phi_i^2\mathbf1_E\,dQ
 \lesssim\frac{\log^2(e+\mu)\tau^d}{M\mu^2}.
\]
The $E_0^c$ contribution is at most $K\tau^d e^{-c\mu}/M$.
For $s>0$, (\ref{eq:hyb-stabilized-amplitude}) and
(\ref{eq:hyb-tail-amplitude-product}) bound the remaining contribution by
\[
 \frac{K\log^2(e+\mu)\tau^d}{M\mu^2}
       \min\left\{1,\frac1{\mu\alpha^2h^s}\right\}
 \le\frac{K\log^2(e+\mu)\tau^d}{M\mu^2}.
\]
For Label LDP there is no remaining event. Hence, in every regime,
\begin{equation}
 \frac1M\mathbb E\int\widetilde\phi_i^2\,dQ
 \lesssim\frac{\log^2(e+\mu)}{N^2M\tau^d}
                     +\frac{\tau^d}{M}e^{-c\mu}.
 \label{eq:hyb-validation-final}
\end{equation}
Insert these bounds into (\ref{eq:hyb-risk-decomposition}) and use
$N/2\le N-1<N$, so $\mu\asymp N\tau^d$ and
$\log(e+\mu)\asymp L_N$. This proves
(\ref{eq:hyb-upper-feature}) and (\ref{eq:hyb-upper-label}).
\end{proof}

\begin{proof}[Proof of Corollary~\ref{cor:hyb-rates}]
For $s>0$, $h_0/\tau\to0$ and $h_0/2\le h\le h_0$.
Thus the selected bandwidth eventually satisfies both the Full condition
$h\le\tau$ and the Semi condition $h\le\tau/\sqrt{s}$.
Direct substitution yields
\[
 \left(\frac h\tau\right)^2
 \asymp\frac1{N\alpha^2\tau^dh^s}
 \asymp(N\alpha^2\tau^{d+s})^{-2/(s+2)}.
\]
The boundary-fluctuation term is absorbed because
$\mu h/\tau\to\infty$. Indeed,
$N\alpha^2\tau^{d+s}\le\bar\alpha^2N\tau^d$, and therefore
$\mu h/\tau\gtrsim\mu^{1-1/(s+2)}\to\infty$.
Since $M\gtrsim N$ and $\alpha^2h^s\le\bar\alpha^2$,
\[
 \frac1{M\tau^d}\lesssim\frac1{N\tau^d}
                \lesssim\frac1{N\alpha^2\tau^dh^s}.
\]
The remaining exponential term is negligible under the stated growth
condition alone. Indeed, with $T=N\alpha^2\tau^{d+s}$ and
$\mu=(N-1)\tau^d$, we have $T\le 2\bar\alpha^2\mu$ and $\mu\to\infty$;
since $M\gtrsim N$,
\[
\left(\tau^{2d}+\frac{\tau^d}{M}\right)e^{-cN\tau^d}
\lesssim\frac{\mu^2+\mu}{N^2}e^{-c\mu}
=o\!\left(\frac{L_N^2}{N^2}T^{-2/(s+2)}\right).
\]
For Label LDP, use
$1/(M\tau^d)\lesssim\bar\alpha^2/(N\alpha^2\tau^d)$ in
(\ref{eq:hyb-upper-label}). The same remainder argument applies.
\end{proof}

\subsection{Proof of the matching lower bounds}
\label{sec:hyb-lower-proof}\label{app:common-lower}

\begin{proof}[Proof of Theorem~\ref{thm:hyb-lower}]
Fix $z_i=(x_i,1)$ with $x_i=(1/2,\ldots,1/2)$.
Let $Q_0$ have uniform features and label $1$.
Restrict $P$ to distributions with uniform features and
$Y\mid X=x\sim\operatorname{Bernoulli}(\eta(x))$, where
$1/4\le\eta(x)\le3/4$.
These distributions belong to the specified classes.
Grant the estimator exact knowledge of $Q_0$, all individual reports,
and all designated public features. A finite validation sample can be
simulated independently from $Q_0$, so a lower bound in this enlarged
experiment applies to every $M\ge1$ and to the aggregate-broadcast
implementation. Independent estimator randomization can be averaged out
under squared loss. Write $X$ for all training features and $W$ for all
reports, and retain $\mu=(N-1)\tau^d$.
The testing strategy is in the spirit of private minimax lower bounds
\citep{duchi2018minimax}; the channel calculations below are specific to
the present protocols.

\paragraph{Step 1: An exact representation of the realized target.}
For $u\in B(x_i,\tau)$ the retained record has $I_i(u)=R_i(u,1)=1$.
Using (\ref{eq:hyb-G}) and integrating gives
\begin{align}
 \Phi_i^\star(D)
 &=\int_{B(x_i,\tau)}\frac{H_{C_{-i}(u)+1}-1/2}{C_{-i}(u)+1}\,du
                  -\sum_{k\ne i}w_kY_k,
 \label{eq:hyb-target-linear}\\
 w_k
 &=\int_{B(x_i,\tau)}\mathbf1\{X_k\in B(u,\tau)\}
       \frac{H_{C_{-i}(u)+1}-1}{C_{-i}(u)(C_{-i}(u)+1)}\,du.
 \label{eq:hyb-weights}
\end{align}
Set the fraction in (\ref{eq:hyb-weights}) to zero when $C_{-i}(u)=0$.
Then the representation includes empty neighborhoods.
The weights are nonnegative and depend only on $X$, not on labels.

The ball $B(x_i,\tau/4)$ is untruncated. Its training count has mean
$\upsilon_d4^{-d}\mu$. The count in the cube-truncated ball
$B(x_i,2\tau)$ has mean at most $\upsilon_d2^d\mu$.
A binomial lower-tail bound and exponential Markov inequality at
$t=\log2$ give
\begin{align*}
 \Pr\!\left\{\sum_{k\ne i}\mathbf1\{X_k\in B(x_i,\tau/4)\}
                  <\frac{\upsilon_d}{2\cdot4^d}\mu\right\}
 &\le e^{-\upsilon_d\mu/(8\cdot4^d)},\\
 \Pr\!\left\{\sum_{k\ne i}\mathbf1\{X_k\in B(x_i,2\tau)\}
                  >2^{d+1}\upsilon_d\mu\right\}
 &\le e^{-(2\log2-1)2^d\upsilon_d\mu}.
\end{align*}
For sufficiently large $\mu$, with probability at least $1/2$ both
counts satisfy the complementary inequalities. On that event, for every
$u\in B(x_i,\tau/4)$,
\[
 B(x_i,\tau/4)\subseteq B(u,\tau)\subseteq B(x_i,2\tau),
 \qquad c_d\mu\le C_{-i}(u)\le K_d\mu.
\]
If $X_k$ also lies in the inner ball, then $\|X_k-u\|_2\le\tau/2$
throughout the inner ball. The harmonic lower bound therefore gives
\[
 w_k\gtrsim\tau^d\frac{\log(e+\mu)}{\mu^2}.
\]
There are at least $c_d\mu$ such records on the same event. Taking
expectations yields
\begin{equation}
 \mathbb E_X\sum_{k\ne i}w_k\mathbf1\{X_k\in B(x_i,\tau/4)\}
       \gtrsim\frac{\log(e+\mu)}N,\qquad
 \mathbb E_X\sum_{k\ne i}w_k^2
       \gtrsim\frac{\log^2(e+\mu)}{N^2\mu}.
 \label{eq:hyb-weight-lower}
\end{equation}

\paragraph{Step 2: Two alternatives and their report laws.}
Take
\begin{equation}
 \eta_\pm(x)=\frac12\pm\delta\mathbf1\{x\in B(x_i,\tau/4)\},
 \qquad0<\delta\le\frac14.
 \label{eq:hyb-alternatives}
\end{equation}
Let $P_\pm$ be the training distributions and
$\theta_\pm=\mathbb E_\pm\Phi_i^\star(D)$.
The label-independent term in (\ref{eq:hyb-target-linear}) cancels, so
\begin{equation}
 |\theta_+-\theta_-|
 =2\delta\mathbb E_X\sum_{k\ne i}w_k
                   \mathbf1\{X_k\in B(x_i,\tau/4)\}
 \gtrsim\delta\frac{\log(e+\mu)}N.
 \label{eq:hyb-separation}
\end{equation}
Write $\mathbb P_\pm$ for the observed laws of reports and designated
public features, to distinguish them from $P_\pm$.

\emph{Full LDP and Semi-LDP Laplace reports.}
For Semi-LDP condition on the exact public vector
$a=x^{\mathrm{pub}}$; omit this conditioning for Full LDP.
Let $\pi_{\ell,r}^\pm(a)$ be the conditional probabilities of the
private-cell--label one-hot coordinates. With $f_0$ the product density
of unshifted $\operatorname{Lap}(2/\alpha)$ noise, the conditional report
laws have densities
\[
 f_\pm(w\mid a)=f_0(w)\sum_{\ell,r}\pi_{\ell,r}^\pm(a)L_{\ell,r}(w),
 \qquad
 L_{\ell,r}(w)=\exp\!\left\{\frac\alpha2
             (|w_{\ell,r}|-|w_{\ell,r}-1|)\right\}.
\]
Under $f_0$, these likelihood ratios are independent, have mean $1$,
and lie in $[e^{-\alpha/2},e^{\alpha/2}]$.
Moreover $f_-\ge e^{-\alpha/2}f_0$ and
$\sum_{\ell,r}(\pi^+_{\ell,r}-\pi^-_{\ell,r})=0$.
The KL--chi-square bound and independence imply
\begin{align}
 \operatorname{KL}(f_+,f_-)
 &\le e^{\alpha/2}\mathbb E_{f_0}\!\left[
  \left\{\sum_{\ell,r}(\pi^+_{\ell,r}-\pi^-_{\ell,r})
                                      (L_{\ell,r}-1)\right\}^2\right]
 \nonumber\\
 &=e^{\alpha/2}\sum_{\ell,r}(\pi^+_{\ell,r}-\pi^-_{\ell,r})^2
                       \mathbb E_{f_0}(L_{\ell,r}-1)^2
 \nonumber\\
 &\le e^{\alpha/2}(e^{\alpha/2}-1)^2
                        \sum_{\ell,r}(\pi^+_{\ell,r}-\pi^-_{\ell,r})^2
 \lesssim\alpha^2\sum_{\ell,r}(\pi^+_{\ell,r}-\pi^-_{\ell,r})^2.
 \label{eq:hyb-laplace-information}
\end{align}
For each private cell let
\[
 \lambda_\ell(a)=\int_{A_\ell^{\mathrm{priv}}}
       \mathbf1\{(x^{\mathrm{priv}},a)\in B(x_i,\tau/4)\}
                     \,dx^{\mathrm{priv}}.
\]
Uniform features give
$\pi^+_{\ell,1}-\pi^-_{\ell,1}=2\delta\lambda_\ell$ and the negative
of this difference for label $0$. Since $0\le\lambda_\ell\le h^s$,
\[
 \sum_{\ell,r}(\pi^+_{\ell,r}-\pi^-_{\ell,r})^2
   =8\delta^2\sum_\ell\lambda_\ell(a)^2
   \le8\delta^2h^s\sum_\ell\lambda_\ell(a),
 \qquad
 \int\sum_\ell\lambda_\ell(a)\,da=\upsilon_d4^{-d}\tau^d.
\]
Integrate (\ref{eq:hyb-laplace-information}) over the common uniform
public-feature law and sum over the $N-1$ independent reports. This gives
\begin{equation}
 \operatorname{KL}(\mathbb P_+,\mathbb P_-)
                 \lesssim\mu\alpha^2\delta^2h^s\qquad(s>0).
 \label{eq:hyb-feature-KL}
\end{equation}
For Full LDP the public integrals are absent and private cells are the
full cells, so $s=d$. Exact public coordinates in Semi-LDP have
already been included in this information calculation.

\emph{Label randomized-response reports.}
Using (\ref{eq:hyb-rr}) and (\ref{eq:hyb-alternatives}),
\[
 \Pr_\pm(\widetilde Y=1\mid X=x)
 =\frac12\pm\delta\tanh(\alpha/2)
                         \mathbf1\{x\in B(x_i,\tau/4)\}.
\]
These Bernoulli parameters lie in $[1/4,3/4]$.
For $a,b\in(0,1)$,
$\operatorname{KL}(\operatorname{Bern}(a),\operatorname{Bern}(b))
\le(a-b)^2/[b(1-b)]$. Therefore the one-report conditional divergence is
at most
\[
 \frac{64}{3}\delta^2\tanh^2(\alpha/2)
                       \mathbf1\{x\in B(x_i,\tau/4)\}
 \le\frac{16}{3}\alpha^2\delta^2
                       \mathbf1\{x\in B(x_i,\tau/4)\}.
\]
\emph{Label Laplace reports.}
Let $f_0(w)=(\alpha/2)e^{-\alpha|w|}$ and $L(w)=f_0(w-1)/f_0(w)$.
Conditional on $X=x$, the report density under $P_\pm$ is
$f_\pm=f_0\{1-\eta_\pm(x)+\eta_\pm(x)L\}$.
Since $e^{-\alpha}\le L\le e^\alpha$, we have $f_-\ge e^{-\alpha}f_0$ and
\begin{align*}
 \operatorname{KL}(f_+,f_-)
 &\le e^\alpha\{\eta_+(x)-\eta_-(x)\}^2
       \mathbb E_{f_0}(L-1)^2\\
 &\le4e^\alpha(e^\alpha-1)^2\delta^2
       \mathbf1\{x\in B(x_i,\tau/4)\}\\
 &\lesssim\alpha^2\delta^2\mathbf1\{x\in B(x_i,\tau/4)\}.
\end{align*}
The last inequality uses $\alpha\le\bar\alpha$. Integrating either Label divergence bound over $X$ and summing independent reports yields
\begin{equation}
 \operatorname{KL}(\mathbb P_+,\mathbb P_-)
                   \lesssim\mu\alpha^2\delta^2\qquad(s=0).
 \label{eq:hyb-label-KL}
\end{equation}
The fixed provider's report has the same law under both hypotheses and
adds no divergence. Choose
\[
 \delta=c_*\min\{1,(\mu\alpha^2h^s)^{-1/2}\},
\]
with $h^0=1$ and a sufficiently small fixed $0<c_*\le1/4$.
Equations~(\ref{eq:hyb-feature-KL})--(\ref{eq:hyb-label-KL}) make the total
KL at most $1/8$, so Pinsker's inequality gives
\begin{equation}
 \operatorname{TV}(\mathbb P_+,\mathbb P_-)\le\frac14.
 \label{eq:hyb-testing-tv}
\end{equation}

\paragraph{Step 3: A testing reduction for a dataset-dependent target.}
Given an estimator $T$, select the closer of
$\theta_+$ and $\theta_-$, with deterministic tie breaking.
On a testing error under hypothesis $\nu$,
$|T-\theta_\nu|\ge|\theta_+-\theta_-|/2$.
The sum of testing errors is at least
$1-\operatorname{TV}(\mathbb P_+,\mathbb P_-)$, so
\[
 \sum_{\nu\in\{+,-\}}\mathbb E_\nu(T-\theta_\nu)^2
 \ge\frac{(\theta_+-\theta_-)^2}{4}
             [1-\operatorname{TV}(\mathbb P_+,\mathbb P_-)].
\]
Since the target is the realized $\Phi_i^\star(D)$,
\[
 \mathbb E_\nu(T-\theta_\nu)^2
 \le2\mathbb E_\nu(T-\Phi_i^\star)^2
                      +2\operatorname{Var}_\nu(\Phi_i^\star).
\]
Consequently,
\begin{equation}
 \max_{\nu\in\{+,-\}}\mathbb E_\nu(T-\Phi_i^\star)^2
 \ge\frac{(\theta_+-\theta_-)^2}{16}
             [1-\operatorname{TV}(\mathbb P_+,\mathbb P_-)]
                 -\max_\nu\operatorname{Var}_\nu(\Phi_i^\star).
 \label{eq:hyb-realized-testing}
\end{equation}

We now control the variance term. Replace $z_k$, $k\ne i$, by an
independent copy $z_k'$ to form $D^{(k)}$. At a fixed $u$ let
$C_{-\{i,k\}}(u)=\sum_{\ell\notin\{i,k\}}\mathbf1\{X_\ell\in B(u,\tau)\}$.
For $N\ge3$, its mean is at least $c_0\mu/2$, so
\[
 \Pr\{C_{-\{i,k\}}(u)<c_0\mu/4\}\le e^{-c\mu}.
\]
Replacing $z_k$ changes each of $C_{-i},S_{-i}$ by at most $1$, and makes no
change unless $X_k$ or $X_k'$ lies in $B(u,\tau)$.
The latter event has probability at most $K\tau^d$ and is independent
of $C_{-\{i,k\}}(u)$. On the large-count event use
Lemma~\ref{lem:hyb-stability}; on its complement use the global amplitude
bound. Uniformly for $u\in B(x_i,\tau)$ this gives
\[
 \mathbb E\!\left[(\phi_i(u,1;D)-\phi_i(u,1;D^{(k)}))^2\right]
 \lesssim\tau^d\left[\frac{\log^2(e+\mu)}{\mu^4}+e^{-c\mu}\right].
\]
Efron--Stein and Cauchy--Schwarz over the deterministic validation support
now imply
\begin{align}
 \operatorname{Var}(\Phi_i^\star)
 &\le\frac12\sum_{k\ne i}
       \mathbb E\!\left[(\Phi_i^\star(D)-\Phi_i^\star(D^{(k)}))^2\right]
 \nonumber\\
 &\lesssim N\tau^{3d}
       \left[\frac{\log^2(e+\mu)}{\mu^4}+e^{-c\mu}\right]
 \lesssim\frac{\log^2(e+\mu)}{N^2\mu}.
 \label{eq:hyb-target-variance}
\end{align}
The last step uses $N\tau^d\asymp\mu$ and boundedness of
$\mu^4e^{-c\mu}/\log^2(e+\mu)$ for $\mu\ge1$.
Combining (\ref{eq:hyb-separation}), (\ref{eq:hyb-testing-tv}), and
(\ref{eq:hyb-realized-testing}) gives fixed $c_1,c_2>0$ with
\begin{equation}
 \max_\nu\mathbb E_\nu(T-\Phi_i^\star)^2
 \ge c_1\frac{\log^2(e+\mu)}{N^2}
            \min\left\{1,\frac1{\mu\alpha^2h^s}\right\}
          -c_2\frac{\log^2(e+\mu)}{N^2\mu}.
 \label{eq:hyb-lower-with-subtraction}
\end{equation}

\paragraph{Step 4: Removing the target-variance subtraction.}
Take the auxiliary distribution $P_0$ with $\eta\equiv1/2$.
Only for this auxiliary bound, also reveal all training features $X$.
This makes estimation easier and does not change the observation model
used in the KL calculations above. Conditional on $X$, the labels are
independent fair Bernoulli variables. For the Laplace reports, changing
only a label gives likelihood ratio in $[e^{-\alpha},e^\alpha]$.
For RR the two nontrivial ratios are exactly $e^\alpha$ and
$e^{-\alpha}$. Hence Bayes' rule gives, for all specified reports,
\begin{equation}
 \operatorname{Var}_0(Y_k\mid X,W)
 \ge\frac{e^\alpha}{(1+e^\alpha)^2}
 \ge\frac{e^{\bar\alpha}}{(1+e^{\bar\alpha})^2}>0.
 \label{eq:hyb-posterior-label-variance}
\end{equation}
The posterior factors over providers because both the prior and the
reporting likelihood factor. The weights in
(\ref{eq:hyb-target-linear}) are fixed given $X$. Therefore, for any
estimator measurable with respect to $X,W$,
\begin{align}
 \mathbb E_0[(T-\Phi_i^\star)^2\mid X,W]
 &\ge\operatorname{Var}_0(\Phi_i^\star\mid X,W)
 =\sum_{k\ne i}w_k^2\operatorname{Var}_0(Y_k\mid X,W).
 \label{eq:hyb-conditional-bayes-risk}
\end{align}
This also applies to estimators using less information.
Taking expectations and using (\ref{eq:hyb-weight-lower}) gives a fixed
$c_3>0$ such that
\begin{equation}
 \mathbb E_0(T-\Phi_i^\star)^2
 \ge c_3\frac{\log^2(e+\mu)}{N^2\mu}.
 \label{eq:hyb-auxiliary-lower}
\end{equation}
For the same arbitrary estimator, its supremum risk dominates both
(\ref{eq:hyb-lower-with-subtraction}) and
(\ref{eq:hyb-auxiliary-lower}). Multiply the second by $c_2/c_3$ and add:
\begin{align*}
 \left(1+\frac{c_2}{c_3}\right)
 \sup_{P\in\mathcal P}
   \mathbb E_{P,Q_0}[(T-\Phi_i^\star)^2\mid z_i]
 &\ge\max_\nu\mathbb E_\nu(T-\Phi_i^\star)^2
         +\frac{c_2}{c_3}\mathbb E_0(T-\Phi_i^\star)^2\\
 &\ge c_1\frac{\log^2(e+\mu)}{N^2}
                \min\left\{1,\frac1{\mu\alpha^2h^s}\right\}.
\end{align*}
All constants may depend on $\bar\alpha$ but not on the particular
$\alpha\in(0,\bar\alpha]$. Taking the infimum over estimators,
including $Q_0$ in the supremum, and using $\mu\asymp N\tau^d$ proves
(\ref{eq:hyb-lower-general}).

\paragraph{Step 5: Substitution of the selected resolution.}
For $s>0$, the grid of Corollary~\ref{cor:hyb-rates} satisfies
$h\asymp h_0$ eventually, and
\[
 (\mu\alpha^2h^s)^{-1}
       \asymp(N\alpha^2\tau^{d+s})^{-2/(s+2)}\longrightarrow0.
\]
For $s=0$ the same equality in order holds with $h^0=1$.
The minimum in (\ref{eq:hyb-lower-general}) therefore selects its second
argument for sufficiently large $N$, proving
(\ref{eq:hyb-lower-selected}).
\end{proof}

\begin{remark}[Scope of the rate statement]
The rates compare mean-squared estimation of the same realized-dataset
TKNN functional under the specified reporting experiments. They do not
imply superiority over KNN-Shapley on ranking recovery, corruption
AUROC, or downstream prediction. The Label upper bound retains the exact
RR variance factor, but the matching statement uses bounded
$\alpha\le\bar\alpha$ and constants depending on $\bar\alpha$; it is not
a uniform sharp characterization when $\alpha\to\infty$.
The matching claim concerns the leading selected-resolution rate for
$M\gtrsim N$; no matching lower bound for the separate finite-$M$
validation term is asserted.
\end{remark}

\subsection{From valuation error to ranking AUC}
\label{subsec:auc-stability}\label{app:auc-stability}
Fix the realized candidate pool $D$ and an external binary marker $a_i$ (e.g., planted corruption) specified before reporting, with nonempty index sets $I_1=\{i:a_i=1\}$ and $I_0=\{i:a_i=0\}$. For detection by low value, define the exact and estimated scores $S_i=-N\Phi_i^\star$ and $\widetilde S_i=-N\widetilde\Phi_i$; multiplication by the positive factor $N$ preserves the low-value ranking induced by the negative valuations. For any score vector $s$, let
\begin{equation}
\operatorname{AUC}_{D,a}(s)=\frac{1}{|I_1||I_0|}\sum_{i\in I_1,j\in I_0}\psi(s_i-s_j),\qquad
\psi(u)=\mathbf1\{u>0\}+\tfrac12\mathbf1\{u=0\}.
\label{eq:auc-definition}
\end{equation}
For $t>0$, define the small-gap fraction
$\mu_{D,a}(t)=(|I_1||I_0|)^{-1}\sum_{i\in I_1,j\in I_0}\mathbf1\{|S_i-S_j|\le t\}$ and the pairwise estimation risk
\begin{equation}
\mathcal E_{D,a}=\frac{1}{|I_1||I_0|}\sum_{i\in I_1,j\in I_0}
\mathbb E\!\left[\bigl\{(\widetilde S_i-\widetilde S_j)-(S_i-S_j)\bigr\}^2\mid D,a\right].
\label{eq:auc-pair-risk}
\end{equation}
The expectation here is over reporting and validation randomness, conditional on the same realized pool and markers.

\begin{theorem}[\textbf{Fixed-pool AUC stability}]
\label{thm:auc-stability}
For any fixed $D,a$ as above and every $t>0$,
\begin{equation}
\mathbb E\!\left[\left|\operatorname{AUC}_{D,a}(\widetilde S)-\operatorname{AUC}_{D,a}(S)\right|\mid D,a\right]
\le \mu_{D,a}(t)+\frac{\mathcal E_{D,a}}{t^2}.
\label{eq:auc-stability}
\end{equation}
If $D,a$ are random, $\mathbb E\mu_{D,a}(t)\le A t^\beta$ for $0<t\le t_0$, and $\mathbb E\mathcal E_{D,a}\le r_N$, where $A,\beta,t_0>0$ and $r_N\ge0$, then for $r_N\le A t_0^{\beta+2}$,
\begin{equation}
\mathbb E\left|\operatorname{AUC}_{D,a}(\widetilde S)-\operatorname{AUC}_{D,a}(S)\right|
\le 2A^{2/(\beta+2)}r_N^{\beta/(\beta+2)}.
\label{eq:auc-margin-rate}
\end{equation}
\end{theorem}
The small-gap term measures how often exact scores nearly tie across groups; mean-squared error alone cannot control their ordering. The theorem compares against exact TKNN valuation of the \emph{same} pool, not the Bayes-optimal corruption detector.

A sufficient input for the pairwise risk is a lower bound on both group sizes. If $|I_0|,|I_1|\ge\kappa N$ almost surely for some $\kappa>0$ and $\sup_i\mathbb E(\widetilde\Phi_i-\Phi_i^\star)^2\le b_N$, then
\begin{equation}
\mathbb E\mathcal E_{D,a}\le\frac{2N^2b_N}{\kappa}.
\label{eq:auc-balanced-risk}
\end{equation}
Thus (\ref{eq:auc-margin-rate}) applies with $r_N=2N^2b_N/\kappa$ when its small-gap and threshold conditions also hold. Substituting the individual bounds above for $b_N$ requires their i.i.d. sampling assumptions to hold for the marked pool; the planted-corruption experiment need not satisfy those assumptions. Neither the small-gap condition nor separation of corrupt and clean records follows from the valuation MSE bound. Releasing locally retained scores also requires separate privacy analysis.

\begin{proof}[Proof of Theorem~\ref{thm:auc-stability}]
Fix $D,a$, and write $\Delta_{ij}=S_i-S_j$ and
$\widetilde\Delta_{ij}=\widetilde S_i-\widetilde S_j$ for a cross-group pair.
If $|\Delta_{ij}|>t$ and
$|\widetilde\Delta_{ij}-\Delta_{ij}|<t$, the two gaps have the same
strict sign, so $\psi(\widetilde\Delta_{ij})=\psi(\Delta_{ij})$.
Since $0\le\psi\le1$, for every pair,
\[
|\psi(\widetilde\Delta_{ij})-\psi(\Delta_{ij})|
\le \mathbf1\{|\Delta_{ij}|\le t\}
   +\mathbf1\{|\widetilde\Delta_{ij}-\Delta_{ij}|\ge t\}.
\]
Take the cross-group average, use the triangle inequality, and then
take conditional expectations. The pointwise bound
$\mathbf1\{|x|\ge t\}\le x^2/t^2$ gives (\ref{eq:auc-stability}).
No independence among providers' score errors is used.

For completeness, with
$\rho_i(D,a)=\mathbb E[(\widetilde S_i-S_i)^2\mid D,a]$,
$(x-y)^2\le2x^2+2y^2$ also yields
\[
\mathcal E_{D,a}\le
2\left\{\frac1{|I_1|}\sum_{i\in I_1}\rho_i(D,a)
       +\frac1{|I_0|}\sum_{j\in I_0}\rho_j(D,a)\right\}.
\]
If both group sizes are at least $\kappa N$, their disjoint union is the
candidate pool, so
\[
\mathcal E_{D,a}\le\frac{2}{\kappa N}\sum_{i=1}^N\rho_i(D,a).
\]
Taking expectations and using
$\mathbb E\rho_i=N^2\mathbb E(\widetilde\Phi_i-\Phi_i^\star)^2$
proves (\ref{eq:auc-balanced-risk}) under the stated uniform bound $b_N$.
This step does not assume independent score errors across providers.
For the second assertion, average (\ref{eq:auc-stability}) over $D,a$.
When $r_N>0$, choose $t=(r_N/A)^{1/(\beta+2)}\le t_0$; the two
resulting terms are each
$A^{2/(\beta+2)}r_N^{\beta/(\beta+2)}$.
If $r_N=0$, every pairwise gap is estimated exactly almost surely and
the AUC difference is zero. This proves (\ref{eq:auc-margin-rate}).
\end{proof}

\section{Details for Real-Data Experiments}
\label{app:real-data}\label{app:valuation-quality}
\subsection{Protocol and Reporting}
\label{app:realdata-setup}\label{app:realdata-paired}\label{app:recovery-common}
\paragraph{Data and splits.}
Each of 12 repeated splits contains 800 training, 280 validation, and 500 test records; the buyer uses 200 validation records for hyperparameter selection and preprocessing and releases protocol-specific information from the remaining 80 for valuation. The training set and the 80-record valuation subset are class-balanced. We draw ten independent privacy reports per split.

\paragraph{Preprocessing.}
Features are min--max scaled to $[0,1]$ using the public data.

\paragraph{Parameters and reports.}
We use Euclidean distance and $k=5$. Five-fold cross-validation on the public data selects $c_\star\in\{.20,.30,.40,.50,.65,.80,1,1.20,1.40,1.60,2,2.50\}$ by TKNN balanced accuracy, with $\tau=1.25c_\star L_{\rm pub}N^{-1/(4d)}$ and $L_{\rm pub}$ the median public distance. The selected threshold is fixed across privacy budgets within each split.
For semi-LDP, the first $s=\min\{\lfloor d/2\rfloor+2,d-1\}$ features are private. Under full LDP and semi-LDP, PIVOTS uses grid size $q=\max\{2,\lceil h_0^{-1}\rceil,\lceil\tau^{-1}\rceil\}$ with $h_0$ from Corollary~\ref{cor:hyb-rates}. Appendix~\ref{sec:hybrid-setup} specifies the PIVOTS reporting mechanisms.

\paragraph{LDP-KNN baseline.}
Under full LDP and semi-LDP, LDP-KNN allocates half of $\alpha$ to the private features and half to the label. It adds independent Laplace noise of scale $2\sum_{j\le s}(b_j-a_j)/\alpha$ to each private feature, where $[a_j,b_j]$ is its public range, and scale $2/\alpha$ to the label. It then clips noisy features to their public bounds and thresholds the noisy label at $1/2$ before computing KNN-Shapley. Under label LDP, features and distances are exact; both methods use binary randomized response with flip probability $r=(1+e^\alpha)^{-1}$ and debias the reported bit as $(B-r)/(1-2r)$.

\paragraph{Corruption and metrics.}
We corrupt $25\%$ of training records by either flipping 100 labels per class or adding independent Gaussian feature noise to 200 records, scaled by the public feature means and clipped to $[0,1]$.
Recovery is top-80 overlap with each method's own non-private ranking on the same corrupted pool (KNN-Shapley for LDP-KNN; TKNN-Shapley for PIVOTS). Detection is AUROC of negative valuation against the corruption mask. For downstream prediction, we fit logistic regression ($\ell_2=.001$) on {records with $\tilde\Phi_i>0$} and evaluate balanced accuracy on clean test data.

\paragraph{Reporting.}
Tables report mean $\pm$ split SD after averaging the ten privacy runs within each split. Bold marks the higher private-method mean; $*$ marks paired two-sided Wilcoxon $p<.05$ after Holm correction across datasets within each comparison. Random and NP-KNN are reference baselines. These tests are exploratory.

\clearpage
\subsection{Recovery}
\label{app:recovery}
\subsubsection{Full LDP}
\begin{center}\begin{minipage}{\linewidth}\centering\captionsetup{hypcap=false}
\captionof{table}{Full LDP: recovery (\%). Mean $\pm$ split SD.}
\label{tab:rd-recovery_own_target-full}
\fontsize{9}{10}\selectfont\setlength{\tabcolsep}{2pt}\renewcommand{\arraystretch}{1.02}
\begin{tabular*}{\linewidth}{@{\extracolsep{\fill}}lcrrrr@{}}\toprule
 & & \multicolumn{2}{c}{Mislabel (25\%)} & \multicolumn{2}{c}{Feature corruption (25\%)} \\
\cmidrule(lr){3-4}\cmidrule(lr){5-6}
Dataset & $\alpha$ & LDP-KNN & PIVOTS & LDP-KNN & PIVOTS \\\midrule
CODRNA & 1 & $10.69\,{\scriptstyle\pm 5.4}^{\phantom{*}}$ & $\mathbf{21.35}\,{\scriptstyle\pm 6.4}^{*}$ & $8.93\,{\scriptstyle\pm 6.7}^{\phantom{*}}$ & $\mathbf{22.81}\,{\scriptstyle\pm 8.2}^{*}$ \\
 & 2 & $11.31\,{\scriptstyle\pm 5.5}^{\phantom{*}}$ & $\mathbf{21.49}\,{\scriptstyle\pm 5.8}^{*}$ & $8.33\,{\scriptstyle\pm 5.8}^{\phantom{*}}$ & $\mathbf{22.80}\,{\scriptstyle\pm 7.4}^{*}$ \\
 & 3 & $11.09\,{\scriptstyle\pm 5.2}^{\phantom{*}}$ & $\mathbf{21.73}\,{\scriptstyle\pm 5.7}^{*}$ & $8.49\,{\scriptstyle\pm 5.5}^{\phantom{*}}$ & $\mathbf{23.26}\,{\scriptstyle\pm 7.1}^{*}$ \\
 & 4 & $11.50\,{\scriptstyle\pm 5.6}^{\phantom{*}}$ & $\mathbf{21.89}\,{\scriptstyle\pm 6.0}^{*}$ & $8.54\,{\scriptstyle\pm 6.0}^{\phantom{*}}$ & $\mathbf{23.55}\,{\scriptstyle\pm 7.0}^{*}$ \\
\specialrule{0.3pt}{2pt}{2pt}
SVMG1 & 1 & $13.32\,{\scriptstyle\pm 7.7}^{\phantom{*}}$ & $\mathbf{21.76}\,{\scriptstyle\pm 4.1}^{*}$ & $1.96\,{\scriptstyle\pm 2.2}^{\phantom{*}}$ & $\mathbf{20.20}\,{\scriptstyle\pm 4.4}^{*}$ \\
 & 2 & $14.82\,{\scriptstyle\pm 7.3}^{\phantom{*}}$ & $\mathbf{21.39}\,{\scriptstyle\pm 4.0}^{*}$ & $2.52\,{\scriptstyle\pm 3.1}^{\phantom{*}}$ & $\mathbf{20.27}\,{\scriptstyle\pm 5.5}^{*}$ \\
 & 3 & $16.29\,{\scriptstyle\pm 7.6}^{\phantom{*}}$ & $\mathbf{21.70}\,{\scriptstyle\pm 3.8}^{\phantom{*}}$ & $3.43\,{\scriptstyle\pm 3.8}^{\phantom{*}}$ & $\mathbf{20.75}\,{\scriptstyle\pm 4.9}^{*}$ \\
 & 4 & $17.12\,{\scriptstyle\pm 7.8}^{\phantom{*}}$ & $\mathbf{22.95}\,{\scriptstyle\pm 3.5}^{\phantom{*}}$ & $3.77\,{\scriptstyle\pm 3.9}^{\phantom{*}}$ & $\mathbf{22.25}\,{\scriptstyle\pm 3.9}^{*}$ \\
\specialrule{0.3pt}{2pt}{2pt}
MAGIC & 1 & $8.70\,{\scriptstyle\pm 4.9}^{\phantom{*}}$ & $\mathbf{19.74}\,{\scriptstyle\pm 6.7}^{*}$ & $1.61\,{\scriptstyle\pm 1.4}^{\phantom{*}}$ & $\mathbf{20.04}\,{\scriptstyle\pm 6.6}^{*}$ \\
 & 2 & $8.71\,{\scriptstyle\pm 4.9}^{\phantom{*}}$ & $\mathbf{19.78}\,{\scriptstyle\pm 6.7}^{*}$ & $1.66\,{\scriptstyle\pm 1.8}^{\phantom{*}}$ & $\mathbf{20.33}\,{\scriptstyle\pm 5.8}^{*}$ \\
 & 3 & $8.58\,{\scriptstyle\pm 4.8}^{\phantom{*}}$ & $\mathbf{20.22}\,{\scriptstyle\pm 6.0}^{*}$ & $1.54\,{\scriptstyle\pm 1.7}^{\phantom{*}}$ & $\mathbf{20.29}\,{\scriptstyle\pm 4.2}^{*}$ \\
 & 4 & $8.35\,{\scriptstyle\pm 5.3}^{\phantom{*}}$ & $\mathbf{21.19}\,{\scriptstyle\pm 5.8}^{*}$ & $1.47\,{\scriptstyle\pm 1.5}^{\phantom{*}}$ & $\mathbf{21.15}\,{\scriptstyle\pm 4.0}^{*}$ \\
\specialrule{0.3pt}{2pt}{2pt}
SKIN & 1 & $14.84\,{\scriptstyle\pm 7.5}^{\phantom{*}}$ & $\mathbf{19.17}\,{\scriptstyle\pm 7.4}^{\phantom{*}}$ & $4.29\,{\scriptstyle\pm 2.8}^{\phantom{*}}$ & $\mathbf{14.93}\,{\scriptstyle\pm 5.1}^{*}$ \\
 & 2 & $13.88\,{\scriptstyle\pm 8.9}^{\phantom{*}}$ & $\mathbf{19.37}\,{\scriptstyle\pm 7.0}^{\phantom{*}}$ & $3.96\,{\scriptstyle\pm 3.1}^{\phantom{*}}$ & $\mathbf{13.98}\,{\scriptstyle\pm 5.8}^{*}$ \\
 & 3 & $18.20\,{\scriptstyle\pm 8.8}^{\phantom{*}}$ & $\mathbf{20.14}\,{\scriptstyle\pm 6.4}^{\phantom{*}}$ & $3.96\,{\scriptstyle\pm 4.0}^{\phantom{*}}$ & $\mathbf{18.40}\,{\scriptstyle\pm 8.4}^{*}$ \\
 & 4 & $20.97\,{\scriptstyle\pm 7.7}^{\phantom{*}}$ & $\mathbf{22.16}\,{\scriptstyle\pm 6.4}^{\phantom{*}}$ & $6.67\,{\scriptstyle\pm 6.4}^{\phantom{*}}$ & $\mathbf{22.78}\,{\scriptstyle\pm 7.9}^{*}$ \\
\specialrule{0.3pt}{2pt}{2pt}
PHON & 1 & $17.28\,{\scriptstyle\pm 7.0}^{\phantom{*}}$ & $\mathbf{26.17}\,{\scriptstyle\pm 4.0}^{*}$ & $9.71\,{\scriptstyle\pm 5.8}^{\phantom{*}}$ & $\mathbf{20.41}\,{\scriptstyle\pm 7.0}^{*}$ \\
 & 2 & $18.10\,{\scriptstyle\pm 7.9}^{\phantom{*}}$ & $\mathbf{26.13}\,{\scriptstyle\pm 4.0}^{*}$ & $9.94\,{\scriptstyle\pm 6.3}^{\phantom{*}}$ & $\mathbf{20.44}\,{\scriptstyle\pm 7.4}^{*}$ \\
 & 3 & $18.25\,{\scriptstyle\pm 7.4}^{\phantom{*}}$ & $\mathbf{27.24}\,{\scriptstyle\pm 3.9}^{*}$ & $9.98\,{\scriptstyle\pm 6.9}^{\phantom{*}}$ & $\mathbf{20.95}\,{\scriptstyle\pm 7.5}^{*}$ \\
 & 4 & $18.32\,{\scriptstyle\pm 7.5}^{\phantom{*}}$ & $\mathbf{27.07}\,{\scriptstyle\pm 4.0}^{*}$ & $10.44\,{\scriptstyle\pm 6.7}^{\phantom{*}}$ & $\mathbf{21.45}\,{\scriptstyle\pm 7.1}^{*}$ \\
\specialrule{0.3pt}{2pt}{2pt}
WATER & 1 & $4.73\,{\scriptstyle\pm 2.0}^{\phantom{*}}$ & $\mathbf{23.30}\,{\scriptstyle\pm 24.0}^{*}$ & $1.39\,{\scriptstyle\pm 1.1}^{\phantom{*}}$ & $\mathbf{25.58}\,{\scriptstyle\pm 23.7}^{*}$ \\
 & 2 & $4.71\,{\scriptstyle\pm 2.1}^{\phantom{*}}$ & $\mathbf{23.50}\,{\scriptstyle\pm 23.9}^{*}$ & $1.52\,{\scriptstyle\pm 1.0}^{\phantom{*}}$ & $\mathbf{25.63}\,{\scriptstyle\pm 23.8}^{*}$ \\
 & 3 & $4.89\,{\scriptstyle\pm 2.0}^{\phantom{*}}$ & $\mathbf{23.53}\,{\scriptstyle\pm 23.9}^{*}$ & $1.61\,{\scriptstyle\pm 1.3}^{\phantom{*}}$ & $\mathbf{25.78}\,{\scriptstyle\pm 23.7}^{*}$ \\
 & 4 & $4.52\,{\scriptstyle\pm 2.0}^{\phantom{*}}$ & $\mathbf{23.76}\,{\scriptstyle\pm 23.8}^{*}$ & $1.92\,{\scriptstyle\pm 1.4}^{\phantom{*}}$ & $\mathbf{25.89}\,{\scriptstyle\pm 23.7}^{*}$ \\
\specialrule{0.3pt}{2pt}{2pt}
CALIF & 1 & $11.05\,{\scriptstyle\pm 5.4}^{\phantom{*}}$ & $\mathbf{23.30}\,{\scriptstyle\pm 5.0}^{*}$ & $5.51\,{\scriptstyle\pm 4.5}^{\phantom{*}}$ & $\mathbf{26.81}\,{\scriptstyle\pm 5.5}^{*}$ \\
 & 2 & $11.27\,{\scriptstyle\pm 4.9}^{\phantom{*}}$ & $\mathbf{24.17}\,{\scriptstyle\pm 5.0}^{*}$ & $5.55\,{\scriptstyle\pm 4.4}^{\phantom{*}}$ & $\mathbf{27.28}\,{\scriptstyle\pm 5.5}^{*}$ \\
 & 3 & $11.48\,{\scriptstyle\pm 4.9}^{\phantom{*}}$ & $\mathbf{24.76}\,{\scriptstyle\pm 5.4}^{*}$ & $5.62\,{\scriptstyle\pm 4.3}^{\phantom{*}}$ & $\mathbf{27.72}\,{\scriptstyle\pm 5.5}^{*}$ \\
 & 4 & $11.77\,{\scriptstyle\pm 5.2}^{\phantom{*}}$ & $\mathbf{26.06}\,{\scriptstyle\pm 5.6}^{*}$ & $6.08\,{\scriptstyle\pm 4.5}^{\phantom{*}}$ & $\mathbf{28.98}\,{\scriptstyle\pm 5.8}^{*}$ \\
\specialrule{0.3pt}{2pt}{2pt}
HOUSE8L & 1 & $5.06\,{\scriptstyle\pm 2.7}^{\phantom{*}}$ & $\mathbf{20.61}\,{\scriptstyle\pm 4.2}^{*}$ & $0.76\,{\scriptstyle\pm 0.9}^{\phantom{*}}$ & $\mathbf{24.31}\,{\scriptstyle\pm 4.8}^{*}$ \\
 & 2 & $5.17\,{\scriptstyle\pm 2.9}^{\phantom{*}}$ & $\mathbf{22.30}\,{\scriptstyle\pm 4.6}^{*}$ & $0.84\,{\scriptstyle\pm 0.8}^{\phantom{*}}$ & $\mathbf{23.51}\,{\scriptstyle\pm 4.6}^{*}$ \\
 & 3 & $5.47\,{\scriptstyle\pm 2.9}^{\phantom{*}}$ & $\mathbf{23.62}\,{\scriptstyle\pm 4.7}^{*}$ & $0.94\,{\scriptstyle\pm 1.0}^{\phantom{*}}$ & $\mathbf{23.82}\,{\scriptstyle\pm 4.2}^{*}$ \\
 & 4 & $5.46\,{\scriptstyle\pm 2.7}^{\phantom{*}}$ & $\mathbf{24.30}\,{\scriptstyle\pm 4.9}^{*}$ & $1.02\,{\scriptstyle\pm 1.3}^{\phantom{*}}$ & $\mathbf{22.85}\,{\scriptstyle\pm 4.2}^{*}$ \\
\specialrule{0.3pt}{2pt}{2pt}
PUMP & 1 & $4.72\,{\scriptstyle\pm 5.0}^{\phantom{*}}$ & $\mathbf{19.65}\,{\scriptstyle\pm 5.2}^{*}$ & $0.16\,{\scriptstyle\pm 0.3}^{\phantom{*}}$ & $\mathbf{22.45}\,{\scriptstyle\pm 5.0}^{*}$ \\
 & 2 & $4.74\,{\scriptstyle\pm 5.1}^{\phantom{*}}$ & $\mathbf{19.72}\,{\scriptstyle\pm 4.0}^{*}$ & $0.20\,{\scriptstyle\pm 0.4}^{\phantom{*}}$ & $\mathbf{21.72}\,{\scriptstyle\pm 4.9}^{*}$ \\
 & 3 & $4.75\,{\scriptstyle\pm 4.9}^{\phantom{*}}$ & $\mathbf{19.66}\,{\scriptstyle\pm 3.5}^{*}$ & $0.31\,{\scriptstyle\pm 0.4}^{\phantom{*}}$ & $\mathbf{20.56}\,{\scriptstyle\pm 5.7}^{*}$ \\
 & 4 & $4.67\,{\scriptstyle\pm 4.9}^{\phantom{*}}$ & $\mathbf{21.54}\,{\scriptstyle\pm 2.7}^{*}$ & $0.30\,{\scriptstyle\pm 0.5}^{\phantom{*}}$ & $\mathbf{20.33}\,{\scriptstyle\pm 5.5}^{*}$ \\
\bottomrule\end{tabular*}
\end{minipage}\end{center}
\clearpage
\subsubsection{Semi-LDP}
\begin{center}\begin{minipage}{\linewidth}\centering\captionsetup{hypcap=false}
\captionof{table}{Semi-LDP: recovery (\%). Mean $\pm$ split SD.}
\label{tab:rd-recovery_own_target-semi}
\fontsize{9}{10}\selectfont\setlength{\tabcolsep}{2pt}\renewcommand{\arraystretch}{1.02}
\begin{tabular*}{\linewidth}{@{\extracolsep{\fill}}lcrrrr@{}}\toprule
 & & \multicolumn{2}{c}{Mislabel (25\%)} & \multicolumn{2}{c}{Feature corruption (25\%)} \\
\cmidrule(lr){3-4}\cmidrule(lr){5-6}
Dataset & $\alpha$ & LDP-KNN & PIVOTS & LDP-KNN & PIVOTS \\\midrule
CODRNA & 1 & $15.65\,{\scriptstyle\pm 7.6}^{\phantom{*}}$ & $\mathbf{28.77}\,{\scriptstyle\pm 10.0}^{*}$ & $14.51\,{\scriptstyle\pm 10.2}^{\phantom{*}}$ & $\mathbf{29.56}\,{\scriptstyle\pm 9.5}^{*}$ \\
 & 2 & $15.14\,{\scriptstyle\pm 7.2}^{\phantom{*}}$ & $\mathbf{28.71}\,{\scriptstyle\pm 9.7}^{*}$ & $15.06\,{\scriptstyle\pm 9.7}^{\phantom{*}}$ & $\mathbf{29.32}\,{\scriptstyle\pm 9.7}^{*}$ \\
 & 3 & $15.28\,{\scriptstyle\pm 6.9}^{\phantom{*}}$ & $\mathbf{28.61}\,{\scriptstyle\pm 9.3}^{*}$ & $15.49\,{\scriptstyle\pm 10.0}^{\phantom{*}}$ & $\mathbf{29.46}\,{\scriptstyle\pm 9.6}^{*}$ \\
 & 4 & $15.40\,{\scriptstyle\pm 6.9}^{\phantom{*}}$ & $\mathbf{28.18}\,{\scriptstyle\pm 9.0}^{*}$ & $16.60\,{\scriptstyle\pm 10.2}^{\phantom{*}}$ & $\mathbf{29.51}\,{\scriptstyle\pm 9.6}^{*}$ \\
\specialrule{0.3pt}{2pt}{2pt}
SVMG1 & 1 & $20.22\,{\scriptstyle\pm 8.2}^{\phantom{*}}$ & $\mathbf{30.71}\,{\scriptstyle\pm 4.3}^{*}$ & $6.56\,{\scriptstyle\pm 5.3}^{\phantom{*}}$ & $\mathbf{25.82}\,{\scriptstyle\pm 2.2}^{*}$ \\
 & 2 & $21.08\,{\scriptstyle\pm 8.0}^{\phantom{*}}$ & $\mathbf{30.89}\,{\scriptstyle\pm 4.0}^{*}$ & $6.35\,{\scriptstyle\pm 5.4}^{\phantom{*}}$ & $\mathbf{25.65}\,{\scriptstyle\pm 3.1}^{*}$ \\
 & 3 & $21.60\,{\scriptstyle\pm 7.8}^{\phantom{*}}$ & $\mathbf{30.98}\,{\scriptstyle\pm 4.6}^{*}$ & $6.48\,{\scriptstyle\pm 5.8}^{\phantom{*}}$ & $\mathbf{27.06}\,{\scriptstyle\pm 3.1}^{*}$ \\
 & 4 & $21.61\,{\scriptstyle\pm 8.0}^{\phantom{*}}$ & $\mathbf{31.66}\,{\scriptstyle\pm 4.9}^{*}$ & $6.42\,{\scriptstyle\pm 6.0}^{\phantom{*}}$ & $\mathbf{28.08}\,{\scriptstyle\pm 4.9}^{*}$ \\
\specialrule{0.3pt}{2pt}{2pt}
MAGIC & 1 & $9.59\,{\scriptstyle\pm 4.8}^{\phantom{*}}$ & $\mathbf{28.81}\,{\scriptstyle\pm 8.0}^{*}$ & $2.24\,{\scriptstyle\pm 1.6}^{\phantom{*}}$ & $\mathbf{28.66}\,{\scriptstyle\pm 7.0}^{*}$ \\
 & 2 & $10.24\,{\scriptstyle\pm 4.8}^{\phantom{*}}$ & $\mathbf{28.25}\,{\scriptstyle\pm 7.2}^{*}$ & $2.53\,{\scriptstyle\pm 1.6}^{\phantom{*}}$ & $\mathbf{29.11}\,{\scriptstyle\pm 6.4}^{*}$ \\
 & 3 & $11.09\,{\scriptstyle\pm 4.9}^{\phantom{*}}$ & $\mathbf{27.66}\,{\scriptstyle\pm 6.7}^{*}$ & $2.55\,{\scriptstyle\pm 1.7}^{\phantom{*}}$ & $\mathbf{28.19}\,{\scriptstyle\pm 6.4}^{*}$ \\
 & 4 & $11.47\,{\scriptstyle\pm 5.2}^{\phantom{*}}$ & $\mathbf{27.85}\,{\scriptstyle\pm 6.0}^{*}$ & $2.59\,{\scriptstyle\pm 2.0}^{\phantom{*}}$ & $\mathbf{29.26}\,{\scriptstyle\pm 6.2}^{*}$ \\
\specialrule{0.3pt}{2pt}{2pt}
SKIN & 1 & $15.43\,{\scriptstyle\pm 8.5}^{\phantom{*}}$ & $\mathbf{22.82}\,{\scriptstyle\pm 5.7}^{*}$ & $3.39\,{\scriptstyle\pm 3.0}^{\phantom{*}}$ & $\mathbf{19.90}\,{\scriptstyle\pm 8.5}^{*}$ \\
 & 2 & $19.83\,{\scriptstyle\pm 9.6}^{\phantom{*}}$ & $\mathbf{26.49}\,{\scriptstyle\pm 4.9}^{*}$ & $5.90\,{\scriptstyle\pm 5.9}^{\phantom{*}}$ & $\mathbf{24.82}\,{\scriptstyle\pm 6.1}^{*}$ \\
 & 3 & $20.57\,{\scriptstyle\pm 8.3}^{\phantom{*}}$ & $\mathbf{35.25}\,{\scriptstyle\pm 8.3}^{*}$ & $7.93\,{\scriptstyle\pm 8.0}^{\phantom{*}}$ & $\mathbf{28.75}\,{\scriptstyle\pm 6.8}^{*}$ \\
 & 4 & $23.81\,{\scriptstyle\pm 9.9}^{\phantom{*}}$ & $\mathbf{34.80}\,{\scriptstyle\pm 7.7}^{*}$ & $9.69\,{\scriptstyle\pm 10.2}^{\phantom{*}}$ & $\mathbf{31.67}\,{\scriptstyle\pm 7.4}^{*}$ \\
\specialrule{0.3pt}{2pt}{2pt}
PHON & 1 & $18.64\,{\scriptstyle\pm 8.3}^{\phantom{*}}$ & $\mathbf{33.84}\,{\scriptstyle\pm 6.2}^{*}$ & $12.60\,{\scriptstyle\pm 6.7}^{\phantom{*}}$ & $\mathbf{26.97}\,{\scriptstyle\pm 5.4}^{*}$ \\
 & 2 & $19.17\,{\scriptstyle\pm 8.5}^{\phantom{*}}$ & $\mathbf{34.28}\,{\scriptstyle\pm 5.8}^{*}$ & $14.75\,{\scriptstyle\pm 7.8}^{\phantom{*}}$ & $\mathbf{26.60}\,{\scriptstyle\pm 4.7}^{*}$ \\
 & 3 & $19.30\,{\scriptstyle\pm 8.9}^{\phantom{*}}$ & $\mathbf{34.82}\,{\scriptstyle\pm 5.7}^{*}$ & $15.68\,{\scriptstyle\pm 8.9}^{\phantom{*}}$ & $\mathbf{26.78}\,{\scriptstyle\pm 4.4}^{*}$ \\
 & 4 & $20.67\,{\scriptstyle\pm 8.5}^{\phantom{*}}$ & $\mathbf{34.97}\,{\scriptstyle\pm 5.7}^{*}$ & $17.51\,{\scriptstyle\pm 9.4}^{\phantom{*}}$ & $\mathbf{26.96}\,{\scriptstyle\pm 4.4}^{*}$ \\
\specialrule{0.3pt}{2pt}{2pt}
WATER & 1 & $5.85\,{\scriptstyle\pm 1.8}^{\phantom{*}}$ & $\mathbf{30.33}\,{\scriptstyle\pm 22.4}^{*}$ & $6.22\,{\scriptstyle\pm 2.2}^{\phantom{*}}$ & $\mathbf{35.25}\,{\scriptstyle\pm 21.3}^{*}$ \\
 & 2 & $6.04\,{\scriptstyle\pm 1.8}^{\phantom{*}}$ & $\mathbf{30.30}\,{\scriptstyle\pm 22.3}^{*}$ & $6.52\,{\scriptstyle\pm 2.5}^{\phantom{*}}$ & $\mathbf{35.41}\,{\scriptstyle\pm 21.3}^{*}$ \\
 & 3 & $6.11\,{\scriptstyle\pm 2.0}^{\phantom{*}}$ & $\mathbf{30.40}\,{\scriptstyle\pm 22.3}^{*}$ & $6.68\,{\scriptstyle\pm 2.2}^{\phantom{*}}$ & $\mathbf{35.64}\,{\scriptstyle\pm 21.1}^{*}$ \\
 & 4 & $6.05\,{\scriptstyle\pm 2.3}^{\phantom{*}}$ & $\mathbf{30.49}\,{\scriptstyle\pm 22.4}^{*}$ & $6.69\,{\scriptstyle\pm 2.6}^{\phantom{*}}$ & $\mathbf{35.58}\,{\scriptstyle\pm 21.1}^{*}$ \\
\specialrule{0.3pt}{2pt}{2pt}
CALIF & 1 & $14.70\,{\scriptstyle\pm 3.8}^{\phantom{*}}$ & $\mathbf{29.09}\,{\scriptstyle\pm 6.9}^{*}$ & $11.72\,{\scriptstyle\pm 5.3}^{\phantom{*}}$ & $\mathbf{31.33}\,{\scriptstyle\pm 4.2}^{*}$ \\
 & 2 & $14.81\,{\scriptstyle\pm 4.0}^{\phantom{*}}$ & $\mathbf{28.94}\,{\scriptstyle\pm 6.9}^{*}$ & $13.35\,{\scriptstyle\pm 6.2}^{\phantom{*}}$ & $\mathbf{31.26}\,{\scriptstyle\pm 4.1}^{*}$ \\
 & 3 & $15.84\,{\scriptstyle\pm 3.2}^{\phantom{*}}$ & $\mathbf{28.97}\,{\scriptstyle\pm 6.9}^{*}$ & $13.16\,{\scriptstyle\pm 6.3}^{\phantom{*}}$ & $\mathbf{31.35}\,{\scriptstyle\pm 4.0}^{*}$ \\
 & 4 & $15.84\,{\scriptstyle\pm 3.3}^{\phantom{*}}$ & $\mathbf{29.06}\,{\scriptstyle\pm 6.9}^{*}$ & $14.09\,{\scriptstyle\pm 6.5}^{\phantom{*}}$ & $\mathbf{31.44}\,{\scriptstyle\pm 4.1}^{*}$ \\
\specialrule{0.3pt}{2pt}{2pt}
HOUSE8L & 1 & $9.65\,{\scriptstyle\pm 4.8}^{\phantom{*}}$ & $\mathbf{32.58}\,{\scriptstyle\pm 6.3}^{*}$ & $4.17\,{\scriptstyle\pm 2.2}^{\phantom{*}}$ & $\mathbf{37.03}\,{\scriptstyle\pm 7.8}^{*}$ \\
 & 2 & $10.19\,{\scriptstyle\pm 5.0}^{\phantom{*}}$ & $\mathbf{32.68}\,{\scriptstyle\pm 6.0}^{*}$ & $4.28\,{\scriptstyle\pm 2.1}^{\phantom{*}}$ & $\mathbf{36.65}\,{\scriptstyle\pm 7.4}^{*}$ \\
 & 3 & $10.51\,{\scriptstyle\pm 4.9}^{\phantom{*}}$ & $\mathbf{32.80}\,{\scriptstyle\pm 5.9}^{*}$ & $4.21\,{\scriptstyle\pm 2.3}^{\phantom{*}}$ & $\mathbf{37.02}\,{\scriptstyle\pm 6.9}^{*}$ \\
 & 4 & $10.88\,{\scriptstyle\pm 4.8}^{\phantom{*}}$ & $\mathbf{33.38}\,{\scriptstyle\pm 5.6}^{*}$ & $4.22\,{\scriptstyle\pm 2.7}^{\phantom{*}}$ & $\mathbf{37.29}\,{\scriptstyle\pm 6.9}^{*}$ \\
\specialrule{0.3pt}{2pt}{2pt}
PUMP & 1 & $5.79\,{\scriptstyle\pm 5.2}^{\phantom{*}}$ & $\mathbf{37.00}\,{\scriptstyle\pm 6.0}^{*}$ & $0.68\,{\scriptstyle\pm 1.1}^{\phantom{*}}$ & $\mathbf{38.38}\,{\scriptstyle\pm 4.2}^{*}$ \\
 & 2 & $5.91\,{\scriptstyle\pm 5.4}^{\phantom{*}}$ & $\mathbf{36.91}\,{\scriptstyle\pm 6.0}^{*}$ & $0.49\,{\scriptstyle\pm 0.8}^{\phantom{*}}$ & $\mathbf{38.32}\,{\scriptstyle\pm 4.8}^{*}$ \\
 & 3 & $5.99\,{\scriptstyle\pm 5.3}^{\phantom{*}}$ & $\mathbf{36.79}\,{\scriptstyle\pm 6.0}^{*}$ & $0.40\,{\scriptstyle\pm 0.6}^{\phantom{*}}$ & $\mathbf{38.07}\,{\scriptstyle\pm 5.1}^{*}$ \\
 & 4 & $5.95\,{\scriptstyle\pm 5.0}^{\phantom{*}}$ & $\mathbf{36.86}\,{\scriptstyle\pm 5.8}^{*}$ & $0.39\,{\scriptstyle\pm 0.5}^{\phantom{*}}$ & $\mathbf{37.59}\,{\scriptstyle\pm 5.1}^{*}$ \\
\bottomrule\end{tabular*}
\end{minipage}\end{center}
\clearpage
\subsubsection{Label LDP}
\begin{center}\begin{minipage}{\linewidth}\centering\captionsetup{hypcap=false}
\captionof{table}{Label LDP: recovery (\%). Mean $\pm$ split SD.}
\label{tab:rd-recovery_own_target-label}
\fontsize{9}{10}\selectfont\setlength{\tabcolsep}{2pt}\renewcommand{\arraystretch}{1.02}
\begin{tabular*}{\linewidth}{@{\extracolsep{\fill}}lcrrrr@{}}\toprule
 & & \multicolumn{2}{c}{Mislabel (25\%)} & \multicolumn{2}{c}{Feature corruption (25\%)} \\
\cmidrule(lr){3-4}\cmidrule(lr){5-6}
Dataset & $\alpha$ & LDP-KNN & PIVOTS & LDP-KNN & PIVOTS \\\midrule
CODRNA & 1 & $66.53\,{\scriptstyle\pm 2.0}^{\phantom{*}}$ & $\mathbf{78.50}\,{\scriptstyle\pm 4.5}^{*}$ & $62.21\,{\scriptstyle\pm 4.0}^{\phantom{*}}$ & $\mathbf{77.83}\,{\scriptstyle\pm 3.5}^{*}$ \\
 & 2 & $82.65\,{\scriptstyle\pm 2.4}^{\phantom{*}}$ & $\mathbf{90.11}\,{\scriptstyle\pm 3.2}^{*}$ & $78.58\,{\scriptstyle\pm 1.8}^{\phantom{*}}$ & $\mathbf{88.32}\,{\scriptstyle\pm 2.6}^{*}$ \\
 & 3 & $90.57\,{\scriptstyle\pm 1.5}^{\phantom{*}}$ & $\mathbf{94.42}\,{\scriptstyle\pm 1.7}^{*}$ & $87.47\,{\scriptstyle\pm 1.7}^{\phantom{*}}$ & $\mathbf{93.65}\,{\scriptstyle\pm 2.2}^{*}$ \\
 & 4 & $95.09\,{\scriptstyle\pm 1.3}^{\phantom{*}}$ & $\mathbf{97.19}\,{\scriptstyle\pm 0.9}^{*}$ & $93.56\,{\scriptstyle\pm 1.5}^{\phantom{*}}$ & $\mathbf{96.52}\,{\scriptstyle\pm 1.1}^{*}$ \\
\specialrule{0.3pt}{2pt}{2pt}
SVMG1 & 1 & $60.93\,{\scriptstyle\pm 3.7}^{\phantom{*}}$ & $\mathbf{72.05}\,{\scriptstyle\pm 4.8}^{*}$ & $45.61\,{\scriptstyle\pm 7.5}^{\phantom{*}}$ & $\mathbf{65.88}\,{\scriptstyle\pm 5.5}^{*}$ \\
 & 2 & $78.34\,{\scriptstyle\pm 2.6}^{\phantom{*}}$ & $\mathbf{84.54}\,{\scriptstyle\pm 3.5}^{*}$ & $64.18\,{\scriptstyle\pm 7.5}^{\phantom{*}}$ & $\mathbf{80.86}\,{\scriptstyle\pm 3.7}^{*}$ \\
 & 3 & $87.99\,{\scriptstyle\pm 1.8}^{\phantom{*}}$ & $\mathbf{90.67}\,{\scriptstyle\pm 2.9}^{*}$ & $77.91\,{\scriptstyle\pm 5.5}^{\phantom{*}}$ & $\mathbf{88.92}\,{\scriptstyle\pm 2.6}^{*}$ \\
 & 4 & $93.58\,{\scriptstyle\pm 1.4}^{\phantom{*}}$ & $\mathbf{94.44}\,{\scriptstyle\pm 2.2}^{\phantom{*}}$ & $86.56\,{\scriptstyle\pm 5.0}^{\phantom{*}}$ & $\mathbf{92.96}\,{\scriptstyle\pm 2.0}^{*}$ \\
\specialrule{0.3pt}{2pt}{2pt}
MAGIC & 1 & $67.40\,{\scriptstyle\pm 3.4}^{\phantom{*}}$ & $\mathbf{86.45}\,{\scriptstyle\pm 3.5}^{*}$ & $62.68\,{\scriptstyle\pm 6.5}^{\phantom{*}}$ & $\mathbf{83.70}\,{\scriptstyle\pm 3.2}^{*}$ \\
 & 2 & $83.41\,{\scriptstyle\pm 2.6}^{\phantom{*}}$ & $\mathbf{93.88}\,{\scriptstyle\pm 1.0}^{*}$ & $79.79\,{\scriptstyle\pm 5.1}^{\phantom{*}}$ & $\mathbf{91.52}\,{\scriptstyle\pm 2.3}^{*}$ \\
 & 3 & $90.61\,{\scriptstyle\pm 1.7}^{\phantom{*}}$ & $\mathbf{96.55}\,{\scriptstyle\pm 0.9}^{*}$ & $88.86\,{\scriptstyle\pm 3.3}^{\phantom{*}}$ & $\mathbf{95.52}\,{\scriptstyle\pm 1.9}^{*}$ \\
 & 4 & $94.60\,{\scriptstyle\pm 1.4}^{\phantom{*}}$ & $\mathbf{98.08}\,{\scriptstyle\pm 0.6}^{*}$ & $93.85\,{\scriptstyle\pm 2.4}^{\phantom{*}}$ & $\mathbf{97.45}\,{\scriptstyle\pm 0.7}^{*}$ \\
\specialrule{0.3pt}{2pt}{2pt}
SKIN & 1 & $57.60\,{\scriptstyle\pm 5.1}^{\phantom{*}}$ & $\mathbf{63.56}\,{\scriptstyle\pm 8.3}^{\phantom{*}}$ & $29.47\,{\scriptstyle\pm 6.1}^{\phantom{*}}$ & $\mathbf{55.30}\,{\scriptstyle\pm 8.5}^{*}$ \\
 & 2 & $76.81\,{\scriptstyle\pm 3.8}^{\phantom{*}}$ & $\mathbf{80.68}\,{\scriptstyle\pm 6.9}^{\phantom{*}}$ & $41.01\,{\scriptstyle\pm 8.1}^{\phantom{*}}$ & $\mathbf{70.59}\,{\scriptstyle\pm 9.6}^{*}$ \\
 & 3 & $85.71\,{\scriptstyle\pm 3.2}^{\phantom{*}}$ & $\mathbf{88.35}\,{\scriptstyle\pm 5.7}^{\phantom{*}}$ & $50.18\,{\scriptstyle\pm 7.3}^{\phantom{*}}$ & $\mathbf{82.14}\,{\scriptstyle\pm 9.5}^{*}$ \\
 & 4 & $92.66\,{\scriptstyle\pm 2.2}^{\phantom{*}}$ & $\mathbf{93.09}\,{\scriptstyle\pm 3.9}^{\phantom{*}}$ & $64.23\,{\scriptstyle\pm 6.5}^{\phantom{*}}$ & $\mathbf{87.02}\,{\scriptstyle\pm 7.6}^{*}$ \\
\specialrule{0.3pt}{2pt}{2pt}
PHON & 1 & $64.95\,{\scriptstyle\pm 3.6}^{\phantom{*}}$ & $\mathbf{75.65}\,{\scriptstyle\pm 5.1}^{*}$ & $57.48\,{\scriptstyle\pm 3.8}^{\phantom{*}}$ & $\mathbf{70.62}\,{\scriptstyle\pm 5.3}^{*}$ \\
 & 2 & $81.05\,{\scriptstyle\pm 3.3}^{\phantom{*}}$ & $\mathbf{87.78}\,{\scriptstyle\pm 3.3}^{*}$ & $76.21\,{\scriptstyle\pm 4.4}^{\phantom{*}}$ & $\mathbf{84.34}\,{\scriptstyle\pm 3.3}^{*}$ \\
 & 3 & $90.14\,{\scriptstyle\pm 1.4}^{\phantom{*}}$ & $\mathbf{92.67}\,{\scriptstyle\pm 2.5}^{*}$ & $86.06\,{\scriptstyle\pm 3.4}^{\phantom{*}}$ & $\mathbf{90.38}\,{\scriptstyle\pm 2.2}^{*}$ \\
 & 4 & $95.02\,{\scriptstyle\pm 0.8}^{\phantom{*}}$ & $\mathbf{96.09}\,{\scriptstyle\pm 1.9}^{\phantom{*}}$ & $92.43\,{\scriptstyle\pm 2.5}^{\phantom{*}}$ & $\mathbf{94.16}\,{\scriptstyle\pm 2.0}^{\phantom{*}}$ \\
\specialrule{0.3pt}{2pt}{2pt}
WATER & 1 & $73.32\,{\scriptstyle\pm 2.4}^{\phantom{*}}$ & $\mathbf{85.59}\,{\scriptstyle\pm 5.1}^{*}$ & $76.05\,{\scriptstyle\pm 2.3}^{\phantom{*}}$ & $\mathbf{86.80}\,{\scriptstyle\pm 4.3}^{*}$ \\
 & 2 & $87.26\,{\scriptstyle\pm 1.9}^{\phantom{*}}$ & $\mathbf{93.71}\,{\scriptstyle\pm 2.3}^{*}$ & $88.73\,{\scriptstyle\pm 1.8}^{\phantom{*}}$ & $\mathbf{93.90}\,{\scriptstyle\pm 2.2}^{*}$ \\
 & 3 & $93.46\,{\scriptstyle\pm 1.3}^{\phantom{*}}$ & $\mathbf{96.28}\,{\scriptstyle\pm 1.5}^{*}$ & $94.17\,{\scriptstyle\pm 1.4}^{\phantom{*}}$ & $\mathbf{96.74}\,{\scriptstyle\pm 1.3}^{*}$ \\
 & 4 & $96.34\,{\scriptstyle\pm 0.7}^{\phantom{*}}$ & $\mathbf{97.81}\,{\scriptstyle\pm 0.9}^{*}$ & $96.86\,{\scriptstyle\pm 1.0}^{\phantom{*}}$ & $\mathbf{98.18}\,{\scriptstyle\pm 0.9}^{*}$ \\
\specialrule{0.3pt}{2pt}{2pt}
CALIF & 1 & $71.15\,{\scriptstyle\pm 3.2}^{\phantom{*}}$ & $\mathbf{84.06}\,{\scriptstyle\pm 4.2}^{*}$ & $68.54\,{\scriptstyle\pm 5.0}^{\phantom{*}}$ & $\mathbf{81.88}\,{\scriptstyle\pm 4.8}^{*}$ \\
 & 2 & $85.79\,{\scriptstyle\pm 3.5}^{\phantom{*}}$ & $\mathbf{91.89}\,{\scriptstyle\pm 2.9}^{*}$ & $84.22\,{\scriptstyle\pm 3.2}^{\phantom{*}}$ & $\mathbf{90.63}\,{\scriptstyle\pm 3.0}^{*}$ \\
 & 3 & $92.48\,{\scriptstyle\pm 2.0}^{\phantom{*}}$ & $\mathbf{95.78}\,{\scriptstyle\pm 1.6}^{*}$ & $91.59\,{\scriptstyle\pm 1.6}^{\phantom{*}}$ & $\mathbf{94.50}\,{\scriptstyle\pm 2.1}^{*}$ \\
 & 4 & $95.96\,{\scriptstyle\pm 1.4}^{\phantom{*}}$ & $\mathbf{97.59}\,{\scriptstyle\pm 1.2}^{\phantom{*}}$ & $95.26\,{\scriptstyle\pm 1.0}^{\phantom{*}}$ & $\mathbf{96.91}\,{\scriptstyle\pm 1.4}^{*}$ \\
\specialrule{0.3pt}{2pt}{2pt}
HOUSE8L & 1 & $68.89\,{\scriptstyle\pm 3.8}^{\phantom{*}}$ & $\mathbf{81.88}\,{\scriptstyle\pm 3.7}^{*}$ & $62.19\,{\scriptstyle\pm 5.2}^{\phantom{*}}$ & $\mathbf{79.16}\,{\scriptstyle\pm 5.4}^{*}$ \\
 & 2 & $84.42\,{\scriptstyle\pm 3.2}^{\phantom{*}}$ & $\mathbf{90.56}\,{\scriptstyle\pm 2.8}^{*}$ & $79.17\,{\scriptstyle\pm 4.6}^{\phantom{*}}$ & $\mathbf{89.08}\,{\scriptstyle\pm 3.7}^{*}$ \\
 & 3 & $91.58\,{\scriptstyle\pm 1.9}^{\phantom{*}}$ & $\mathbf{94.71}\,{\scriptstyle\pm 1.7}^{*}$ & $87.81\,{\scriptstyle\pm 3.9}^{\phantom{*}}$ & $\mathbf{93.45}\,{\scriptstyle\pm 2.7}^{*}$ \\
 & 4 & $95.44\,{\scriptstyle\pm 1.1}^{\phantom{*}}$ & $\mathbf{96.90}\,{\scriptstyle\pm 1.2}^{*}$ & $93.31\,{\scriptstyle\pm 2.6}^{\phantom{*}}$ & $\mathbf{95.95}\,{\scriptstyle\pm 2.2}^{*}$ \\
\specialrule{0.3pt}{2pt}{2pt}
PUMP & 1 & $64.57\,{\scriptstyle\pm 3.2}^{\phantom{*}}$ & $\mathbf{81.38}\,{\scriptstyle\pm 4.4}^{*}$ & $55.69\,{\scriptstyle\pm 5.9}^{\phantom{*}}$ & $\mathbf{76.54}\,{\scriptstyle\pm 6.1}^{*}$ \\
 & 2 & $80.70\,{\scriptstyle\pm 2.7}^{\phantom{*}}$ & $\mathbf{90.92}\,{\scriptstyle\pm 2.7}^{*}$ & $72.85\,{\scriptstyle\pm 4.9}^{\phantom{*}}$ & $\mathbf{87.99}\,{\scriptstyle\pm 2.9}^{*}$ \\
 & 3 & $89.16\,{\scriptstyle\pm 2.2}^{\phantom{*}}$ & $\mathbf{95.23}\,{\scriptstyle\pm 1.8}^{*}$ & $84.16\,{\scriptstyle\pm 3.1}^{\phantom{*}}$ & $\mathbf{92.76}\,{\scriptstyle\pm 1.8}^{*}$ \\
 & 4 & $94.24\,{\scriptstyle\pm 1.3}^{\phantom{*}}$ & $\mathbf{97.14}\,{\scriptstyle\pm 1.5}^{*}$ & $91.24\,{\scriptstyle\pm 2.6}^{\phantom{*}}$ & $\mathbf{95.44}\,{\scriptstyle\pm 1.4}^{*}$ \\
\bottomrule\end{tabular*}
\end{minipage}\end{center}
\clearpage
\subsection{Detection}
\label{app:detection}
Both methods are evaluated against the same planted corruption mask; higher AUROC means corrupted records tend to receive lower values.
\subsubsection{Full LDP}
\begin{center}\begin{minipage}{\linewidth}\centering\captionsetup{hypcap=false}
\captionof{table}{Full LDP: detection AUROC (\%). Mean $\pm$ split SD. Random is shared across budgets.}
\label{tab:rd-auroc-full}
\fontsize{8.5}{9.5}\selectfont\setlength{\tabcolsep}{2pt}\renewcommand{\arraystretch}{1.02}
\begin{tabular*}{\linewidth}{@{\extracolsep{\fill}}lcrrrrrr@{}}\toprule
 & & \multicolumn{3}{c}{Mislabel (25\%)} & \multicolumn{3}{c}{Feature corruption (25\%)} \\
\cmidrule(lr){3-5}\cmidrule(lr){6-8}
Dataset & $\alpha$ & Random & LDP-KNN & PIVOTS & Random & LDP-KNN & PIVOTS \\\midrule
CODRNA & 1 & $50.08\,{\scriptstyle\pm 0.5}^{\phantom{*}}$ & $62.22\,{\scriptstyle\pm 4.5}^{\phantom{*}}$ & $\mathbf{67.72}\,{\scriptstyle\pm 4.3}^{*}$ & $50.13\,{\scriptstyle\pm 0.6}^{\phantom{*}}$ & $51.30\,{\scriptstyle\pm 6.6}^{\phantom{*}}$ & $\mathbf{62.49}\,{\scriptstyle\pm 2.8}^{*}$ \\
 & 2 &  & $63.03\,{\scriptstyle\pm 4.7}^{\phantom{*}}$ & $\mathbf{68.26}\,{\scriptstyle\pm 4.2}^{*}$ &  & $49.27\,{\scriptstyle\pm 6.5}^{\phantom{*}}$ & $\mathbf{62.52}\,{\scriptstyle\pm 2.8}^{*}$ \\
 & 3 &  & $63.15\,{\scriptstyle\pm 4.7}^{\phantom{*}}$ & $\mathbf{68.60}\,{\scriptstyle\pm 4.2}^{*}$ &  & $46.76\,{\scriptstyle\pm 7.4}^{\phantom{*}}$ & $\mathbf{62.64}\,{\scriptstyle\pm 2.8}^{*}$ \\
 & 4 &  & $63.22\,{\scriptstyle\pm 4.7}^{\phantom{*}}$ & $\mathbf{68.93}\,{\scriptstyle\pm 4.1}^{*}$ &  & $44.58\,{\scriptstyle\pm 7.7}^{\phantom{*}}$ & $\mathbf{62.62}\,{\scriptstyle\pm 2.8}^{*}$ \\
\specialrule{0.3pt}{2pt}{2pt}
SVMG1 & 1 & $49.85\,{\scriptstyle\pm 0.6}^{\phantom{*}}$ & $85.11\,{\scriptstyle\pm 4.3}^{\phantom{*}}$ & $\mathbf{91.58}\,{\scriptstyle\pm 2.0}^{*}$ & $49.89\,{\scriptstyle\pm 0.6}^{\phantom{*}}$ & $59.35\,{\scriptstyle\pm 2.9}^{\phantom{*}}$ & $\mathbf{75.46}\,{\scriptstyle\pm 2.5}^{*}$ \\
 & 2 &  & $86.69\,{\scriptstyle\pm 4.0}^{\phantom{*}}$ & $\mathbf{91.90}\,{\scriptstyle\pm 1.8}^{*}$ &  & $60.47\,{\scriptstyle\pm 2.8}^{\phantom{*}}$ & $\mathbf{75.39}\,{\scriptstyle\pm 2.3}^{*}$ \\
 & 3 &  & $87.48\,{\scriptstyle\pm 4.0}^{\phantom{*}}$ & $\mathbf{92.16}\,{\scriptstyle\pm 1.7}^{*}$ &  & $61.77\,{\scriptstyle\pm 3.2}^{\phantom{*}}$ & $\mathbf{75.22}\,{\scriptstyle\pm 2.3}^{*}$ \\
 & 4 &  & $88.14\,{\scriptstyle\pm 3.9}^{\phantom{*}}$ & $\mathbf{92.29}\,{\scriptstyle\pm 1.7}^{*}$ &  & $62.50\,{\scriptstyle\pm 3.3}^{\phantom{*}}$ & $\mathbf{74.98}\,{\scriptstyle\pm 2.4}^{*}$ \\
\specialrule{0.3pt}{2pt}{2pt}
MAGIC & 1 & $50.05\,{\scriptstyle\pm 1.0}^{\phantom{*}}$ & $61.42\,{\scriptstyle\pm 3.7}^{\phantom{*}}$ & $\mathbf{64.47}\,{\scriptstyle\pm 2.2}^{*}$ & $50.06\,{\scriptstyle\pm 0.7}^{\phantom{*}}$ & $42.30\,{\scriptstyle\pm 3.6}^{\phantom{*}}$ & $\mathbf{54.81}\,{\scriptstyle\pm 2.7}^{*}$ \\
 & 2 &  & $62.12\,{\scriptstyle\pm 3.9}^{\phantom{*}}$ & $\mathbf{65.71}\,{\scriptstyle\pm 2.8}^{\phantom{*}}$ &  & $42.11\,{\scriptstyle\pm 3.6}^{\phantom{*}}$ & $\mathbf{54.51}\,{\scriptstyle\pm 2.5}^{*}$ \\
 & 3 &  & $62.84\,{\scriptstyle\pm 4.0}^{\phantom{*}}$ & $\mathbf{66.56}\,{\scriptstyle\pm 3.0}^{\phantom{*}}$ &  & $42.13\,{\scriptstyle\pm 3.9}^{\phantom{*}}$ & $\mathbf{54.17}\,{\scriptstyle\pm 2.3}^{*}$ \\
 & 4 &  & $63.43\,{\scriptstyle\pm 4.2}^{\phantom{*}}$ & $\mathbf{67.37}\,{\scriptstyle\pm 3.0}^{\phantom{*}}$ &  & $42.62\,{\scriptstyle\pm 4.1}^{\phantom{*}}$ & $\mathbf{53.95}\,{\scriptstyle\pm 2.2}^{*}$ \\
\specialrule{0.3pt}{2pt}{2pt}
SKIN & 1 & $50.47\,{\scriptstyle\pm 0.5}^{\phantom{*}}$ & $93.67\,{\scriptstyle\pm 1.7}^{\phantom{*}}$ & $\mathbf{96.95}\,{\scriptstyle\pm 2.4}^{*}$ & $49.88\,{\scriptstyle\pm 0.5}^{\phantom{*}}$ & $67.93\,{\scriptstyle\pm 5.8}^{\phantom{*}}$ & $\mathbf{85.03}\,{\scriptstyle\pm 7.1}^{*}$ \\
 & 2 &  & $96.30\,{\scriptstyle\pm 0.5}^{\phantom{*}}$ & $\mathbf{97.47}\,{\scriptstyle\pm 2.0}^{\phantom{*}}$ &  & $78.58\,{\scriptstyle\pm 3.7}^{\phantom{*}}$ & $\mathbf{84.40}\,{\scriptstyle\pm 8.0}^{\phantom{*}}$ \\
 & 3 &  & $97.47\,{\scriptstyle\pm 0.4}^{\phantom{*}}$ & $\mathbf{98.09}\,{\scriptstyle\pm 1.2}^{\phantom{*}}$ &  & $85.08\,{\scriptstyle\pm 2.4}^{\phantom{*}}$ & $\mathbf{85.98}\,{\scriptstyle\pm 5.3}^{\phantom{*}}$ \\
 & 4 &  & $98.18\,{\scriptstyle\pm 0.4}^{\phantom{*}}$ & $\mathbf{98.62}\,{\scriptstyle\pm 0.6}^{\phantom{*}}$ &  & $\mathbf{88.43}\,{\scriptstyle\pm 1.7}^{\phantom{*}}$ & $87.13\,{\scriptstyle\pm 3.8}^{\phantom{*}}$ \\
\specialrule{0.3pt}{2pt}{2pt}
PHON & 1 & $50.24\,{\scriptstyle\pm 0.8}^{\phantom{*}}$ & $72.69\,{\scriptstyle\pm 4.7}^{\phantom{*}}$ & $\mathbf{74.28}\,{\scriptstyle\pm 3.8}^{\phantom{*}}$ & $49.89\,{\scriptstyle\pm 0.5}^{\phantom{*}}$ & $47.36\,{\scriptstyle\pm 2.1}^{\phantom{*}}$ & $\mathbf{60.53}\,{\scriptstyle\pm 3.5}^{*}$ \\
 & 2 &  & $74.48\,{\scriptstyle\pm 3.6}^{\phantom{*}}$ & $\mathbf{74.76}\,{\scriptstyle\pm 3.9}^{\phantom{*}}$ &  & $47.86\,{\scriptstyle\pm 2.4}^{\phantom{*}}$ & $\mathbf{60.56}\,{\scriptstyle\pm 3.6}^{*}$ \\
 & 3 &  & $\mathbf{75.82}\,{\scriptstyle\pm 2.6}^{\phantom{*}}$ & $75.15\,{\scriptstyle\pm 3.8}^{\phantom{*}}$ &  & $48.30\,{\scriptstyle\pm 2.6}^{\phantom{*}}$ & $\mathbf{60.57}\,{\scriptstyle\pm 3.8}^{*}$ \\
 & 4 &  & $\mathbf{76.84}\,{\scriptstyle\pm 2.1}^{\phantom{*}}$ & $75.49\,{\scriptstyle\pm 3.8}^{\phantom{*}}$ &  & $48.87\,{\scriptstyle\pm 2.9}^{\phantom{*}}$ & $\mathbf{60.50}\,{\scriptstyle\pm 3.7}^{*}$ \\
\specialrule{0.3pt}{2pt}{2pt}
WATER & 1 & $50.15\,{\scriptstyle\pm 0.5}^{\phantom{*}}$ & $47.75\,{\scriptstyle\pm 2.2}^{\phantom{*}}$ & $\mathbf{51.56}\,{\scriptstyle\pm 1.7}^{*}$ & $50.08\,{\scriptstyle\pm 0.6}^{\phantom{*}}$ & $50.12\,{\scriptstyle\pm 4.6}^{\phantom{*}}$ & $\mathbf{50.51}\,{\scriptstyle\pm 1.3}^{\phantom{*}}$ \\
 & 2 &  & $47.82\,{\scriptstyle\pm 2.0}^{\phantom{*}}$ & $\mathbf{51.62}\,{\scriptstyle\pm 1.7}^{*}$ &  & $48.21\,{\scriptstyle\pm 4.6}^{\phantom{*}}$ & $\mathbf{50.50}\,{\scriptstyle\pm 1.4}^{\phantom{*}}$ \\
 & 3 &  & $47.76\,{\scriptstyle\pm 2.0}^{\phantom{*}}$ & $\mathbf{51.67}\,{\scriptstyle\pm 1.8}^{*}$ &  & $48.34\,{\scriptstyle\pm 6.4}^{\phantom{*}}$ & $\mathbf{50.49}\,{\scriptstyle\pm 1.5}^{\phantom{*}}$ \\
 & 4 &  & $47.72\,{\scriptstyle\pm 1.9}^{\phantom{*}}$ & $\mathbf{51.73}\,{\scriptstyle\pm 1.8}^{*}$ &  & $49.28\,{\scriptstyle\pm 6.8}^{\phantom{*}}$ & $\mathbf{50.48}\,{\scriptstyle\pm 1.5}^{\phantom{*}}$ \\
\specialrule{0.3pt}{2pt}{2pt}
CALIF & 1 & $49.92\,{\scriptstyle\pm 0.6}^{\phantom{*}}$ & $62.22\,{\scriptstyle\pm 4.9}^{\phantom{*}}$ & $\mathbf{67.78}\,{\scriptstyle\pm 4.3}^{*}$ & $49.82\,{\scriptstyle\pm 0.7}^{\phantom{*}}$ & $50.24\,{\scriptstyle\pm 4.9}^{\phantom{*}}$ & $\mathbf{63.49}\,{\scriptstyle\pm 3.0}^{*}$ \\
 & 2 &  & $62.45\,{\scriptstyle\pm 5.0}^{\phantom{*}}$ & $\mathbf{68.11}\,{\scriptstyle\pm 4.3}^{\phantom{*}}$ &  & $50.63\,{\scriptstyle\pm 3.4}^{\phantom{*}}$ & $\mathbf{63.30}\,{\scriptstyle\pm 2.7}^{*}$ \\
 & 3 &  & $62.67\,{\scriptstyle\pm 4.9}^{\phantom{*}}$ & $\mathbf{68.50}\,{\scriptstyle\pm 4.5}^{\phantom{*}}$ &  & $51.08\,{\scriptstyle\pm 3.0}^{\phantom{*}}$ & $\mathbf{62.74}\,{\scriptstyle\pm 2.6}^{*}$ \\
 & 4 &  & $62.80\,{\scriptstyle\pm 5.0}^{\phantom{*}}$ & $\mathbf{68.96}\,{\scriptstyle\pm 4.6}^{\phantom{*}}$ &  & $50.50\,{\scriptstyle\pm 4.5}^{\phantom{*}}$ & $\mathbf{62.24}\,{\scriptstyle\pm 2.4}^{*}$ \\
\specialrule{0.3pt}{2pt}{2pt}
HOUSE8L & 1 & $49.85\,{\scriptstyle\pm 0.7}^{\phantom{*}}$ & $63.80\,{\scriptstyle\pm 4.6}^{\phantom{*}}$ & $\mathbf{68.24}\,{\scriptstyle\pm 3.5}^{\phantom{*}}$ & $50.05\,{\scriptstyle\pm 0.5}^{\phantom{*}}$ & $47.50\,{\scriptstyle\pm 3.7}^{\phantom{*}}$ & $\mathbf{62.64}\,{\scriptstyle\pm 3.1}^{*}$ \\
 & 2 &  & $64.02\,{\scriptstyle\pm 4.4}^{\phantom{*}}$ & $\mathbf{69.42}\,{\scriptstyle\pm 3.6}^{\phantom{*}}$ &  & $46.52\,{\scriptstyle\pm 3.9}^{\phantom{*}}$ & $\mathbf{62.53}\,{\scriptstyle\pm 3.2}^{*}$ \\
 & 3 &  & $64.18\,{\scriptstyle\pm 4.3}^{\phantom{*}}$ & $\mathbf{70.26}\,{\scriptstyle\pm 3.7}^{\phantom{*}}$ &  & $47.49\,{\scriptstyle\pm 3.7}^{\phantom{*}}$ & $\mathbf{61.77}\,{\scriptstyle\pm 3.6}^{*}$ \\
 & 4 &  & $64.29\,{\scriptstyle\pm 4.3}^{\phantom{*}}$ & $\mathbf{71.09}\,{\scriptstyle\pm 3.9}^{\phantom{*}}$ &  & $47.37\,{\scriptstyle\pm 3.9}^{\phantom{*}}$ & $\mathbf{61.49}\,{\scriptstyle\pm 3.8}^{*}$ \\
\specialrule{0.3pt}{2pt}{2pt}
PUMP & 1 & $50.02\,{\scriptstyle\pm 0.4}^{\phantom{*}}$ & $81.73\,{\scriptstyle\pm 6.9}^{\phantom{*}}$ & $\mathbf{83.95}\,{\scriptstyle\pm 3.0}^{\phantom{*}}$ & $49.95\,{\scriptstyle\pm 0.7}^{\phantom{*}}$ & $55.72\,{\scriptstyle\pm 5.4}^{\phantom{*}}$ & $\mathbf{77.90}\,{\scriptstyle\pm 4.4}^{*}$ \\
 & 2 &  & $82.22\,{\scriptstyle\pm 6.6}^{\phantom{*}}$ & $\mathbf{84.55}\,{\scriptstyle\pm 3.2}^{\phantom{*}}$ &  & $56.88\,{\scriptstyle\pm 9.1}^{\phantom{*}}$ & $\mathbf{77.71}\,{\scriptstyle\pm 4.2}^{*}$ \\
 & 3 &  & $82.62\,{\scriptstyle\pm 6.4}^{\phantom{*}}$ & $\mathbf{84.86}\,{\scriptstyle\pm 3.3}^{\phantom{*}}$ &  & $55.60\,{\scriptstyle\pm 10.9}^{\phantom{*}}$ & $\mathbf{77.49}\,{\scriptstyle\pm 4.0}^{*}$ \\
 & 4 &  & $82.89\,{\scriptstyle\pm 6.3}^{\phantom{*}}$ & $\mathbf{85.22}\,{\scriptstyle\pm 3.4}^{\phantom{*}}$ &  & $57.09\,{\scriptstyle\pm 12.5}^{\phantom{*}}$ & $\mathbf{77.16}\,{\scriptstyle\pm 3.8}^{*}$ \\
\bottomrule\end{tabular*}
\end{minipage}\end{center}
\clearpage
\subsubsection{Semi-LDP}
\begin{center}\begin{minipage}{\linewidth}\centering\captionsetup{hypcap=false}
\captionof{table}{Semi-LDP: detection AUROC (\%). Mean $\pm$ split SD. Random is shared across budgets.}
\label{tab:rd-auroc-semi}
\fontsize{8.5}{9.5}\selectfont\setlength{\tabcolsep}{2pt}\renewcommand{\arraystretch}{1.02}
\begin{tabular*}{\linewidth}{@{\extracolsep{\fill}}lcrrrrrr@{}}\toprule
 & & \multicolumn{3}{c}{Mislabel (25\%)} & \multicolumn{3}{c}{Feature corruption (25\%)} \\
\cmidrule(lr){3-5}\cmidrule(lr){6-8}
Dataset & $\alpha$ & Random & LDP-KNN & PIVOTS & Random & LDP-KNN & PIVOTS \\\midrule
CODRNA & 1 & $50.08\,{\scriptstyle\pm 0.5}^{\phantom{*}}$ & $60.50\,{\scriptstyle\pm 4.7}^{\phantom{*}}$ & $\mathbf{76.17}\,{\scriptstyle\pm 2.9}^{*}$ & $50.13\,{\scriptstyle\pm 0.6}^{\phantom{*}}$ & $54.26\,{\scriptstyle\pm 5.0}^{\phantom{*}}$ & $\mathbf{69.79}\,{\scriptstyle\pm 2.3}^{*}$ \\
 & 2 &  & $61.10\,{\scriptstyle\pm 5.0}^{\phantom{*}}$ & $\mathbf{76.01}\,{\scriptstyle\pm 2.8}^{*}$ &  & $52.16\,{\scriptstyle\pm 6.0}^{\phantom{*}}$ & $\mathbf{69.54}\,{\scriptstyle\pm 2.3}^{*}$ \\
 & 3 &  & $61.56\,{\scriptstyle\pm 5.0}^{\phantom{*}}$ & $\mathbf{75.89}\,{\scriptstyle\pm 2.8}^{*}$ &  & $50.34\,{\scriptstyle\pm 6.0}^{\phantom{*}}$ & $\mathbf{69.35}\,{\scriptstyle\pm 2.3}^{*}$ \\
 & 4 &  & $62.06\,{\scriptstyle\pm 5.4}^{\phantom{*}}$ & $\mathbf{75.73}\,{\scriptstyle\pm 2.8}^{*}$ &  & $48.63\,{\scriptstyle\pm 5.1}^{\phantom{*}}$ & $\mathbf{69.32}\,{\scriptstyle\pm 2.3}^{*}$ \\
\specialrule{0.3pt}{2pt}{2pt}
SVMG1 & 1 & $49.85\,{\scriptstyle\pm 0.6}^{\phantom{*}}$ & $86.82\,{\scriptstyle\pm 3.6}^{\phantom{*}}$ & $\mathbf{90.13}\,{\scriptstyle\pm 1.0}^{\phantom{*}}$ & $49.89\,{\scriptstyle\pm 0.6}^{\phantom{*}}$ & $63.02\,{\scriptstyle\pm 3.2}^{\phantom{*}}$ & $\mathbf{78.12}\,{\scriptstyle\pm 2.1}^{*}$ \\
 & 2 &  & $88.98\,{\scriptstyle\pm 3.2}^{\phantom{*}}$ & $\mathbf{90.59}\,{\scriptstyle\pm 1.3}^{\phantom{*}}$ &  & $63.47\,{\scriptstyle\pm 3.6}^{\phantom{*}}$ & $\mathbf{77.91}\,{\scriptstyle\pm 1.9}^{*}$ \\
 & 3 &  & $89.92\,{\scriptstyle\pm 3.1}^{\phantom{*}}$ & $\mathbf{91.00}\,{\scriptstyle\pm 1.4}^{\phantom{*}}$ &  & $63.00\,{\scriptstyle\pm 3.7}^{\phantom{*}}$ & $\mathbf{77.71}\,{\scriptstyle\pm 1.7}^{*}$ \\
 & 4 &  & $90.53\,{\scriptstyle\pm 3.0}^{\phantom{*}}$ & $\mathbf{91.41}\,{\scriptstyle\pm 1.5}^{\phantom{*}}$ &  & $61.86\,{\scriptstyle\pm 3.4}^{\phantom{*}}$ & $\mathbf{77.52}\,{\scriptstyle\pm 1.7}^{*}$ \\
\specialrule{0.3pt}{2pt}{2pt}
MAGIC & 1 & $50.05\,{\scriptstyle\pm 1.0}^{\phantom{*}}$ & $\mathbf{68.78}\,{\scriptstyle\pm 4.6}^{\phantom{*}}$ & $66.38\,{\scriptstyle\pm 2.8}^{\phantom{*}}$ & $50.06\,{\scriptstyle\pm 0.7}^{\phantom{*}}$ & $42.14\,{\scriptstyle\pm 3.4}^{\phantom{*}}$ & $\mathbf{59.99}\,{\scriptstyle\pm 4.8}^{*}$ \\
 & 2 &  & $\mathbf{69.73}\,{\scriptstyle\pm 4.6}^{\phantom{*}}$ & $66.56\,{\scriptstyle\pm 2.8}^{\phantom{*}}$ &  & $40.61\,{\scriptstyle\pm 3.5}^{\phantom{*}}$ & $\mathbf{59.74}\,{\scriptstyle\pm 5.0}^{*}$ \\
 & 3 &  & $\mathbf{70.40}\,{\scriptstyle\pm 4.7}^{\phantom{*}}$ & $66.48\,{\scriptstyle\pm 2.9}^{\phantom{*}}$ &  & $38.45\,{\scriptstyle\pm 3.5}^{\phantom{*}}$ & $\mathbf{59.65}\,{\scriptstyle\pm 5.2}^{*}$ \\
 & 4 &  & $\mathbf{71.02}\,{\scriptstyle\pm 4.9}^{*}$ & $66.72\,{\scriptstyle\pm 2.9}^{\phantom{*}}$ &  & $37.03\,{\scriptstyle\pm 3.9}^{\phantom{*}}$ & $\mathbf{59.66}\,{\scriptstyle\pm 5.4}^{*}$ \\
\specialrule{0.3pt}{2pt}{2pt}
SKIN & 1 & $50.47\,{\scriptstyle\pm 0.5}^{\phantom{*}}$ & $96.58\,{\scriptstyle\pm 0.9}^{\phantom{*}}$ & $\mathbf{98.74}\,{\scriptstyle\pm 0.7}^{*}$ & $49.88\,{\scriptstyle\pm 0.5}^{\phantom{*}}$ & $80.63\,{\scriptstyle\pm 3.9}^{\phantom{*}}$ & $\mathbf{89.95}\,{\scriptstyle\pm 3.6}^{*}$ \\
 & 2 &  & $98.11\,{\scriptstyle\pm 0.3}^{\phantom{*}}$ & $\mathbf{98.90}\,{\scriptstyle\pm 0.6}^{*}$ &  & $87.84\,{\scriptstyle\pm 2.2}^{\phantom{*}}$ & $\mathbf{89.68}\,{\scriptstyle\pm 3.2}^{\phantom{*}}$ \\
 & 3 &  & $98.68\,{\scriptstyle\pm 0.3}^{\phantom{*}}$ & $\mathbf{98.96}\,{\scriptstyle\pm 0.5}^{\phantom{*}}$ &  & $\mathbf{90.61}\,{\scriptstyle\pm 1.7}^{\phantom{*}}$ & $89.35\,{\scriptstyle\pm 3.2}^{\phantom{*}}$ \\
 & 4 &  & $98.97\,{\scriptstyle\pm 0.2}^{\phantom{*}}$ & $\mathbf{99.04}\,{\scriptstyle\pm 0.5}^{\phantom{*}}$ &  & $\mathbf{91.62}\,{\scriptstyle\pm 1.4}^{*}$ & $89.75\,{\scriptstyle\pm 2.5}^{\phantom{*}}$ \\
\specialrule{0.3pt}{2pt}{2pt}
PHON & 1 & $50.24\,{\scriptstyle\pm 0.8}^{\phantom{*}}$ & $73.72\,{\scriptstyle\pm 3.8}^{\phantom{*}}$ & $\mathbf{74.87}\,{\scriptstyle\pm 2.8}^{\phantom{*}}$ & $49.89\,{\scriptstyle\pm 0.5}^{\phantom{*}}$ & $49.31\,{\scriptstyle\pm 2.8}^{\phantom{*}}$ & $\mathbf{61.42}\,{\scriptstyle\pm 3.0}^{*}$ \\
 & 2 &  & $\mathbf{75.33}\,{\scriptstyle\pm 2.9}^{\phantom{*}}$ & $75.24\,{\scriptstyle\pm 2.6}^{\phantom{*}}$ &  & $50.36\,{\scriptstyle\pm 3.0}^{\phantom{*}}$ & $\mathbf{61.42}\,{\scriptstyle\pm 3.0}^{*}$ \\
 & 3 &  & $\mathbf{76.57}\,{\scriptstyle\pm 2.3}^{\phantom{*}}$ & $75.64\,{\scriptstyle\pm 2.5}^{\phantom{*}}$ &  & $51.30\,{\scriptstyle\pm 3.1}^{\phantom{*}}$ & $\mathbf{61.37}\,{\scriptstyle\pm 3.0}^{*}$ \\
 & 4 &  & $\mathbf{77.56}\,{\scriptstyle\pm 1.9}^{\phantom{*}}$ & $75.95\,{\scriptstyle\pm 2.5}^{\phantom{*}}$ &  & $52.45\,{\scriptstyle\pm 3.2}^{\phantom{*}}$ & $\mathbf{61.33}\,{\scriptstyle\pm 3.1}^{*}$ \\
\specialrule{0.3pt}{2pt}{2pt}
WATER & 1 & $50.15\,{\scriptstyle\pm 0.5}^{\phantom{*}}$ & $48.85\,{\scriptstyle\pm 1.4}^{\phantom{*}}$ & $\mathbf{51.39}\,{\scriptstyle\pm 1.1}^{*}$ & $50.08\,{\scriptstyle\pm 0.6}^{\phantom{*}}$ & $50.69\,{\scriptstyle\pm 6.6}^{\phantom{*}}$ & $\mathbf{51.92}\,{\scriptstyle\pm 3.1}^{\phantom{*}}$ \\
 & 2 &  & $48.82\,{\scriptstyle\pm 1.4}^{\phantom{*}}$ & $\mathbf{51.39}\,{\scriptstyle\pm 1.1}^{*}$ &  & $49.31\,{\scriptstyle\pm 6.2}^{\phantom{*}}$ & $\mathbf{51.96}\,{\scriptstyle\pm 2.9}^{\phantom{*}}$ \\
 & 3 &  & $48.84\,{\scriptstyle\pm 1.3}^{\phantom{*}}$ & $\mathbf{51.33}\,{\scriptstyle\pm 1.1}^{*}$ &  & $50.10\,{\scriptstyle\pm 8.0}^{\phantom{*}}$ & $\mathbf{52.04}\,{\scriptstyle\pm 3.0}^{\phantom{*}}$ \\
 & 4 &  & $48.69\,{\scriptstyle\pm 1.2}^{\phantom{*}}$ & $\mathbf{51.35}\,{\scriptstyle\pm 1.1}^{*}$ &  & $49.68\,{\scriptstyle\pm 5.2}^{\phantom{*}}$ & $\mathbf{51.90}\,{\scriptstyle\pm 2.9}^{\phantom{*}}$ \\
\specialrule{0.3pt}{2pt}{2pt}
CALIF & 1 & $49.92\,{\scriptstyle\pm 0.6}^{\phantom{*}}$ & $66.55\,{\scriptstyle\pm 5.9}^{\phantom{*}}$ & $\mathbf{66.59}\,{\scriptstyle\pm 4.7}^{\phantom{*}}$ & $49.82\,{\scriptstyle\pm 0.7}^{\phantom{*}}$ & $56.71\,{\scriptstyle\pm 5.5}^{\phantom{*}}$ & $\mathbf{64.78}\,{\scriptstyle\pm 3.9}^{*}$ \\
 & 2 &  & $\mathbf{66.90}\,{\scriptstyle\pm 6.1}^{\phantom{*}}$ & $66.42\,{\scriptstyle\pm 4.6}^{\phantom{*}}$ &  & $57.89\,{\scriptstyle\pm 7.4}^{\phantom{*}}$ & $\mathbf{64.67}\,{\scriptstyle\pm 3.9}^{*}$ \\
 & 3 &  & $\mathbf{67.08}\,{\scriptstyle\pm 6.2}^{\phantom{*}}$ & $66.33\,{\scriptstyle\pm 4.6}^{\phantom{*}}$ &  & $58.44\,{\scriptstyle\pm 7.3}^{\phantom{*}}$ & $\mathbf{64.53}\,{\scriptstyle\pm 3.9}^{\phantom{*}}$ \\
 & 4 &  & $\mathbf{67.20}\,{\scriptstyle\pm 6.1}^{\phantom{*}}$ & $66.34\,{\scriptstyle\pm 4.5}^{\phantom{*}}$ &  & $58.65\,{\scriptstyle\pm 6.8}^{\phantom{*}}$ & $\mathbf{64.50}\,{\scriptstyle\pm 3.8}^{*}$ \\
\specialrule{0.3pt}{2pt}{2pt}
HOUSE8L & 1 & $49.85\,{\scriptstyle\pm 0.7}^{\phantom{*}}$ & $69.20\,{\scriptstyle\pm 2.4}^{\phantom{*}}$ & $\mathbf{72.64}\,{\scriptstyle\pm 1.8}^{*}$ & $50.05\,{\scriptstyle\pm 0.5}^{\phantom{*}}$ & $51.16\,{\scriptstyle\pm 7.2}^{\phantom{*}}$ & $\mathbf{67.49}\,{\scriptstyle\pm 1.5}^{*}$ \\
 & 2 &  & $69.36\,{\scriptstyle\pm 2.4}^{\phantom{*}}$ & $\mathbf{72.37}\,{\scriptstyle\pm 1.9}^{\phantom{*}}$ &  & $49.33\,{\scriptstyle\pm 6.1}^{\phantom{*}}$ & $\mathbf{67.33}\,{\scriptstyle\pm 1.5}^{*}$ \\
 & 3 &  & $69.56\,{\scriptstyle\pm 2.3}^{\phantom{*}}$ & $\mathbf{72.11}\,{\scriptstyle\pm 1.6}^{\phantom{*}}$ &  & $47.58\,{\scriptstyle\pm 6.3}^{\phantom{*}}$ & $\mathbf{67.35}\,{\scriptstyle\pm 1.5}^{*}$ \\
 & 4 &  & $69.66\,{\scriptstyle\pm 2.3}^{\phantom{*}}$ & $\mathbf{72.35}\,{\scriptstyle\pm 1.6}^{\phantom{*}}$ &  & $45.90\,{\scriptstyle\pm 7.4}^{\phantom{*}}$ & $\mathbf{67.20}\,{\scriptstyle\pm 1.6}^{*}$ \\
\specialrule{0.3pt}{2pt}{2pt}
PUMP & 1 & $50.02\,{\scriptstyle\pm 0.4}^{\phantom{*}}$ & $\mathbf{86.60}\,{\scriptstyle\pm 4.3}^{\phantom{*}}$ & $83.28\,{\scriptstyle\pm 2.7}^{\phantom{*}}$ & $49.95\,{\scriptstyle\pm 0.7}^{\phantom{*}}$ & $53.14\,{\scriptstyle\pm 5.3}^{\phantom{*}}$ & $\mathbf{78.94}\,{\scriptstyle\pm 2.3}^{*}$ \\
 & 2 &  & $\mathbf{86.90}\,{\scriptstyle\pm 4.1}^{\phantom{*}}$ & $83.28\,{\scriptstyle\pm 2.8}^{\phantom{*}}$ &  & $38.34\,{\scriptstyle\pm 5.8}^{\phantom{*}}$ & $\mathbf{78.57}\,{\scriptstyle\pm 2.7}^{*}$ \\
 & 3 &  & $\mathbf{87.17}\,{\scriptstyle\pm 3.9}^{*}$ & $83.24\,{\scriptstyle\pm 2.9}^{\phantom{*}}$ &  & $32.19\,{\scriptstyle\pm 4.2}^{\phantom{*}}$ & $\mathbf{78.28}\,{\scriptstyle\pm 3.2}^{*}$ \\
 & 4 &  & $\mathbf{87.30}\,{\scriptstyle\pm 3.9}^{*}$ & $83.17\,{\scriptstyle\pm 3.0}^{\phantom{*}}$ &  & $28.14\,{\scriptstyle\pm 4.1}^{\phantom{*}}$ & $\mathbf{78.07}\,{\scriptstyle\pm 3.5}^{*}$ \\
\bottomrule\end{tabular*}
\end{minipage}\end{center}
\clearpage
\subsubsection{Label LDP}
\begin{center}\begin{minipage}{\linewidth}\centering\captionsetup{hypcap=false}
\captionof{table}{Label LDP: detection AUROC (\%). Mean $\pm$ split SD. Random is shared across budgets.}
\label{tab:rd-auroc-label}
\fontsize{8.5}{9.5}\selectfont\setlength{\tabcolsep}{2pt}\renewcommand{\arraystretch}{1.02}
\begin{tabular*}{\linewidth}{@{\extracolsep{\fill}}lcrrrrrr@{}}\toprule
 & & \multicolumn{3}{c}{Mislabel (25\%)} & \multicolumn{3}{c}{Feature corruption (25\%)} \\
\cmidrule(lr){3-5}\cmidrule(lr){6-8}
Dataset & $\alpha$ & Random & LDP-KNN & PIVOTS & Random & LDP-KNN & PIVOTS \\\midrule
CODRNA & 1 & $50.08\,{\scriptstyle\pm 0.5}^{\phantom{*}}$ & $\mathbf{83.81}\,{\scriptstyle\pm 1.9}^{\phantom{*}}$ & $82.73\,{\scriptstyle\pm 2.2}^{\phantom{*}}$ & $50.13\,{\scriptstyle\pm 0.6}^{\phantom{*}}$ & $\mathbf{69.79}\,{\scriptstyle\pm 1.6}^{*}$ & $63.80\,{\scriptstyle\pm 2.8}^{\phantom{*}}$ \\
 & 2 &  & $\mathbf{84.59}\,{\scriptstyle\pm 2.0}^{*}$ & $82.90\,{\scriptstyle\pm 2.2}^{\phantom{*}}$ &  & $\mathbf{72.51}\,{\scriptstyle\pm 1.9}^{*}$ & $63.57\,{\scriptstyle\pm 2.5}^{\phantom{*}}$ \\
 & 3 &  & $\mathbf{84.69}\,{\scriptstyle\pm 2.0}^{*}$ & $82.92\,{\scriptstyle\pm 2.3}^{\phantom{*}}$ &  & $\mathbf{72.93}\,{\scriptstyle\pm 1.8}^{*}$ & $63.52\,{\scriptstyle\pm 2.3}^{\phantom{*}}$ \\
 & 4 &  & $\mathbf{84.74}\,{\scriptstyle\pm 2.0}^{*}$ & $82.94\,{\scriptstyle\pm 2.3}^{\phantom{*}}$ &  & $\mathbf{73.04}\,{\scriptstyle\pm 1.8}^{*}$ & $63.70\,{\scriptstyle\pm 2.3}^{\phantom{*}}$ \\
\specialrule{0.3pt}{2pt}{2pt}
SVMG1 & 1 & $49.85\,{\scriptstyle\pm 0.6}^{\phantom{*}}$ & $\mathbf{96.30}\,{\scriptstyle\pm 1.3}^{*}$ & $94.38\,{\scriptstyle\pm 1.6}^{\phantom{*}}$ & $49.89\,{\scriptstyle\pm 0.6}^{\phantom{*}}$ & $71.46\,{\scriptstyle\pm 3.1}^{\phantom{*}}$ & $\mathbf{77.51}\,{\scriptstyle\pm 1.5}^{*}$ \\
 & 2 &  & $\mathbf{96.59}\,{\scriptstyle\pm 1.2}^{*}$ & $94.47\,{\scriptstyle\pm 1.6}^{\phantom{*}}$ &  & $76.52\,{\scriptstyle\pm 3.1}^{\phantom{*}}$ & $\mathbf{77.21}\,{\scriptstyle\pm 1.4}^{\phantom{*}}$ \\
 & 3 &  & $\mathbf{96.62}\,{\scriptstyle\pm 1.2}^{*}$ & $94.50\,{\scriptstyle\pm 1.6}^{\phantom{*}}$ &  & $\mathbf{78.07}\,{\scriptstyle\pm 3.1}^{\phantom{*}}$ & $77.14\,{\scriptstyle\pm 1.5}^{\phantom{*}}$ \\
 & 4 &  & $\mathbf{96.64}\,{\scriptstyle\pm 1.2}^{*}$ & $94.49\,{\scriptstyle\pm 1.6}^{\phantom{*}}$ &  & $\mathbf{78.56}\,{\scriptstyle\pm 3.1}^{\phantom{*}}$ & $77.21\,{\scriptstyle\pm 1.4}^{\phantom{*}}$ \\
\specialrule{0.3pt}{2pt}{2pt}
MAGIC & 1 & $50.05\,{\scriptstyle\pm 1.0}^{\phantom{*}}$ & $\mathbf{79.66}\,{\scriptstyle\pm 2.4}^{\phantom{*}}$ & $78.29\,{\scriptstyle\pm 1.8}^{\phantom{*}}$ & $50.06\,{\scriptstyle\pm 0.7}^{\phantom{*}}$ & $\mathbf{66.19}\,{\scriptstyle\pm 2.3}^{*}$ & $60.24\,{\scriptstyle\pm 5.0}^{\phantom{*}}$ \\
 & 2 &  & $\mathbf{80.36}\,{\scriptstyle\pm 2.4}^{*}$ & $78.39\,{\scriptstyle\pm 1.8}^{\phantom{*}}$ &  & $\mathbf{69.03}\,{\scriptstyle\pm 2.5}^{*}$ & $60.11\,{\scriptstyle\pm 5.2}^{\phantom{*}}$ \\
 & 3 &  & $\mathbf{80.51}\,{\scriptstyle\pm 2.4}^{*}$ & $78.42\,{\scriptstyle\pm 1.8}^{\phantom{*}}$ &  & $\mathbf{69.92}\,{\scriptstyle\pm 2.7}^{*}$ & $60.11\,{\scriptstyle\pm 5.2}^{\phantom{*}}$ \\
 & 4 &  & $\mathbf{80.54}\,{\scriptstyle\pm 2.5}^{*}$ & $78.43\,{\scriptstyle\pm 1.8}^{\phantom{*}}$ &  & $\mathbf{70.14}\,{\scriptstyle\pm 2.7}^{*}$ & $60.12\,{\scriptstyle\pm 5.2}^{\phantom{*}}$ \\
\specialrule{0.3pt}{2pt}{2pt}
SKIN & 1 & $50.47\,{\scriptstyle\pm 0.5}^{\phantom{*}}$ & $99.19\,{\scriptstyle\pm 0.7}^{\phantom{*}}$ & $\mathbf{99.29}\,{\scriptstyle\pm 0.3}^{\phantom{*}}$ & $49.88\,{\scriptstyle\pm 0.5}^{\phantom{*}}$ & $72.30\,{\scriptstyle\pm 2.5}^{\phantom{*}}$ & $\mathbf{89.97}\,{\scriptstyle\pm 3.0}^{*}$ \\
 & 2 &  & $\mathbf{99.36}\,{\scriptstyle\pm 0.7}^{\phantom{*}}$ & $99.32\,{\scriptstyle\pm 0.3}^{\phantom{*}}$ &  & $78.85\,{\scriptstyle\pm 2.8}^{\phantom{*}}$ & $\mathbf{89.76}\,{\scriptstyle\pm 3.2}^{*}$ \\
 & 3 &  & $\mathbf{99.38}\,{\scriptstyle\pm 0.7}^{\phantom{*}}$ & $99.32\,{\scriptstyle\pm 0.3}^{\phantom{*}}$ &  & $82.26\,{\scriptstyle\pm 3.1}^{\phantom{*}}$ & $\mathbf{89.66}\,{\scriptstyle\pm 3.3}^{*}$ \\
 & 4 &  & $\mathbf{99.37}\,{\scriptstyle\pm 0.7}^{\phantom{*}}$ & $99.33\,{\scriptstyle\pm 0.3}^{\phantom{*}}$ &  & $83.31\,{\scriptstyle\pm 3.0}^{\phantom{*}}$ & $\mathbf{89.64}\,{\scriptstyle\pm 3.2}^{*}$ \\
\specialrule{0.3pt}{2pt}{2pt}
PHON & 1 & $50.24\,{\scriptstyle\pm 0.8}^{\phantom{*}}$ & $\mathbf{82.30}\,{\scriptstyle\pm 2.2}^{\phantom{*}}$ & $81.12\,{\scriptstyle\pm 2.5}^{\phantom{*}}$ & $49.89\,{\scriptstyle\pm 0.5}^{\phantom{*}}$ & $59.76\,{\scriptstyle\pm 1.3}^{\phantom{*}}$ & $\mathbf{63.27}\,{\scriptstyle\pm 2.3}^{*}$ \\
 & 2 &  & $\mathbf{82.91}\,{\scriptstyle\pm 2.1}^{*}$ & $81.26\,{\scriptstyle\pm 2.5}^{\phantom{*}}$ &  & $62.99\,{\scriptstyle\pm 1.6}^{\phantom{*}}$ & $\mathbf{63.32}\,{\scriptstyle\pm 2.3}^{\phantom{*}}$ \\
 & 3 &  & $\mathbf{82.99}\,{\scriptstyle\pm 2.1}^{*}$ & $81.31\,{\scriptstyle\pm 2.5}^{\phantom{*}}$ &  & $\mathbf{63.86}\,{\scriptstyle\pm 1.8}^{\phantom{*}}$ & $63.29\,{\scriptstyle\pm 2.2}^{\phantom{*}}$ \\
 & 4 &  & $\mathbf{83.02}\,{\scriptstyle\pm 2.1}^{*}$ & $81.32\,{\scriptstyle\pm 2.5}^{\phantom{*}}$ &  & $\mathbf{64.06}\,{\scriptstyle\pm 1.9}^{\phantom{*}}$ & $63.25\,{\scriptstyle\pm 2.3}^{\phantom{*}}$ \\
\specialrule{0.3pt}{2pt}{2pt}
WATER & 1 & $50.15\,{\scriptstyle\pm 0.5}^{\phantom{*}}$ & $\mathbf{54.84}\,{\scriptstyle\pm 1.8}^{\phantom{*}}$ & $52.82\,{\scriptstyle\pm 1.8}^{\phantom{*}}$ & $50.08\,{\scriptstyle\pm 0.6}^{\phantom{*}}$ & $\mathbf{53.14}\,{\scriptstyle\pm 1.2}^{*}$ & $51.45\,{\scriptstyle\pm 1.2}^{\phantom{*}}$ \\
 & 2 &  & $\mathbf{55.05}\,{\scriptstyle\pm 1.8}^{*}$ & $52.81\,{\scriptstyle\pm 1.9}^{\phantom{*}}$ &  & $\mathbf{53.44}\,{\scriptstyle\pm 1.4}^{*}$ & $51.62\,{\scriptstyle\pm 0.9}^{\phantom{*}}$ \\
 & 3 &  & $\mathbf{55.13}\,{\scriptstyle\pm 1.9}^{*}$ & $52.82\,{\scriptstyle\pm 2.0}^{\phantom{*}}$ &  & $\mathbf{53.35}\,{\scriptstyle\pm 1.4}^{*}$ & $51.65\,{\scriptstyle\pm 0.9}^{\phantom{*}}$ \\
 & 4 &  & $\mathbf{55.14}\,{\scriptstyle\pm 1.9}^{*}$ & $52.81\,{\scriptstyle\pm 2.0}^{\phantom{*}}$ &  & $\mathbf{53.37}\,{\scriptstyle\pm 1.5}^{*}$ & $51.64\,{\scriptstyle\pm 0.9}^{\phantom{*}}$ \\
\specialrule{0.3pt}{2pt}{2pt}
CALIF & 1 & $49.92\,{\scriptstyle\pm 0.6}^{\phantom{*}}$ & $\mathbf{77.12}\,{\scriptstyle\pm 5.2}^{*}$ & $74.24\,{\scriptstyle\pm 5.5}^{\phantom{*}}$ & $49.82\,{\scriptstyle\pm 0.7}^{\phantom{*}}$ & $\mathbf{65.79}\,{\scriptstyle\pm 2.9}^{*}$ & $60.73\,{\scriptstyle\pm 2.9}^{\phantom{*}}$ \\
 & 2 &  & $\mathbf{77.75}\,{\scriptstyle\pm 5.2}^{*}$ & $74.38\,{\scriptstyle\pm 5.6}^{\phantom{*}}$ &  & $\mathbf{67.82}\,{\scriptstyle\pm 3.7}^{*}$ & $60.68\,{\scriptstyle\pm 3.1}^{\phantom{*}}$ \\
 & 3 &  & $\mathbf{77.84}\,{\scriptstyle\pm 5.2}^{*}$ & $74.41\,{\scriptstyle\pm 5.6}^{\phantom{*}}$ &  & $\mathbf{68.26}\,{\scriptstyle\pm 3.7}^{*}$ & $60.81\,{\scriptstyle\pm 3.0}^{\phantom{*}}$ \\
 & 4 &  & $\mathbf{77.85}\,{\scriptstyle\pm 5.2}^{*}$ & $74.44\,{\scriptstyle\pm 5.6}^{\phantom{*}}$ &  & $\mathbf{68.35}\,{\scriptstyle\pm 3.7}^{*}$ & $60.93\,{\scriptstyle\pm 3.1}^{\phantom{*}}$ \\
\specialrule{0.3pt}{2pt}{2pt}
HOUSE8L & 1 & $49.85\,{\scriptstyle\pm 0.7}^{\phantom{*}}$ & $\mathbf{82.12}\,{\scriptstyle\pm 1.9}^{*}$ & $80.38\,{\scriptstyle\pm 1.9}^{\phantom{*}}$ & $50.05\,{\scriptstyle\pm 0.5}^{\phantom{*}}$ & $\mathbf{68.71}\,{\scriptstyle\pm 1.7}^{*}$ & $65.57\,{\scriptstyle\pm 1.8}^{\phantom{*}}$ \\
 & 2 &  & $\mathbf{82.94}\,{\scriptstyle\pm 1.9}^{*}$ & $80.50\,{\scriptstyle\pm 1.9}^{\phantom{*}}$ &  & $\mathbf{71.41}\,{\scriptstyle\pm 1.7}^{*}$ & $65.44\,{\scriptstyle\pm 1.6}^{\phantom{*}}$ \\
 & 3 &  & $\mathbf{83.03}\,{\scriptstyle\pm 1.9}^{*}$ & $80.53\,{\scriptstyle\pm 1.9}^{\phantom{*}}$ &  & $\mathbf{71.93}\,{\scriptstyle\pm 1.6}^{*}$ & $65.36\,{\scriptstyle\pm 1.5}^{\phantom{*}}$ \\
 & 4 &  & $\mathbf{83.08}\,{\scriptstyle\pm 1.9}^{*}$ & $80.53\,{\scriptstyle\pm 1.9}^{\phantom{*}}$ &  & $\mathbf{72.05}\,{\scriptstyle\pm 1.6}^{*}$ & $65.35\,{\scriptstyle\pm 1.6}^{\phantom{*}}$ \\
\specialrule{0.3pt}{2pt}{2pt}
PUMP & 1 & $50.02\,{\scriptstyle\pm 0.4}^{\phantom{*}}$ & $90.16\,{\scriptstyle\pm 2.0}^{\phantom{*}}$ & $\mathbf{91.47}\,{\scriptstyle\pm 1.9}^{*}$ & $49.95\,{\scriptstyle\pm 0.7}^{\phantom{*}}$ & $\mathbf{77.74}\,{\scriptstyle\pm 1.8}^{*}$ & $70.61\,{\scriptstyle\pm 6.9}^{\phantom{*}}$ \\
 & 2 &  & $90.56\,{\scriptstyle\pm 2.0}^{\phantom{*}}$ & $\mathbf{91.55}\,{\scriptstyle\pm 1.9}^{*}$ &  & $\mathbf{82.43}\,{\scriptstyle\pm 2.3}^{*}$ & $70.39\,{\scriptstyle\pm 6.8}^{\phantom{*}}$ \\
 & 3 &  & $90.62\,{\scriptstyle\pm 2.0}^{\phantom{*}}$ & $\mathbf{91.57}\,{\scriptstyle\pm 1.9}^{*}$ &  & $\mathbf{82.83}\,{\scriptstyle\pm 2.3}^{*}$ & $70.21\,{\scriptstyle\pm 6.9}^{\phantom{*}}$ \\
 & 4 &  & $90.64\,{\scriptstyle\pm 2.0}^{\phantom{*}}$ & $\mathbf{91.57}\,{\scriptstyle\pm 1.9}^{*}$ &  & $\mathbf{82.87}\,{\scriptstyle\pm 2.2}^{*}$ & $70.16\,{\scriptstyle\pm 6.9}^{\phantom{*}}$ \\
\bottomrule\end{tabular*}
\end{minipage}\end{center}
\clearpage
\subsection{Downstream prediction}
\label{app:downstream}
Random selection and NP-KNN are reference baselines; blank cells repeat their values across budgets. Better recovery or detection need not imply better downstream balanced accuracy.
\subsubsection{Full LDP}
\begin{center}\begin{minipage}{\linewidth}\centering\captionsetup{hypcap=false}
\captionof{table}{Full LDP: downstream balanced accuracy (\%). Mislabel (25\%). Mean $\pm$ split SD. Random and NP-KNN are shared across budgets.}
\label{tab:rd-downstream_ba-full}
\fontsize{9}{10}\selectfont\setlength{\tabcolsep}{2pt}\renewcommand{\arraystretch}{1.02}
\begin{tabular*}{\linewidth}{@{\extracolsep{\fill}}lcrrrr@{}}\toprule
Dataset & $\alpha$ & Random & NP-KNN & LDP-KNN & PIVOTS \\\midrule
CODRNA & 1 & {$90.87\,{\scriptstyle\pm 1.5}^{\phantom{*}}$}& {$89.28\,{\scriptstyle\pm 2.7}^{\phantom{*}}$}& {$68.43\,{\scriptstyle\pm 6.2}^{\phantom{*}}$}& {$\mathbf{89.32}\,{\scriptstyle\pm 3.1}^{*}$} \\
 & 2 & {$90.89\,{\scriptstyle\pm 1.5}^{\phantom{*}}$}&  & {$69.39\,{\scriptstyle\pm 6.8}^{\phantom{*}}$}& {$\mathbf{89.85}\,{\scriptstyle\pm 2.7}^{*}$} \\
 & 3 & {$90.87\,{\scriptstyle\pm 1.5}^{\phantom{*}}$}&  & {$68.48\,{\scriptstyle\pm 7.7}^{\phantom{*}}$}& {$\mathbf{90.25}\,{\scriptstyle\pm 2.6}^{*}$} \\
 & 4 & {$90.89\,{\scriptstyle\pm 1.5}^{\phantom{*}}$}&  & {$67.71\,{\scriptstyle\pm 8.4}^{\phantom{*}}$}& {$\mathbf{90.68}\,{\scriptstyle\pm 2.3}^{*}$} \\
\specialrule{0.3pt}{2pt}{2pt}
SVMG1 & 1 & {$89.33\,{\scriptstyle\pm 1.9}^{\phantom{*}}$}& {$93.88\,{\scriptstyle\pm 1.5}^{\phantom{*}}$}& {$78.90\,{\scriptstyle\pm 5.2}^{\phantom{*}}$}& {$\mathbf{94.31}\,{\scriptstyle\pm 1.4}^{*}$} \\
 & 2 & {$89.33\,{\scriptstyle\pm 1.9}^{\phantom{*}}$}&  & {$80.16\,{\scriptstyle\pm 4.6}^{\phantom{*}}$}& {$\mathbf{94.33}\,{\scriptstyle\pm 1.5}^{*}$} \\
 & 3 & {$89.33\,{\scriptstyle\pm 1.9}^{\phantom{*}}$}&  & {$80.61\,{\scriptstyle\pm 5.0}^{\phantom{*}}$}& {$\mathbf{94.36}\,{\scriptstyle\pm 1.6}^{*}$} \\
 & 4 & {$89.33\,{\scriptstyle\pm 1.9}^{\phantom{*}}$}&  & {$81.15\,{\scriptstyle\pm 4.9}^{\phantom{*}}$}& {$\mathbf{94.41}\,{\scriptstyle\pm 1.6}^{*}$} \\
\specialrule{0.3pt}{2pt}{2pt}
MAGIC & 1 & {$72.99\,{\scriptstyle\pm 2.6}^{\phantom{*}}$}& {$75.94\,{\scriptstyle\pm 2.3}^{\phantom{*}}$}& {$66.10\,{\scriptstyle\pm 4.2}^{\phantom{*}}$}& {$\mathbf{70.47}\,{\scriptstyle\pm 2.7}^{*}$} \\
 & 2 & {$73.00\,{\scriptstyle\pm 2.5}^{\phantom{*}}$}&  & {$66.11\,{\scriptstyle\pm 4.1}^{\phantom{*}}$}& {$\mathbf{70.95}\,{\scriptstyle\pm 2.6}^{*}$} \\
 & 3 & {$73.01\,{\scriptstyle\pm 2.6}^{\phantom{*}}$}&  & {$66.21\,{\scriptstyle\pm 4.5}^{\phantom{*}}$}& {$\mathbf{71.58}\,{\scriptstyle\pm 2.7}^{*}$} \\
 & 4 & {$73.05\,{\scriptstyle\pm 2.6}^{\phantom{*}}$}&  & {$67.15\,{\scriptstyle\pm 3.6}^{\phantom{*}}$}& {$\mathbf{71.88}\,{\scriptstyle\pm 2.6}^{*}$} \\
\specialrule{0.3pt}{2pt}{2pt}
SKIN & 1 & {$94.92\,{\scriptstyle\pm 1.7}^{\phantom{*}}$}& {$93.97\,{\scriptstyle\pm 3.1}^{\phantom{*}}$}& {$93.25\,{\scriptstyle\pm 4.3}^{\phantom{*}}$}& {$\mathbf{95.18}\,{\scriptstyle\pm 1.7}^{\phantom{*}}$} \\
 & 2 & {$94.92\,{\scriptstyle\pm 1.7}^{\phantom{*}}$}&  & {$95.09\,{\scriptstyle\pm 1.3}^{\phantom{*}}$}& {$\mathbf{95.18}\,{\scriptstyle\pm 1.8}^{\phantom{*}}$} \\
 & 3 & {$94.92\,{\scriptstyle\pm 1.7}^{\phantom{*}}$}&  & {$\mathbf{95.37}\,{\scriptstyle\pm 0.9}^{\phantom{*}}$}& {$95.11\,{\scriptstyle\pm 1.7}^{\phantom{*}}$} \\
 & 4 & {$94.93\,{\scriptstyle\pm 1.7}^{\phantom{*}}$}&  & {$\mathbf{95.51}\,{\scriptstyle\pm 1.0}^{\phantom{*}}$}& {$95.10\,{\scriptstyle\pm 1.7}^{\phantom{*}}$} \\
\specialrule{0.3pt}{2pt}{2pt}
PHON & 1 & {$73.37\,{\scriptstyle\pm 1.5}^{\phantom{*}}$}& {$74.68\,{\scriptstyle\pm 1.5}^{\phantom{*}}$}& {$73.16\,{\scriptstyle\pm 2.0}^{\phantom{*}}$}& {$\mathbf{73.99}\,{\scriptstyle\pm 1.4}^{\phantom{*}}$} \\
 & 2 & {$73.37\,{\scriptstyle\pm 1.5}^{\phantom{*}}$}&  & {$73.37\,{\scriptstyle\pm 1.7}^{\phantom{*}}$}& {$\mathbf{74.03}\,{\scriptstyle\pm 1.4}^{\phantom{*}}$} \\
 & 3 & {$73.38\,{\scriptstyle\pm 1.5}^{\phantom{*}}$}&  & {$73.73\,{\scriptstyle\pm 1.5}^{\phantom{*}}$}& {$\mathbf{74.16}\,{\scriptstyle\pm 1.4}^{\phantom{*}}$} \\
 & 4 & {$73.37\,{\scriptstyle\pm 1.5}^{\phantom{*}}$}&  & {$73.94\,{\scriptstyle\pm 1.4}^{\phantom{*}}$}& {$\mathbf{74.12}\,{\scriptstyle\pm 1.5}^{\phantom{*}}$} \\
\specialrule{0.3pt}{2pt}{2pt}
WATER & 1 & {$50.53\,{\scriptstyle\pm 1.4}^{\phantom{*}}$}& {$50.07\,{\scriptstyle\pm 2.1}^{\phantom{*}}$}& {$50.31\,{\scriptstyle\pm 1.3}^{\phantom{*}}$}& {$\mathbf{50.50}\,{\scriptstyle\pm 1.8}^{\phantom{*}}$} \\
 & 2 & {$50.53\,{\scriptstyle\pm 1.4}^{\phantom{*}}$}&  & {$\mathbf{50.78}\,{\scriptstyle\pm 1.1}^{\phantom{*}}$}& {$50.54\,{\scriptstyle\pm 1.8}^{\phantom{*}}$} \\
 & 3 & {$50.53\,{\scriptstyle\pm 1.4}^{\phantom{*}}$}&  & {$\mathbf{50.66}\,{\scriptstyle\pm 1.4}^{\phantom{*}}$}& {$50.51\,{\scriptstyle\pm 1.8}^{\phantom{*}}$} \\
 & 4 & {$50.53\,{\scriptstyle\pm 1.4}^{\phantom{*}}$}&  & {$49.98\,{\scriptstyle\pm 1.4}^{\phantom{*}}$}& {$\mathbf{50.52}\,{\scriptstyle\pm 1.8}^{\phantom{*}}$} \\
\specialrule{0.3pt}{2pt}{2pt}
CALIF & 1 & {$80.41\,{\scriptstyle\pm 1.9}^{\phantom{*}}$}& {$79.97\,{\scriptstyle\pm 3.5}^{\phantom{*}}$}& {$68.29\,{\scriptstyle\pm 6.4}^{\phantom{*}}$}& {$\mathbf{78.59}\,{\scriptstyle\pm 2.2}^{*}$} \\
 & 2 & {$80.41\,{\scriptstyle\pm 1.9}^{\phantom{*}}$}&  & {$67.83\,{\scriptstyle\pm 6.8}^{\phantom{*}}$}& {$\mathbf{78.89}\,{\scriptstyle\pm 2.1}^{*}$} \\
 & 3 & {$80.40\,{\scriptstyle\pm 1.9}^{\phantom{*}}$}&  & {$67.94\,{\scriptstyle\pm 6.4}^{\phantom{*}}$}& {$\mathbf{79.19}\,{\scriptstyle\pm 2.2}^{*}$} \\
 & 4 & {$80.38\,{\scriptstyle\pm 1.9}^{\phantom{*}}$}&  & {$67.14\,{\scriptstyle\pm 6.0}^{\phantom{*}}$}& {$\mathbf{79.46}\,{\scriptstyle\pm 2.2}^{*}$} \\
\specialrule{0.3pt}{2pt}{2pt}
HOUSE8L & 1 & {$76.76\,{\scriptstyle\pm 1.2}^{\phantom{*}}$}& {$78.19\,{\scriptstyle\pm 2.3}^{\phantom{*}}$}& {$67.55\,{\scriptstyle\pm 4.1}^{\phantom{*}}$}& {$\mathbf{75.12}\,{\scriptstyle\pm 2.6}^{*}$} \\
 & 2 & {$76.76\,{\scriptstyle\pm 1.2}^{\phantom{*}}$}&  & {$67.27\,{\scriptstyle\pm 4.0}^{\phantom{*}}$}& {$\mathbf{75.43}\,{\scriptstyle\pm 2.8}^{*}$} \\
 & 3 & {$76.74\,{\scriptstyle\pm 1.2}^{\phantom{*}}$}&  & {$66.97\,{\scriptstyle\pm 4.3}^{\phantom{*}}$}& {$\mathbf{75.59}\,{\scriptstyle\pm 2.7}^{*}$} \\
 & 4 & {$76.73\,{\scriptstyle\pm 1.2}^{\phantom{*}}$}&  & {$67.44\,{\scriptstyle\pm 4.4}^{\phantom{*}}$}& {$\mathbf{75.77}\,{\scriptstyle\pm 2.7}^{*}$} \\
\specialrule{0.3pt}{2pt}{2pt}
PUMP & 1 & {$85.73\,{\scriptstyle\pm 1.5}^{\phantom{*}}$}& {$86.10\,{\scriptstyle\pm 1.7}^{\phantom{*}}$}& {$82.11\,{\scriptstyle\pm 2.3}^{\phantom{*}}$}& {$\mathbf{84.70}\,{\scriptstyle\pm 2.0}^{*}$} \\
 & 2 & {$85.73\,{\scriptstyle\pm 1.5}^{\phantom{*}}$}&  & {$81.71\,{\scriptstyle\pm 2.9}^{\phantom{*}}$}& {$\mathbf{84.88}\,{\scriptstyle\pm 1.8}^{*}$} \\
 & 3 & {$85.73\,{\scriptstyle\pm 1.5}^{\phantom{*}}$}&  & {$81.76\,{\scriptstyle\pm 3.5}^{\phantom{*}}$}& {$\mathbf{85.03}\,{\scriptstyle\pm 1.8}^{*}$} \\
 & 4 & {$85.72\,{\scriptstyle\pm 1.5}^{\phantom{*}}$}&  & {$81.96\,{\scriptstyle\pm 2.8}^{\phantom{*}}$}& {$\mathbf{85.15}\,{\scriptstyle\pm 1.8}^{*}$} \\
\bottomrule\end{tabular*}
\end{minipage}\end{center}
\clearpage
\begin{center}\begin{minipage}{\linewidth}\centering\captionsetup{hypcap=false}
\captionof{table}{Full LDP: downstream balanced accuracy (\%). Feature corruption (25\%). Mean $\pm$ split SD. Random and NP-KNN are shared across budgets.}
\label{tab:rd-downstream_ba-full-feature}
\fontsize{9}{10}\selectfont\setlength{\tabcolsep}{2pt}\renewcommand{\arraystretch}{1.02}
\begin{tabular*}{\linewidth}{@{\extracolsep{\fill}}lcrrrr@{}}\toprule
Dataset & $\alpha$ & Random & NP-KNN & LDP-KNN & PIVOTS \\\midrule
CODRNA & 1 & {$87.04\,{\scriptstyle\pm 2.1}^{\phantom{*}}$}& {$85.75\,{\scriptstyle\pm 4.2}^{\phantom{*}}$}& {$76.76\,{\scriptstyle\pm 7.4}^{\phantom{*}}$}& {$\mathbf{93.92}\,{\scriptstyle\pm 1.2}^{*}$} \\
 & 2 & {$87.04\,{\scriptstyle\pm 2.1}^{\phantom{*}}$}&  & {$75.88\,{\scriptstyle\pm 7.8}^{\phantom{*}}$}& {$\mathbf{93.99}\,{\scriptstyle\pm 1.2}^{*}$} \\
 & 3 & {$87.05\,{\scriptstyle\pm 2.1}^{\phantom{*}}$}&  & {$74.13\,{\scriptstyle\pm 8.5}^{\phantom{*}}$}& {$\mathbf{94.07}\,{\scriptstyle\pm 1.2}^{*}$} \\
 & 4 & {$87.04\,{\scriptstyle\pm 2.1}^{\phantom{*}}$}&  & {$72.56\,{\scriptstyle\pm 8.8}^{\phantom{*}}$}& {$\mathbf{94.08}\,{\scriptstyle\pm 1.2}^{*}$} \\
\specialrule{0.3pt}{2pt}{2pt}
SVMG1 & 1 & {$92.55\,{\scriptstyle\pm 1.4}^{\phantom{*}}$}& {$91.82\,{\scriptstyle\pm 1.4}^{\phantom{*}}$}& {$84.16\,{\scriptstyle\pm 4.1}^{\phantom{*}}$}& {$\mathbf{94.27}\,{\scriptstyle\pm 1.3}^{*}$} \\
 & 2 & {$92.55\,{\scriptstyle\pm 1.4}^{\phantom{*}}$}&  & {$84.85\,{\scriptstyle\pm 3.3}^{\phantom{*}}$}& {$\mathbf{94.31}\,{\scriptstyle\pm 1.2}^{*}$} \\
 & 3 & {$92.54\,{\scriptstyle\pm 1.4}^{\phantom{*}}$}&  & {$85.23\,{\scriptstyle\pm 3.4}^{\phantom{*}}$}& {$\mathbf{94.32}\,{\scriptstyle\pm 1.2}^{*}$} \\
 & 4 & {$92.54\,{\scriptstyle\pm 1.4}^{\phantom{*}}$}&  & {$85.23\,{\scriptstyle\pm 3.6}^{\phantom{*}}$}& {$\mathbf{94.34}\,{\scriptstyle\pm 1.2}^{*}$} \\
\specialrule{0.3pt}{2pt}{2pt}
MAGIC & 1 & {$75.09\,{\scriptstyle\pm 2.1}^{\phantom{*}}$}& {$76.58\,{\scriptstyle\pm 2.0}^{\phantom{*}}$}& {$70.10\,{\scriptstyle\pm 3.7}^{\phantom{*}}$}& {$\mathbf{73.01}\,{\scriptstyle\pm 2.0}^{\phantom{*}}$} \\
 & 2 & {$75.09\,{\scriptstyle\pm 2.1}^{\phantom{*}}$}&  & {$69.88\,{\scriptstyle\pm 4.4}^{\phantom{*}}$}& {$\mathbf{73.14}\,{\scriptstyle\pm 1.8}^{\phantom{*}}$} \\
 & 3 & {$75.09\,{\scriptstyle\pm 2.1}^{\phantom{*}}$}&  & {$70.05\,{\scriptstyle\pm 3.6}^{\phantom{*}}$}& {$\mathbf{73.27}\,{\scriptstyle\pm 1.9}^{\phantom{*}}$} \\
 & 4 & {$75.08\,{\scriptstyle\pm 2.1}^{\phantom{*}}$}&  & {$70.24\,{\scriptstyle\pm 3.7}^{\phantom{*}}$}& {$\mathbf{73.34}\,{\scriptstyle\pm 1.8}^{*}$} \\
\specialrule{0.3pt}{2pt}{2pt}
SKIN & 1 & {$93.64\,{\scriptstyle\pm 1.1}^{\phantom{*}}$}& {$92.07\,{\scriptstyle\pm 2.7}^{\phantom{*}}$}& {$\mathbf{95.03}\,{\scriptstyle\pm 0.9}^{\phantom{*}}$}& {$94.90\,{\scriptstyle\pm 1.7}^{\phantom{*}}$} \\
 & 2 & {$93.64\,{\scriptstyle\pm 1.1}^{\phantom{*}}$}&  & {$\mathbf{95.24}\,{\scriptstyle\pm 0.8}^{\phantom{*}}$}& {$94.90\,{\scriptstyle\pm 1.8}^{\phantom{*}}$} \\
 & 3 & {$93.64\,{\scriptstyle\pm 1.1}^{\phantom{*}}$}&  & {$\mathbf{95.27}\,{\scriptstyle\pm 0.8}^{\phantom{*}}$}& {$94.77\,{\scriptstyle\pm 1.8}^{\phantom{*}}$} \\
 & 4 & {$93.65\,{\scriptstyle\pm 1.1}^{\phantom{*}}$}&  & {$\mathbf{95.31}\,{\scriptstyle\pm 0.8}^{\phantom{*}}$}& {$94.75\,{\scriptstyle\pm 1.8}^{\phantom{*}}$} \\
\specialrule{0.3pt}{2pt}{2pt}
PHON & 1 & {$73.86\,{\scriptstyle\pm 1.8}^{\phantom{*}}$}& {$74.96\,{\scriptstyle\pm 1.9}^{\phantom{*}}$}& {$74.23\,{\scriptstyle\pm 1.6}^{\phantom{*}}$}& {$\mathbf{74.51}\,{\scriptstyle\pm 1.6}^{\phantom{*}}$} \\
 & 2 & {$73.86\,{\scriptstyle\pm 1.8}^{\phantom{*}}$}&  & {$74.24\,{\scriptstyle\pm 1.5}^{\phantom{*}}$}& {$\mathbf{74.56}\,{\scriptstyle\pm 1.7}^{\phantom{*}}$} \\
 & 3 & {$73.86\,{\scriptstyle\pm 1.8}^{\phantom{*}}$}&  & {$74.24\,{\scriptstyle\pm 1.5}^{\phantom{*}}$}& {$\mathbf{74.65}\,{\scriptstyle\pm 1.9}^{\phantom{*}}$} \\
 & 4 & {$73.86\,{\scriptstyle\pm 1.8}^{\phantom{*}}$}&  & {$74.29\,{\scriptstyle\pm 1.6}^{\phantom{*}}$}& {$\mathbf{74.60}\,{\scriptstyle\pm 1.9}^{\phantom{*}}$} \\
\specialrule{0.3pt}{2pt}{2pt}
WATER & 1 & {$50.16\,{\scriptstyle\pm 0.6}^{\phantom{*}}$}& {$50.17\,{\scriptstyle\pm 2.4}^{\phantom{*}}$}& {$\mathbf{50.56}\,{\scriptstyle\pm 1.2}^{\phantom{*}}$}& {$50.53\,{\scriptstyle\pm 1.1}^{\phantom{*}}$} \\
 & 2 & {$50.16\,{\scriptstyle\pm 0.6}^{\phantom{*}}$}&  & {$\mathbf{50.57}\,{\scriptstyle\pm 1.3}^{\phantom{*}}$}& {$50.52\,{\scriptstyle\pm 1.1}^{\phantom{*}}$} \\
 & 3 & {$50.16\,{\scriptstyle\pm 0.6}^{\phantom{*}}$}&  & {$50.29\,{\scriptstyle\pm 1.5}^{\phantom{*}}$}& {$\mathbf{50.54}\,{\scriptstyle\pm 1.2}^{\phantom{*}}$} \\
 & 4 & {$50.16\,{\scriptstyle\pm 0.6}^{\phantom{*}}$}&  & {$50.45\,{\scriptstyle\pm 1.4}^{\phantom{*}}$}& {$\mathbf{50.58}\,{\scriptstyle\pm 1.2}^{\phantom{*}}$} \\
\specialrule{0.3pt}{2pt}{2pt}
CALIF & 1 & {$78.01\,{\scriptstyle\pm 2.4}^{\phantom{*}}$}& {$77.53\,{\scriptstyle\pm 3.3}^{\phantom{*}}$}& {$71.50\,{\scriptstyle\pm 4.0}^{\phantom{*}}$}& {$\mathbf{81.32}\,{\scriptstyle\pm 1.7}^{*}$} \\
 & 2 & {$78.01\,{\scriptstyle\pm 2.4}^{\phantom{*}}$}&  & {$71.60\,{\scriptstyle\pm 4.5}^{\phantom{*}}$}& {$\mathbf{81.30}\,{\scriptstyle\pm 1.7}^{*}$} \\
 & 3 & {$78.00\,{\scriptstyle\pm 2.4}^{\phantom{*}}$}&  & {$71.91\,{\scriptstyle\pm 4.3}^{\phantom{*}}$}& {$\mathbf{81.33}\,{\scriptstyle\pm 1.8}^{*}$} \\
 & 4 & {$77.98\,{\scriptstyle\pm 2.4}^{\phantom{*}}$}&  & {$71.44\,{\scriptstyle\pm 4.6}^{\phantom{*}}$}& {$\mathbf{81.29}\,{\scriptstyle\pm 1.7}^{*}$} \\
\specialrule{0.3pt}{2pt}{2pt}
HOUSE8L & 1 & {$78.23\,{\scriptstyle\pm 1.5}^{\phantom{*}}$}& {$77.30\,{\scriptstyle\pm 2.4}^{\phantom{*}}$}& {$71.21\,{\scriptstyle\pm 3.2}^{\phantom{*}}$}& {$\mathbf{77.86}\,{\scriptstyle\pm 1.8}^{*}$} \\
 & 2 & {$78.23\,{\scriptstyle\pm 1.5}^{\phantom{*}}$}&  & {$71.19\,{\scriptstyle\pm 3.1}^{\phantom{*}}$}& {$\mathbf{77.85}\,{\scriptstyle\pm 1.8}^{*}$} \\
 & 3 & {$78.22\,{\scriptstyle\pm 1.5}^{\phantom{*}}$}&  & {$71.28\,{\scriptstyle\pm 3.0}^{\phantom{*}}$}& {$\mathbf{77.82}\,{\scriptstyle\pm 1.9}^{*}$} \\
 & 4 & {$78.21\,{\scriptstyle\pm 1.5}^{\phantom{*}}$}&  & {$71.28\,{\scriptstyle\pm 3.1}^{\phantom{*}}$}& {$\mathbf{77.83}\,{\scriptstyle\pm 2.0}^{*}$} \\
\specialrule{0.3pt}{2pt}{2pt}
PUMP & 1 & {$85.76\,{\scriptstyle\pm 1.0}^{\phantom{*}}$}& {$85.43\,{\scriptstyle\pm 1.6}^{\phantom{*}}$}& {$84.10\,{\scriptstyle\pm 2.2}^{\phantom{*}}$}& {$\mathbf{85.49}\,{\scriptstyle\pm 1.6}^{\phantom{*}}$} \\
 & 2 & {$85.76\,{\scriptstyle\pm 1.0}^{\phantom{*}}$}&  & {$84.16\,{\scriptstyle\pm 1.9}^{\phantom{*}}$}& {$\mathbf{85.51}\,{\scriptstyle\pm 1.6}^{\phantom{*}}$} \\
 & 3 & {$85.76\,{\scriptstyle\pm 1.0}^{\phantom{*}}$}&  & {$84.33\,{\scriptstyle\pm 1.9}^{\phantom{*}}$}& {$\mathbf{85.56}\,{\scriptstyle\pm 1.5}^{\phantom{*}}$} \\
 & 4 & {$85.75\,{\scriptstyle\pm 1.0}^{\phantom{*}}$}&  & {$84.47\,{\scriptstyle\pm 2.0}^{\phantom{*}}$}& {$\mathbf{85.59}\,{\scriptstyle\pm 1.4}^{\phantom{*}}$} \\
\bottomrule\end{tabular*}
\end{minipage}\end{center}
\clearpage
\subsubsection{Semi-LDP}
\begin{center}\begin{minipage}{\linewidth}\centering\captionsetup{hypcap=false}
\captionof{table}{Semi-LDP: downstream balanced accuracy (\%). Mislabel (25\%). Mean $\pm$ split SD. Random and NP-KNN are shared across budgets.}
\label{tab:rd-downstream_ba-semi}
\fontsize{9}{10}\selectfont\setlength{\tabcolsep}{2pt}\renewcommand{\arraystretch}{1.02}
\begin{tabular*}{\linewidth}{@{\extracolsep{\fill}}lcrrrr@{}}\toprule
Dataset & $\alpha$ & Random & NP-KNN & LDP-KNN & PIVOTS \\\midrule
CODRNA & 1 & {$91.82\,{\scriptstyle\pm 1.5}^{\phantom{*}}$}& {$89.28\,{\scriptstyle\pm 2.7}^{\phantom{*}}$}& {$69.69\,{\scriptstyle\pm 11.3}^{\phantom{*}}$}& {$\mathbf{89.70}\,{\scriptstyle\pm 2.2}^{*}$} \\
 & 2 & {$91.82\,{\scriptstyle\pm 1.5}^{\phantom{*}}$}&  & {$68.05\,{\scriptstyle\pm 9.9}^{\phantom{*}}$}& {$\mathbf{89.73}\,{\scriptstyle\pm 2.2}^{*}$} \\
 & 3 & {$91.82\,{\scriptstyle\pm 1.5}^{\phantom{*}}$}&  & {$67.74\,{\scriptstyle\pm 9.7}^{\phantom{*}}$}& {$\mathbf{89.65}\,{\scriptstyle\pm 2.3}^{*}$} \\
 & 4 & {$91.81\,{\scriptstyle\pm 1.5}^{\phantom{*}}$}&  & {$67.52\,{\scriptstyle\pm 10.1}^{\phantom{*}}$}& {$\mathbf{89.61}\,{\scriptstyle\pm 2.3}^{*}$} \\
\specialrule{0.3pt}{2pt}{2pt}
SVMG1 & 1 & {$89.29\,{\scriptstyle\pm 1.9}^{\phantom{*}}$}& {$93.88\,{\scriptstyle\pm 1.5}^{\phantom{*}}$}& {$79.65\,{\scriptstyle\pm 4.7}^{\phantom{*}}$}& {$\mathbf{93.91}\,{\scriptstyle\pm 1.1}^{*}$} \\
 & 2 & {$89.29\,{\scriptstyle\pm 1.9}^{\phantom{*}}$}&  & {$81.47\,{\scriptstyle\pm 4.1}^{\phantom{*}}$}& {$\mathbf{93.88}\,{\scriptstyle\pm 1.1}^{*}$} \\
 & 3 & {$89.29\,{\scriptstyle\pm 1.9}^{\phantom{*}}$}&  & {$82.43\,{\scriptstyle\pm 4.0}^{\phantom{*}}$}& {$\mathbf{93.89}\,{\scriptstyle\pm 1.1}^{*}$} \\
 & 4 & {$89.28\,{\scriptstyle\pm 1.9}^{\phantom{*}}$}&  & {$83.17\,{\scriptstyle\pm 3.9}^{\phantom{*}}$}& {$\mathbf{93.88}\,{\scriptstyle\pm 1.0}^{*}$} \\
\specialrule{0.3pt}{2pt}{2pt}
MAGIC & 1 & {$73.06\,{\scriptstyle\pm 2.5}^{\phantom{*}}$}& {$75.94\,{\scriptstyle\pm 2.3}^{\phantom{*}}$}& {$68.05\,{\scriptstyle\pm 5.0}^{\phantom{*}}$}& {$\mathbf{69.25}\,{\scriptstyle\pm 3.1}^{\phantom{*}}$} \\
 & 2 & {$73.03\,{\scriptstyle\pm 2.5}^{\phantom{*}}$}&  & {$68.64\,{\scriptstyle\pm 5.0}^{\phantom{*}}$}& {$\mathbf{69.13}\,{\scriptstyle\pm 3.2}^{\phantom{*}}$} \\
 & 3 & {$72.99\,{\scriptstyle\pm 2.5}^{\phantom{*}}$}&  & {$\mathbf{69.18}\,{\scriptstyle\pm 4.6}^{\phantom{*}}$}& {$69.09\,{\scriptstyle\pm 3.0}^{\phantom{*}}$} \\
 & 4 & {$72.97\,{\scriptstyle\pm 2.5}^{\phantom{*}}$}&  & {$68.74\,{\scriptstyle\pm 5.1}^{\phantom{*}}$}& {$\mathbf{69.37}\,{\scriptstyle\pm 2.9}^{\phantom{*}}$} \\
\specialrule{0.3pt}{2pt}{2pt}
SKIN & 1 & {$94.93\,{\scriptstyle\pm 1.7}^{\phantom{*}}$}& {$93.97\,{\scriptstyle\pm 3.1}^{\phantom{*}}$}& {$94.38\,{\scriptstyle\pm 2.1}^{\phantom{*}}$}& {$\mathbf{95.19}\,{\scriptstyle\pm 1.7}^{\phantom{*}}$} \\
 & 2 & {$94.93\,{\scriptstyle\pm 1.7}^{\phantom{*}}$}&  & {$94.88\,{\scriptstyle\pm 1.3}^{\phantom{*}}$}& {$\mathbf{95.23}\,{\scriptstyle\pm 1.7}^{\phantom{*}}$} \\
 & 3 & {$94.94\,{\scriptstyle\pm 1.7}^{\phantom{*}}$}&  & {$94.66\,{\scriptstyle\pm 1.7}^{\phantom{*}}$}& {$\mathbf{95.21}\,{\scriptstyle\pm 1.7}^{*}$} \\
 & 4 & {$94.94\,{\scriptstyle\pm 1.7}^{\phantom{*}}$}&  & {$94.69\,{\scriptstyle\pm 1.7}^{\phantom{*}}$}& {$\mathbf{95.20}\,{\scriptstyle\pm 1.7}^{*}$} \\
\specialrule{0.3pt}{2pt}{2pt}
PHON & 1 & {$73.41\,{\scriptstyle\pm 1.5}^{\phantom{*}}$}& {$74.68\,{\scriptstyle\pm 1.5}^{\phantom{*}}$}& {$71.23\,{\scriptstyle\pm 3.9}^{\phantom{*}}$}& {$\mathbf{73.61}\,{\scriptstyle\pm 1.4}^{\phantom{*}}$} \\
 & 2 & {$73.40\,{\scriptstyle\pm 1.5}^{\phantom{*}}$}&  & {$72.10\,{\scriptstyle\pm 2.3}^{\phantom{*}}$}& {$\mathbf{73.73}\,{\scriptstyle\pm 1.5}^{\phantom{*}}$} \\
 & 3 & {$73.41\,{\scriptstyle\pm 1.5}^{\phantom{*}}$}&  & {$72.77\,{\scriptstyle\pm 1.6}^{\phantom{*}}$}& {$\mathbf{73.81}\,{\scriptstyle\pm 1.5}^{\phantom{*}}$} \\
 & 4 & {$73.41\,{\scriptstyle\pm 1.5}^{\phantom{*}}$}&  & {$73.18\,{\scriptstyle\pm 1.6}^{\phantom{*}}$}& {$\mathbf{73.80}\,{\scriptstyle\pm 1.6}^{\phantom{*}}$} \\
\specialrule{0.3pt}{2pt}{2pt}
WATER & 1 & {$50.62\,{\scriptstyle\pm 1.6}^{\phantom{*}}$}& {$50.07\,{\scriptstyle\pm 2.1}^{\phantom{*}}$}& {$50.47\,{\scriptstyle\pm 2.1}^{\phantom{*}}$}& {$\mathbf{51.06}\,{\scriptstyle\pm 1.4}^{\phantom{*}}$} \\
 & 2 & {$50.62\,{\scriptstyle\pm 1.6}^{\phantom{*}}$}&  & {$50.63\,{\scriptstyle\pm 1.9}^{\phantom{*}}$}& {$\mathbf{51.06}\,{\scriptstyle\pm 1.3}^{\phantom{*}}$} \\
 & 3 & {$50.62\,{\scriptstyle\pm 1.6}^{\phantom{*}}$}&  & {$50.46\,{\scriptstyle\pm 2.2}^{\phantom{*}}$}& {$\mathbf{51.07}\,{\scriptstyle\pm 1.4}^{\phantom{*}}$} \\
 & 4 & {$50.62\,{\scriptstyle\pm 1.6}^{\phantom{*}}$}&  & {$50.47\,{\scriptstyle\pm 2.2}^{\phantom{*}}$}& {$\mathbf{50.99}\,{\scriptstyle\pm 1.3}^{\phantom{*}}$} \\
\specialrule{0.3pt}{2pt}{2pt}
CALIF & 1 & {$80.68\,{\scriptstyle\pm 1.8}^{\phantom{*}}$}& {$79.97\,{\scriptstyle\pm 3.5}^{\phantom{*}}$}& {$68.17\,{\scriptstyle\pm 4.5}^{\phantom{*}}$}& {$\mathbf{76.28}\,{\scriptstyle\pm 3.9}^{*}$} \\
 & 2 & {$80.68\,{\scriptstyle\pm 1.8}^{\phantom{*}}$}&  & {$68.33\,{\scriptstyle\pm 5.0}^{\phantom{*}}$}& {$\mathbf{76.14}\,{\scriptstyle\pm 3.9}^{*}$} \\
 & 3 & {$80.68\,{\scriptstyle\pm 1.8}^{\phantom{*}}$}&  & {$68.68\,{\scriptstyle\pm 5.3}^{\phantom{*}}$}& {$\mathbf{76.20}\,{\scriptstyle\pm 3.9}^{*}$} \\
 & 4 & {$80.68\,{\scriptstyle\pm 1.8}^{\phantom{*}}$}&  & {$68.82\,{\scriptstyle\pm 5.3}^{\phantom{*}}$}& {$\mathbf{76.16}\,{\scriptstyle\pm 4.0}^{*}$} \\
\specialrule{0.3pt}{2pt}{2pt}
HOUSE8L & 1 & {$76.86\,{\scriptstyle\pm 1.2}^{\phantom{*}}$}& {$78.19\,{\scriptstyle\pm 2.3}^{\phantom{*}}$}& {$68.21\,{\scriptstyle\pm 3.1}^{\phantom{*}}$}& {$\mathbf{76.17}\,{\scriptstyle\pm 2.1}^{*}$} \\
 & 2 & {$76.85\,{\scriptstyle\pm 1.2}^{\phantom{*}}$}&  & {$68.22\,{\scriptstyle\pm 3.1}^{\phantom{*}}$}& {$\mathbf{75.96}\,{\scriptstyle\pm 2.1}^{*}$} \\
 & 3 & {$76.83\,{\scriptstyle\pm 1.2}^{\phantom{*}}$}&  & {$68.32\,{\scriptstyle\pm 2.7}^{\phantom{*}}$}& {$\mathbf{75.92}\,{\scriptstyle\pm 2.2}^{*}$} \\
 & 4 & {$76.83\,{\scriptstyle\pm 1.2}^{\phantom{*}}$}&  & {$68.12\,{\scriptstyle\pm 2.7}^{\phantom{*}}$}& {$\mathbf{76.21}\,{\scriptstyle\pm 2.0}^{*}$} \\
\specialrule{0.3pt}{2pt}{2pt}
PUMP & 1 & {$85.80\,{\scriptstyle\pm 1.5}^{\phantom{*}}$}& {$86.10\,{\scriptstyle\pm 1.7}^{\phantom{*}}$}& {$81.45\,{\scriptstyle\pm 3.1}^{\phantom{*}}$}& {$\mathbf{82.22}\,{\scriptstyle\pm 2.3}^{\phantom{*}}$} \\
 & 2 & {$85.80\,{\scriptstyle\pm 1.5}^{\phantom{*}}$}&  & {$82.07\,{\scriptstyle\pm 2.4}^{\phantom{*}}$}& {$\mathbf{82.24}\,{\scriptstyle\pm 2.3}^{\phantom{*}}$} \\
 & 3 & {$85.79\,{\scriptstyle\pm 1.5}^{\phantom{*}}$}&  & {$\mathbf{82.26}\,{\scriptstyle\pm 2.1}^{\phantom{*}}$}& {$82.15\,{\scriptstyle\pm 2.3}^{\phantom{*}}$} \\
 & 4 & {$85.78\,{\scriptstyle\pm 1.5}^{\phantom{*}}$}&  & {$\mathbf{82.78}\,{\scriptstyle\pm 1.9}^{\phantom{*}}$}& {$82.10\,{\scriptstyle\pm 2.5}^{\phantom{*}}$} \\
\bottomrule\end{tabular*}
\end{minipage}\end{center}
\clearpage
\begin{center}\begin{minipage}{\linewidth}\centering\captionsetup{hypcap=false}
\captionof{table}{Semi-LDP: downstream balanced accuracy (\%). Feature corruption (25\%). Mean $\pm$ split SD. Random and NP-KNN are shared across budgets.}
\label{tab:rd-downstream_ba-semi-feature}
\fontsize{9}{10}\selectfont\setlength{\tabcolsep}{2pt}\renewcommand{\arraystretch}{1.02}
\begin{tabular*}{\linewidth}{@{\extracolsep{\fill}}lcrrrr@{}}\toprule
Dataset & $\alpha$ & Random & NP-KNN & LDP-KNN & PIVOTS \\\midrule
CODRNA & 1 & {$87.92\,{\scriptstyle\pm 2.2}^{\phantom{*}}$}& {$85.75\,{\scriptstyle\pm 4.2}^{\phantom{*}}$}& {$77.71\,{\scriptstyle\pm 10.3}^{\phantom{*}}$}& {$\mathbf{93.84}\,{\scriptstyle\pm 0.9}^{*}$} \\
 & 2 & {$87.91\,{\scriptstyle\pm 2.1}^{\phantom{*}}$}&  & {$76.42\,{\scriptstyle\pm 9.7}^{\phantom{*}}$}& {$\mathbf{93.88}\,{\scriptstyle\pm 0.9}^{*}$} \\
 & 3 & {$87.90\,{\scriptstyle\pm 2.1}^{\phantom{*}}$}&  & {$76.12\,{\scriptstyle\pm 9.8}^{\phantom{*}}$}& {$\mathbf{93.87}\,{\scriptstyle\pm 0.9}^{*}$} \\
 & 4 & {$87.90\,{\scriptstyle\pm 2.1}^{\phantom{*}}$}&  & {$75.62\,{\scriptstyle\pm 9.6}^{\phantom{*}}$}& {$\mathbf{93.85}\,{\scriptstyle\pm 0.9}^{*}$} \\
\specialrule{0.3pt}{2pt}{2pt}
SVMG1 & 1 & {$92.54\,{\scriptstyle\pm 1.4}^{\phantom{*}}$}& {$91.82\,{\scriptstyle\pm 1.4}^{\phantom{*}}$}& {$81.36\,{\scriptstyle\pm 3.9}^{\phantom{*}}$}& {$\mathbf{94.18}\,{\scriptstyle\pm 1.2}^{*}$} \\
 & 2 & {$92.54\,{\scriptstyle\pm 1.4}^{\phantom{*}}$}&  & {$83.41\,{\scriptstyle\pm 3.4}^{\phantom{*}}$}& {$\mathbf{94.19}\,{\scriptstyle\pm 1.2}^{*}$} \\
 & 3 & {$92.54\,{\scriptstyle\pm 1.4}^{\phantom{*}}$}&  & {$84.63\,{\scriptstyle\pm 3.1}^{\phantom{*}}$}& {$\mathbf{94.17}\,{\scriptstyle\pm 1.3}^{*}$} \\
 & 4 & {$92.53\,{\scriptstyle\pm 1.4}^{\phantom{*}}$}&  & {$85.34\,{\scriptstyle\pm 3.1}^{\phantom{*}}$}& {$\mathbf{94.16}\,{\scriptstyle\pm 1.3}^{*}$} \\
\specialrule{0.3pt}{2pt}{2pt}
MAGIC & 1 & {$75.07\,{\scriptstyle\pm 2.0}^{\phantom{*}}$}& {$76.58\,{\scriptstyle\pm 2.0}^{\phantom{*}}$}& {$71.63\,{\scriptstyle\pm 3.3}^{\phantom{*}}$}& {$\mathbf{72.74}\,{\scriptstyle\pm 1.9}^{\phantom{*}}$} \\
 & 2 & {$75.07\,{\scriptstyle\pm 2.0}^{\phantom{*}}$}&  & {$71.45\,{\scriptstyle\pm 3.2}^{\phantom{*}}$}& {$\mathbf{72.40}\,{\scriptstyle\pm 2.3}^{\phantom{*}}$} \\
 & 3 & {$75.06\,{\scriptstyle\pm 2.0}^{\phantom{*}}$}&  & {$71.64\,{\scriptstyle\pm 3.1}^{\phantom{*}}$}& {$\mathbf{72.22}\,{\scriptstyle\pm 2.5}^{\phantom{*}}$} \\
 & 4 & {$75.06\,{\scriptstyle\pm 2.0}^{\phantom{*}}$}&  & {$72.06\,{\scriptstyle\pm 2.9}^{\phantom{*}}$}& {$\mathbf{72.43}\,{\scriptstyle\pm 2.5}^{\phantom{*}}$} \\
\specialrule{0.3pt}{2pt}{2pt}
SKIN & 1 & {$93.64\,{\scriptstyle\pm 1.1}^{\phantom{*}}$}& {$92.07\,{\scriptstyle\pm 2.7}^{\phantom{*}}$}& {$94.68\,{\scriptstyle\pm 1.0}^{\phantom{*}}$}& {$\mathbf{95.07}\,{\scriptstyle\pm 1.9}^{\phantom{*}}$} \\
 & 2 & {$93.64\,{\scriptstyle\pm 1.1}^{\phantom{*}}$}&  & {$94.73\,{\scriptstyle\pm 1.3}^{\phantom{*}}$}& {$\mathbf{95.03}\,{\scriptstyle\pm 1.9}^{\phantom{*}}$} \\
 & 3 & {$93.64\,{\scriptstyle\pm 1.1}^{\phantom{*}}$}&  & {$94.73\,{\scriptstyle\pm 1.6}^{\phantom{*}}$}& {$\mathbf{95.00}\,{\scriptstyle\pm 1.9}^{\phantom{*}}$} \\
 & 4 & {$93.64\,{\scriptstyle\pm 1.1}^{\phantom{*}}$}&  & {$94.68\,{\scriptstyle\pm 1.8}^{\phantom{*}}$}& {$\mathbf{95.03}\,{\scriptstyle\pm 1.9}^{\phantom{*}}$} \\
\specialrule{0.3pt}{2pt}{2pt}
PHON & 1 & {$73.87\,{\scriptstyle\pm 1.8}^{\phantom{*}}$}& {$74.96\,{\scriptstyle\pm 1.9}^{\phantom{*}}$}& {$73.00\,{\scriptstyle\pm 1.2}^{\phantom{*}}$}& {$\mathbf{74.47}\,{\scriptstyle\pm 1.8}^{\phantom{*}}$} \\
 & 2 & {$73.87\,{\scriptstyle\pm 1.8}^{\phantom{*}}$}&  & {$73.06\,{\scriptstyle\pm 1.7}^{\phantom{*}}$}& {$\mathbf{74.48}\,{\scriptstyle\pm 1.7}^{*}$} \\
 & 3 & {$73.87\,{\scriptstyle\pm 1.8}^{\phantom{*}}$}&  & {$73.32\,{\scriptstyle\pm 1.7}^{\phantom{*}}$}& {$\mathbf{74.53}\,{\scriptstyle\pm 1.8}^{\phantom{*}}$} \\
 & 4 & {$73.87\,{\scriptstyle\pm 1.8}^{\phantom{*}}$}&  & {$73.58\,{\scriptstyle\pm 1.9}^{\phantom{*}}$}& {$\mathbf{74.54}\,{\scriptstyle\pm 1.7}^{\phantom{*}}$} \\
\specialrule{0.3pt}{2pt}{2pt}
WATER & 1 & {$50.18\,{\scriptstyle\pm 0.6}^{\phantom{*}}$}& {$50.17\,{\scriptstyle\pm 2.4}^{\phantom{*}}$}& {$\mathbf{50.78}\,{\scriptstyle\pm 1.6}^{\phantom{*}}$}& {$50.77\,{\scriptstyle\pm 1.6}^{\phantom{*}}$} \\
 & 2 & {$50.18\,{\scriptstyle\pm 0.6}^{\phantom{*}}$}&  & {$50.65\,{\scriptstyle\pm 1.9}^{\phantom{*}}$}& {$\mathbf{50.83}\,{\scriptstyle\pm 1.5}^{\phantom{*}}$} \\
 & 3 & {$50.18\,{\scriptstyle\pm 0.6}^{\phantom{*}}$}&  & {$50.80\,{\scriptstyle\pm 1.8}^{\phantom{*}}$}& {$\mathbf{50.82}\,{\scriptstyle\pm 1.5}^{\phantom{*}}$} \\
 & 4 & {$50.18\,{\scriptstyle\pm 0.6}^{\phantom{*}}$}&  & {$\mathbf{50.84}\,{\scriptstyle\pm 1.9}^{\phantom{*}}$}& {$50.74\,{\scriptstyle\pm 1.5}^{\phantom{*}}$} \\
\specialrule{0.3pt}{2pt}{2pt}
CALIF & 1 & {$78.08\,{\scriptstyle\pm 2.4}^{\phantom{*}}$}& {$77.53\,{\scriptstyle\pm 3.3}^{\phantom{*}}$}& {$72.87\,{\scriptstyle\pm 4.8}^{\phantom{*}}$}& {$\mathbf{80.63}\,{\scriptstyle\pm 2.2}^{*}$} \\
 & 2 & {$78.08\,{\scriptstyle\pm 2.4}^{\phantom{*}}$}&  & {$72.75\,{\scriptstyle\pm 4.8}^{\phantom{*}}$}& {$\mathbf{80.60}\,{\scriptstyle\pm 2.1}^{*}$} \\
 & 3 & {$78.08\,{\scriptstyle\pm 2.4}^{\phantom{*}}$}&  & {$72.91\,{\scriptstyle\pm 4.8}^{\phantom{*}}$}& {$\mathbf{80.73}\,{\scriptstyle\pm 2.1}^{*}$} \\
 & 4 & {$78.08\,{\scriptstyle\pm 2.4}^{\phantom{*}}$}&  & {$72.71\,{\scriptstyle\pm 5.2}^{\phantom{*}}$}& {$\mathbf{80.71}\,{\scriptstyle\pm 2.0}^{*}$} \\
\specialrule{0.3pt}{2pt}{2pt}
HOUSE8L & 1 & {$78.21\,{\scriptstyle\pm 1.5}^{\phantom{*}}$}& {$77.30\,{\scriptstyle\pm 2.4}^{\phantom{*}}$}& {$71.57\,{\scriptstyle\pm 2.8}^{\phantom{*}}$}& {$\mathbf{78.74}\,{\scriptstyle\pm 1.7}^{*}$} \\
 & 2 & {$78.21\,{\scriptstyle\pm 1.5}^{\phantom{*}}$}&  & {$71.20\,{\scriptstyle\pm 2.6}^{\phantom{*}}$}& {$\mathbf{78.72}\,{\scriptstyle\pm 1.8}^{*}$} \\
 & 3 & {$78.21\,{\scriptstyle\pm 1.5}^{\phantom{*}}$}&  & {$70.95\,{\scriptstyle\pm 2.5}^{\phantom{*}}$}& {$\mathbf{78.73}\,{\scriptstyle\pm 1.8}^{*}$} \\
 & 4 & {$78.21\,{\scriptstyle\pm 1.5}^{\phantom{*}}$}&  & {$71.05\,{\scriptstyle\pm 2.3}^{\phantom{*}}$}& {$\mathbf{78.83}\,{\scriptstyle\pm 1.7}^{*}$} \\
\specialrule{0.3pt}{2pt}{2pt}
PUMP & 1 & {$85.76\,{\scriptstyle\pm 1.0}^{\phantom{*}}$}& {$85.43\,{\scriptstyle\pm 1.6}^{\phantom{*}}$}& {$83.40\,{\scriptstyle\pm 1.9}^{\phantom{*}}$}& {$\mathbf{84.48}\,{\scriptstyle\pm 1.8}^{\phantom{*}}$} \\
 & 2 & {$85.75\,{\scriptstyle\pm 1.0}^{\phantom{*}}$}&  & {$83.25\,{\scriptstyle\pm 2.1}^{\phantom{*}}$}& {$\mathbf{84.45}\,{\scriptstyle\pm 1.8}^{\phantom{*}}$} \\
 & 3 & {$85.75\,{\scriptstyle\pm 1.0}^{\phantom{*}}$}&  & {$83.26\,{\scriptstyle\pm 2.2}^{\phantom{*}}$}& {$\mathbf{84.45}\,{\scriptstyle\pm 1.8}^{\phantom{*}}$} \\
 & 4 & {$85.75\,{\scriptstyle\pm 1.0}^{\phantom{*}}$}&  & {$83.07\,{\scriptstyle\pm 2.3}^{\phantom{*}}$}& {$\mathbf{84.40}\,{\scriptstyle\pm 1.8}^{\phantom{*}}$} \\
\bottomrule\end{tabular*}
\end{minipage}\end{center}
\clearpage
\subsubsection{Label LDP}
\begin{center}\begin{minipage}{\linewidth}\centering\captionsetup{hypcap=false}
\captionof{table}{Label LDP: downstream balanced accuracy (\%). Mislabel (25\%). Mean $\pm$ split SD. Random and NP-KNN are shared across budgets.}
\label{tab:rd-downstream_ba-label}
\fontsize{9}{10}\selectfont\setlength{\tabcolsep}{2pt}\renewcommand{\arraystretch}{1.02}
\begin{tabular*}{\linewidth}{@{\extracolsep{\fill}}lcrrrr@{}}\toprule
Dataset & $\alpha$ & Random & NP-KNN & LDP-KNN & PIVOTS \\\midrule
CODRNA & 1 & {$91.71\,{\scriptstyle\pm 1.5}^{\phantom{*}}$}& {$89.28\,{\scriptstyle\pm 2.7}^{\phantom{*}}$}& {$89.34\,{\scriptstyle\pm 2.2}^{\phantom{*}}$}& {$\mathbf{91.28}\,{\scriptstyle\pm 2.7}^{\phantom{*}}$} \\
 & 2 & {$91.71\,{\scriptstyle\pm 1.5}^{\phantom{*}}$}&  & {$89.36\,{\scriptstyle\pm 2.5}^{\phantom{*}}$}& {$\mathbf{91.31}\,{\scriptstyle\pm 2.7}^{\phantom{*}}$} \\
 & 3 & {$91.71\,{\scriptstyle\pm 1.5}^{\phantom{*}}$}&  & {$89.25\,{\scriptstyle\pm 2.7}^{\phantom{*}}$}& {$\mathbf{91.28}\,{\scriptstyle\pm 2.6}^{\phantom{*}}$} \\
 & 4 & {$91.72\,{\scriptstyle\pm 1.5}^{\phantom{*}}$}&  & {$89.28\,{\scriptstyle\pm 2.7}^{\phantom{*}}$}& {$\mathbf{91.32}\,{\scriptstyle\pm 2.6}^{\phantom{*}}$} \\
\specialrule{0.3pt}{2pt}{2pt}
SVMG1 & 1 & {$89.28\,{\scriptstyle\pm 1.9}^{\phantom{*}}$}& {$93.88\,{\scriptstyle\pm 1.5}^{\phantom{*}}$}& {$93.69\,{\scriptstyle\pm 1.5}^{\phantom{*}}$}& {$\mathbf{93.93}\,{\scriptstyle\pm 1.2}^{\phantom{*}}$} \\
 & 2 & {$89.28\,{\scriptstyle\pm 1.9}^{\phantom{*}}$}&  & {$93.75\,{\scriptstyle\pm 1.5}^{\phantom{*}}$}& {$\mathbf{93.92}\,{\scriptstyle\pm 1.1}^{\phantom{*}}$} \\
 & 3 & {$89.28\,{\scriptstyle\pm 1.9}^{\phantom{*}}$}&  & {$93.81\,{\scriptstyle\pm 1.5}^{\phantom{*}}$}& {$\mathbf{93.93}\,{\scriptstyle\pm 1.2}^{\phantom{*}}$} \\
 & 4 & {$89.28\,{\scriptstyle\pm 1.9}^{\phantom{*}}$}&  & {$93.86\,{\scriptstyle\pm 1.5}^{\phantom{*}}$}& {$\mathbf{93.91}\,{\scriptstyle\pm 1.1}^{\phantom{*}}$} \\
\specialrule{0.3pt}{2pt}{2pt}
MAGIC & 1 & {$73.21\,{\scriptstyle\pm 2.5}^{\phantom{*}}$}& {$75.94\,{\scriptstyle\pm 2.3}^{\phantom{*}}$}& {$\mathbf{75.74}\,{\scriptstyle\pm 2.3}^{\phantom{*}}$}& {$74.18\,{\scriptstyle\pm 1.9}^{\phantom{*}}$} \\
 & 2 & {$73.21\,{\scriptstyle\pm 2.5}^{\phantom{*}}$}&  & {$\mathbf{75.76}\,{\scriptstyle\pm 2.4}^{\phantom{*}}$}& {$74.17\,{\scriptstyle\pm 1.9}^{\phantom{*}}$} \\
 & 3 & {$73.22\,{\scriptstyle\pm 2.5}^{\phantom{*}}$}&  & {$\mathbf{75.83}\,{\scriptstyle\pm 2.4}^{\phantom{*}}$}& {$74.12\,{\scriptstyle\pm 1.9}^{\phantom{*}}$} \\
 & 4 & {$73.22\,{\scriptstyle\pm 2.5}^{\phantom{*}}$}&  & {$\mathbf{75.88}\,{\scriptstyle\pm 2.3}^{\phantom{*}}$}& {$74.21\,{\scriptstyle\pm 1.9}^{\phantom{*}}$} \\
\specialrule{0.3pt}{2pt}{2pt}
SKIN & 1 & {$94.94\,{\scriptstyle\pm 1.7}^{\phantom{*}}$}& {$93.97\,{\scriptstyle\pm 3.1}^{\phantom{*}}$}& {$93.73\,{\scriptstyle\pm 2.9}^{\phantom{*}}$}& {$\mathbf{95.22}\,{\scriptstyle\pm 1.6}^{\phantom{*}}$} \\
 & 2 & {$94.94\,{\scriptstyle\pm 1.7}^{\phantom{*}}$}&  & {$93.96\,{\scriptstyle\pm 3.0}^{\phantom{*}}$}& {$\mathbf{95.24}\,{\scriptstyle\pm 1.7}^{\phantom{*}}$} \\
 & 3 & {$94.94\,{\scriptstyle\pm 1.7}^{\phantom{*}}$}&  & {$93.97\,{\scriptstyle\pm 3.0}^{\phantom{*}}$}& {$\mathbf{95.23}\,{\scriptstyle\pm 1.7}^{\phantom{*}}$} \\
 & 4 & {$94.94\,{\scriptstyle\pm 1.7}^{\phantom{*}}$}&  & {$93.97\,{\scriptstyle\pm 3.0}^{\phantom{*}}$}& {$\mathbf{95.23}\,{\scriptstyle\pm 1.6}^{\phantom{*}}$} \\
\specialrule{0.3pt}{2pt}{2pt}
PHON & 1 & {$73.44\,{\scriptstyle\pm 1.6}^{\phantom{*}}$}& {$74.68\,{\scriptstyle\pm 1.5}^{\phantom{*}}$}& {$\mathbf{74.66}\,{\scriptstyle\pm 1.3}^{\phantom{*}}$}& {$74.49\,{\scriptstyle\pm 2.4}^{\phantom{*}}$} \\
 & 2 & {$73.45\,{\scriptstyle\pm 1.6}^{\phantom{*}}$}&  & {$\mathbf{74.67}\,{\scriptstyle\pm 1.4}^{\phantom{*}}$}& {$74.47\,{\scriptstyle\pm 2.5}^{\phantom{*}}$} \\
 & 3 & {$73.44\,{\scriptstyle\pm 1.6}^{\phantom{*}}$}&  & {$\mathbf{74.65}\,{\scriptstyle\pm 1.4}^{\phantom{*}}$}& {$74.41\,{\scriptstyle\pm 2.4}^{\phantom{*}}$} \\
 & 4 & {$73.45\,{\scriptstyle\pm 1.6}^{\phantom{*}}$}&  & {$\mathbf{74.60}\,{\scriptstyle\pm 1.5}^{\phantom{*}}$}& {$74.50\,{\scriptstyle\pm 2.4}^{\phantom{*}}$} \\
\specialrule{0.3pt}{2pt}{2pt}
WATER & 1 & {$50.65\,{\scriptstyle\pm 1.6}^{\phantom{*}}$}& {$50.07\,{\scriptstyle\pm 2.1}^{\phantom{*}}$}& {$50.15\,{\scriptstyle\pm 2.2}^{\phantom{*}}$}& {$\mathbf{50.68}\,{\scriptstyle\pm 2.3}^{\phantom{*}}$} \\
 & 2 & {$50.64\,{\scriptstyle\pm 1.6}^{\phantom{*}}$}&  & {$50.11\,{\scriptstyle\pm 2.0}^{\phantom{*}}$}& {$\mathbf{50.67}\,{\scriptstyle\pm 2.3}^{\phantom{*}}$} \\
 & 3 & {$50.64\,{\scriptstyle\pm 1.6}^{\phantom{*}}$}&  & {$50.16\,{\scriptstyle\pm 2.1}^{\phantom{*}}$}& {$\mathbf{50.73}\,{\scriptstyle\pm 2.4}^{\phantom{*}}$} \\
 & 4 & {$50.64\,{\scriptstyle\pm 1.6}^{\phantom{*}}$}&  & {$50.08\,{\scriptstyle\pm 2.2}^{\phantom{*}}$}& {$\mathbf{50.64}\,{\scriptstyle\pm 2.4}^{\phantom{*}}$} \\
\specialrule{0.3pt}{2pt}{2pt}
CALIF & 1 & {$80.67\,{\scriptstyle\pm 1.8}^{\phantom{*}}$}& {$79.97\,{\scriptstyle\pm 3.5}^{\phantom{*}}$}& {$\mathbf{79.91}\,{\scriptstyle\pm 3.3}^{\phantom{*}}$}& {$78.05\,{\scriptstyle\pm 3.3}^{\phantom{*}}$} \\
 & 2 & {$80.68\,{\scriptstyle\pm 1.8}^{\phantom{*}}$}&  & {$\mathbf{80.02}\,{\scriptstyle\pm 3.4}^{\phantom{*}}$}& {$78.00\,{\scriptstyle\pm 3.4}^{\phantom{*}}$} \\
 & 3 & {$80.67\,{\scriptstyle\pm 1.8}^{\phantom{*}}$}&  & {$\mathbf{80.04}\,{\scriptstyle\pm 3.4}^{\phantom{*}}$}& {$77.95\,{\scriptstyle\pm 3.3}^{\phantom{*}}$} \\
 & 4 & {$80.68\,{\scriptstyle\pm 1.8}^{\phantom{*}}$}&  & {$\mathbf{80.07}\,{\scriptstyle\pm 3.5}^{\phantom{*}}$}& {$77.92\,{\scriptstyle\pm 3.4}^{\phantom{*}}$} \\
\specialrule{0.3pt}{2pt}{2pt}
HOUSE8L & 1 & {$76.81\,{\scriptstyle\pm 1.2}^{\phantom{*}}$}& {$78.19\,{\scriptstyle\pm 2.3}^{\phantom{*}}$}& {$78.06\,{\scriptstyle\pm 2.1}^{\phantom{*}}$}& {$\mathbf{78.35}\,{\scriptstyle\pm 2.2}^{\phantom{*}}$} \\
 & 2 & {$76.81\,{\scriptstyle\pm 1.2}^{\phantom{*}}$}&  & {$78.09\,{\scriptstyle\pm 2.3}^{\phantom{*}}$}& {$\mathbf{78.34}\,{\scriptstyle\pm 2.2}^{\phantom{*}}$} \\
 & 3 & {$76.82\,{\scriptstyle\pm 1.2}^{\phantom{*}}$}&  & {$78.18\,{\scriptstyle\pm 2.3}^{\phantom{*}}$}& {$\mathbf{78.41}\,{\scriptstyle\pm 2.2}^{\phantom{*}}$} \\
 & 4 & {$76.82\,{\scriptstyle\pm 1.2}^{\phantom{*}}$}&  & {$78.13\,{\scriptstyle\pm 2.4}^{\phantom{*}}$}& {$\mathbf{78.49}\,{\scriptstyle\pm 2.3}^{\phantom{*}}$} \\
\specialrule{0.3pt}{2pt}{2pt}
PUMP & 1 & {$85.74\,{\scriptstyle\pm 1.5}^{\phantom{*}}$}& {$86.10\,{\scriptstyle\pm 1.7}^{\phantom{*}}$}& {$\mathbf{86.18}\,{\scriptstyle\pm 1.6}^{\phantom{*}}$}& {$85.42\,{\scriptstyle\pm 1.6}^{\phantom{*}}$} \\
 & 2 & {$85.74\,{\scriptstyle\pm 1.5}^{\phantom{*}}$}&  & {$\mathbf{86.17}\,{\scriptstyle\pm 1.6}^{\phantom{*}}$}& {$85.45\,{\scriptstyle\pm 1.6}^{\phantom{*}}$} \\
 & 3 & {$85.74\,{\scriptstyle\pm 1.5}^{\phantom{*}}$}&  & {$\mathbf{86.16}\,{\scriptstyle\pm 1.6}^{\phantom{*}}$}& {$85.47\,{\scriptstyle\pm 1.6}^{\phantom{*}}$} \\
 & 4 & {$85.74\,{\scriptstyle\pm 1.5}^{\phantom{*}}$}&  & {$\mathbf{86.16}\,{\scriptstyle\pm 1.7}^{\phantom{*}}$}& {$85.47\,{\scriptstyle\pm 1.5}^{\phantom{*}}$} \\
\bottomrule\end{tabular*}
\end{minipage}\end{center}
\clearpage
\begin{center}\begin{minipage}{\linewidth}\centering\captionsetup{hypcap=false}
\captionof{table}{Label LDP: downstream balanced accuracy (\%). Feature corruption (25\%). Mean $\pm$ split SD. Random and NP-KNN are shared across budgets.}
\label{tab:rd-downstream_ba-label-feature}
\fontsize{9}{10}\selectfont\setlength{\tabcolsep}{2pt}\renewcommand{\arraystretch}{1.02}
\begin{tabular*}{\linewidth}{@{\extracolsep{\fill}}lcrrrr@{}}\toprule
Dataset & $\alpha$ & Random & NP-KNN & LDP-KNN & PIVOTS \\\midrule
CODRNA & 1 & {$87.65\,{\scriptstyle\pm 2.0}^{\phantom{*}}$}& {$85.75\,{\scriptstyle\pm 4.2}^{\phantom{*}}$}& {$85.41\,{\scriptstyle\pm 4.3}^{\phantom{*}}$}& {$\mathbf{93.81}\,{\scriptstyle\pm 1.0}^{*}$} \\
 & 2 & {$87.64\,{\scriptstyle\pm 2.1}^{\phantom{*}}$}&  & {$85.60\,{\scriptstyle\pm 4.2}^{\phantom{*}}$}& {$\mathbf{93.83}\,{\scriptstyle\pm 1.2}^{*}$} \\
 & 3 & {$87.63\,{\scriptstyle\pm 2.1}^{\phantom{*}}$}&  & {$85.64\,{\scriptstyle\pm 4.2}^{\phantom{*}}$}& {$\mathbf{93.86}\,{\scriptstyle\pm 1.2}^{*}$} \\
 & 4 & {$87.64\,{\scriptstyle\pm 2.1}^{\phantom{*}}$}&  & {$85.70\,{\scriptstyle\pm 4.2}^{\phantom{*}}$}& {$\mathbf{93.92}\,{\scriptstyle\pm 1.2}^{*}$} \\
\specialrule{0.3pt}{2pt}{2pt}
SVMG1 & 1 & {$92.52\,{\scriptstyle\pm 1.4}^{\phantom{*}}$}& {$91.82\,{\scriptstyle\pm 1.4}^{\phantom{*}}$}& {$91.83\,{\scriptstyle\pm 1.4}^{\phantom{*}}$}& {$\mathbf{94.04}\,{\scriptstyle\pm 1.5}^{*}$} \\
 & 2 & {$92.52\,{\scriptstyle\pm 1.4}^{\phantom{*}}$}&  & {$91.85\,{\scriptstyle\pm 1.4}^{\phantom{*}}$}& {$\mathbf{94.05}\,{\scriptstyle\pm 1.6}^{*}$} \\
 & 3 & {$92.52\,{\scriptstyle\pm 1.4}^{\phantom{*}}$}&  & {$91.84\,{\scriptstyle\pm 1.4}^{\phantom{*}}$}& {$\mathbf{94.09}\,{\scriptstyle\pm 1.6}^{*}$} \\
 & 4 & {$92.52\,{\scriptstyle\pm 1.4}^{\phantom{*}}$}&  & {$91.83\,{\scriptstyle\pm 1.4}^{\phantom{*}}$}& {$\mathbf{94.06}\,{\scriptstyle\pm 1.6}^{*}$} \\
\specialrule{0.3pt}{2pt}{2pt}
MAGIC & 1 & {$75.06\,{\scriptstyle\pm 2.1}^{\phantom{*}}$}& {$76.58\,{\scriptstyle\pm 2.0}^{\phantom{*}}$}& {$\mathbf{76.45}\,{\scriptstyle\pm 2.1}^{*}$}& {$74.21\,{\scriptstyle\pm 2.2}^{\phantom{*}}$} \\
 & 2 & {$75.06\,{\scriptstyle\pm 2.1}^{\phantom{*}}$}&  & {$\mathbf{76.48}\,{\scriptstyle\pm 2.1}^{*}$}& {$74.21\,{\scriptstyle\pm 2.2}^{\phantom{*}}$} \\
 & 3 & {$75.06\,{\scriptstyle\pm 2.1}^{\phantom{*}}$}&  & {$\mathbf{76.57}\,{\scriptstyle\pm 2.0}^{*}$}& {$74.14\,{\scriptstyle\pm 2.2}^{\phantom{*}}$} \\
 & 4 & {$75.06\,{\scriptstyle\pm 2.1}^{\phantom{*}}$}&  & {$\mathbf{76.55}\,{\scriptstyle\pm 2.0}^{*}$}& {$74.14\,{\scriptstyle\pm 2.2}^{\phantom{*}}$} \\
\specialrule{0.3pt}{2pt}{2pt}
SKIN & 1 & {$93.64\,{\scriptstyle\pm 1.1}^{\phantom{*}}$}& {$92.07\,{\scriptstyle\pm 2.7}^{\phantom{*}}$}& {$91.43\,{\scriptstyle\pm 2.9}^{\phantom{*}}$}& {$\mathbf{95.13}\,{\scriptstyle\pm 1.7}^{*}$} \\
 & 2 & {$93.64\,{\scriptstyle\pm 1.1}^{\phantom{*}}$}&  & {$91.80\,{\scriptstyle\pm 2.6}^{\phantom{*}}$}& {$\mathbf{95.14}\,{\scriptstyle\pm 1.7}^{*}$} \\
 & 3 & {$93.64\,{\scriptstyle\pm 1.1}^{\phantom{*}}$}&  & {$91.94\,{\scriptstyle\pm 2.7}^{\phantom{*}}$}& {$\mathbf{95.13}\,{\scriptstyle\pm 1.7}^{*}$} \\
 & 4 & {$93.64\,{\scriptstyle\pm 1.1}^{\phantom{*}}$}&  & {$91.95\,{\scriptstyle\pm 2.7}^{\phantom{*}}$}& {$\mathbf{95.13}\,{\scriptstyle\pm 1.7}^{*}$} \\
\specialrule{0.3pt}{2pt}{2pt}
PHON & 1 & {$73.87\,{\scriptstyle\pm 1.8}^{\phantom{*}}$}& {$74.96\,{\scriptstyle\pm 1.9}^{\phantom{*}}$}& {$74.69\,{\scriptstyle\pm 1.6}^{\phantom{*}}$}& {$\mathbf{74.94}\,{\scriptstyle\pm 2.4}^{\phantom{*}}$} \\
 & 2 & {$73.87\,{\scriptstyle\pm 1.8}^{\phantom{*}}$}&  & {$74.69\,{\scriptstyle\pm 1.7}^{\phantom{*}}$}& {$\mathbf{75.02}\,{\scriptstyle\pm 2.5}^{\phantom{*}}$} \\
 & 3 & {$73.87\,{\scriptstyle\pm 1.8}^{\phantom{*}}$}&  & {$74.79\,{\scriptstyle\pm 1.7}^{\phantom{*}}$}& {$\mathbf{75.09}\,{\scriptstyle\pm 2.6}^{\phantom{*}}$} \\
 & 4 & {$73.87\,{\scriptstyle\pm 1.8}^{\phantom{*}}$}&  & {$74.84\,{\scriptstyle\pm 1.8}^{\phantom{*}}$}& {$\mathbf{75.14}\,{\scriptstyle\pm 2.6}^{\phantom{*}}$} \\
\specialrule{0.3pt}{2pt}{2pt}
WATER & 1 & {$50.18\,{\scriptstyle\pm 0.6}^{\phantom{*}}$}& {$50.17\,{\scriptstyle\pm 2.4}^{\phantom{*}}$}& {$50.07\,{\scriptstyle\pm 2.1}^{\phantom{*}}$}& {$\mathbf{50.38}\,{\scriptstyle\pm 2.8}^{\phantom{*}}$} \\
 & 2 & {$50.18\,{\scriptstyle\pm 0.6}^{\phantom{*}}$}&  & {$50.16\,{\scriptstyle\pm 2.3}^{\phantom{*}}$}& {$\mathbf{50.36}\,{\scriptstyle\pm 2.8}^{\phantom{*}}$} \\
 & 3 & {$50.19\,{\scriptstyle\pm 0.6}^{\phantom{*}}$}&  & {$50.23\,{\scriptstyle\pm 2.2}^{\phantom{*}}$}& {$\mathbf{50.32}\,{\scriptstyle\pm 2.8}^{\phantom{*}}$} \\
 & 4 & {$50.19\,{\scriptstyle\pm 0.6}^{\phantom{*}}$}&  & {$50.23\,{\scriptstyle\pm 2.3}^{\phantom{*}}$}& {$\mathbf{50.32}\,{\scriptstyle\pm 2.9}^{\phantom{*}}$} \\
\specialrule{0.3pt}{2pt}{2pt}
CALIF & 1 & {$77.97\,{\scriptstyle\pm 2.4}^{\phantom{*}}$}& {$77.53\,{\scriptstyle\pm 3.3}^{\phantom{*}}$}& {$77.41\,{\scriptstyle\pm 3.3}^{\phantom{*}}$}& {$\mathbf{80.32}\,{\scriptstyle\pm 2.4}^{*}$} \\
 & 2 & {$77.96\,{\scriptstyle\pm 2.4}^{\phantom{*}}$}&  & {$77.44\,{\scriptstyle\pm 3.4}^{\phantom{*}}$}& {$\mathbf{80.22}\,{\scriptstyle\pm 2.5}^{*}$} \\
 & 3 & {$77.97\,{\scriptstyle\pm 2.4}^{\phantom{*}}$}&  & {$77.52\,{\scriptstyle\pm 3.3}^{\phantom{*}}$}& {$\mathbf{80.15}\,{\scriptstyle\pm 2.5}^{*}$} \\
 & 4 & {$77.97\,{\scriptstyle\pm 2.4}^{\phantom{*}}$}&  & {$77.48\,{\scriptstyle\pm 3.3}^{\phantom{*}}$}& {$\mathbf{80.09}\,{\scriptstyle\pm 2.5}^{*}$} \\
\specialrule{0.3pt}{2pt}{2pt}
HOUSE8L & 1 & {$78.19\,{\scriptstyle\pm 1.5}^{\phantom{*}}$}& {$77.30\,{\scriptstyle\pm 2.4}^{\phantom{*}}$}& {$77.35\,{\scriptstyle\pm 2.2}^{\phantom{*}}$}& {$\mathbf{78.80}\,{\scriptstyle\pm 2.0}^{*}$} \\
 & 2 & {$78.19\,{\scriptstyle\pm 1.5}^{\phantom{*}}$}&  & {$77.31\,{\scriptstyle\pm 2.2}^{\phantom{*}}$}& {$\mathbf{78.76}\,{\scriptstyle\pm 2.1}^{\phantom{*}}$} \\
 & 3 & {$78.19\,{\scriptstyle\pm 1.5}^{\phantom{*}}$}&  & {$77.34\,{\scriptstyle\pm 2.2}^{\phantom{*}}$}& {$\mathbf{78.83}\,{\scriptstyle\pm 2.1}^{\phantom{*}}$} \\
 & 4 & {$78.19\,{\scriptstyle\pm 1.5}^{\phantom{*}}$}&  & {$77.26\,{\scriptstyle\pm 2.2}^{\phantom{*}}$}& {$\mathbf{78.81}\,{\scriptstyle\pm 2.1}^{\phantom{*}}$} \\
\specialrule{0.3pt}{2pt}{2pt}
PUMP & 1 & {$85.72\,{\scriptstyle\pm 1.0}^{\phantom{*}}$}& {$85.43\,{\scriptstyle\pm 1.6}^{\phantom{*}}$}& {$85.39\,{\scriptstyle\pm 1.6}^{\phantom{*}}$}& {$\mathbf{85.99}\,{\scriptstyle\pm 1.5}^{*}$} \\
 & 2 & {$85.72\,{\scriptstyle\pm 1.0}^{\phantom{*}}$}&  & {$85.41\,{\scriptstyle\pm 1.6}^{\phantom{*}}$}& {$\mathbf{85.95}\,{\scriptstyle\pm 1.5}^{*}$} \\
 & 3 & {$85.72\,{\scriptstyle\pm 1.0}^{\phantom{*}}$}&  & {$85.44\,{\scriptstyle\pm 1.6}^{\phantom{*}}$}& {$\mathbf{85.93}\,{\scriptstyle\pm 1.6}^{*}$} \\
 & 4 & {$85.72\,{\scriptstyle\pm 1.0}^{\phantom{*}}$}&  & {$85.46\,{\scriptstyle\pm 1.6}^{\phantom{*}}$}& {$\mathbf{85.92}\,{\scriptstyle\pm 1.5}^{*}$} \\
\bottomrule\end{tabular*}
\end{minipage}\end{center}
\clearpage

\par\addvspace{\medskipamount}
\noindent
\begin{minipage}{\linewidth}
\begingroup

\subsection{{Grid, wall time and MaxRSS}}
\label{app:pivots_resources}

\begingroup
\centering

\makeatletter
\let\pivotsSavedRuleColor\CT@arc@
\makeatother
\arrayrulecolor{black}

\captionsetup{
    hypcap=false,
    font={footnotesize,color=black},
    labelfont={color=black},
    skip=5pt
}
\captionof{table}{Feature dimensions, grid resolutions, and
computational costs of PIVOTS. Grid ranges cover all 12 splits
and four privacy budgets. Wall-time ranges summarize one run
per budget on the first split. MaxRSS reports the largest peak
resident memory across the measured protocols and budgets.}
\label{tab:pivots_resources}

\small
\setlength{\tabcolsep}{3pt}
\renewcommand{\arraystretch}{1.08}

\begin{tabular}{lcrrrrrr}
\toprule
Dataset & $d$
& \multicolumn{2}{c}{Grid $q=1/h$}
& \multicolumn{3}{c}{Wall time (s)}
& MaxRSS \\
\cmidrule(lr){3-4}
\cmidrule(lr){5-7}
& & Full & Semi & Full & Semi & Label & (MiB) \\
\midrule
CODRNA
& 8 & 4--5 & 8--11
& 0.213--0.288 & 15.02--16.95 & 0.015--0.021 & 136.2 \\
SVMGUIDE1
& 4 & 5--8 & 8--14
& 0.060--0.088 & 1.87--2.06 & 0.016--0.021 & 102.8 \\
MAGIC
& 10 & 2--3 & 4--7
& 0.073--0.086 & 4.04--7.33 & 0.011--0.025 & 119.6 \\
SKIN
& 3 & 4--8 & 5--11
& 0.030--0.056 & 0.89--1.94 & 0.010--0.023 & 102.8 \\
PHONEME
& 5 & 3--7 & 6--14
& 0.039--0.078 & 1.15--2.51 & 0.010--0.016 & 103.6 \\
WATER
& 9 & 2--8 & 5--18
& 0.168--0.328 & 8.04--16.79 & 0.011--0.019 & 136.2 \\
CALIF
& 8 & 3--5 & 6--11
& 0.044--0.060 & 2.97--5.16 & 0.012--0.021 & 113.1 \\
HOUSE8L
& 8 & 3--4 & 6--10
& 0.096--0.172 & 3.46--7.09 & 0.010--0.021 & 114.1 \\
PUMPKIN
& 12 & 2--3 & 3--8
& 0.062--0.108 & 108.58--191.79 & 0.011--0.019 & 747.6 \\
\bottomrule
\end{tabular}

\makeatletter
\global\let\CT@arc@\pivotsSavedRuleColor
\makeatother
\par
\endgroup

\medskip
\noindent
The grid resolution $q=1/h$ denotes the number of bins per
discretized coordinate. In each of the 12 splits, all datasets except SKIN use the same grid across $\alpha\in\{1,2,3,4\}$ within each privacy protocol. SKIN exhibits budget-dependent grids in some splits. Label LDP requires no grid.

\par\smallskip
\noindent

\par
\endgroup
\end{minipage}
\par\addvspace{\medskipamount}

\par\addvspace{14pt}
\begingroup
\setlength{\parskip}{3pt}
\section{Additional Ablation Experiments}
\label{app:additional-ablation}
For computational convenience, we use 20 validation records to calibrate $\tau$ and 60 records for valuation.

We compare \textsc{PIVOTS} with two ablation methods under the same TKNN-Shapley valuation rule.
\paragraph{Direct plug-in baseline} uses the raw counts reconstructed from the LDP reports, applies truncation and rounding, and directly substitutes them into the TKNN-Shapley formula without feasible fitting or stabilization.
\paragraph{Unstabilized baseline} uses the same reconstructed counts and feasible fitting step as PIVOTS but removes the stabilization step for the total neighbor count.
\clearpage
\newcommand{\ablationpage}[2]{%
  \vbox to 46pt{\hsize=\linewidth\relax
    \vfil #1\par\vskip 5pt}%
  \nointerlineskip
  \hbox{\includegraphics[page=#2,width=\linewidth]{appendix_e_assets/ablation_panels.pdf}}%
  \clearpage
}
\ablationpage{%
  \subsection{Valuation MSE and False-Zero Rate}%
  \label{app:ablation-mse-fz}%
  \subsubsection{Full LDP}%
}{1}
\ablationpage{}{2}
\ablationpage{\subsubsection{Semi-LDP}}{3}
\ablationpage{}{4}
\setlength{\parskip}{5pt}
\subsection{Downstream Prediction}\label{app:ablation-downstream}
\subsubsection{Full LDP}
{
\raggedleft\footnotesize Full LDP / Downstream BA\par
}
\begin{center}\begin{minipage}{\linewidth}\centering
\captionsetup{hypcap=false,font=footnotesize,skip=3pt,labelfont={color=black},textfont={color=black}}
\captionof{table}{Downstream balanced accuracy (\%). Mean $\pm$ split SD; the highest mean among the three methods is bold.}
\fontsize{8.5}{9.5}\selectfont
\setlength{\tabcolsep}{1.3pt}\renewcommand{\arraystretch}{1.08}
\begin{tabular*}{\linewidth}{@{\extracolsep{\fill}}lcrrrrrr@{}}\toprule
& & \multicolumn{3}{c}{Mislabel (25\%)} & \multicolumn{3}{c}{Feature corruption (25\%)}\\
\cmidrule(lr){3-5}\cmidrule(lr){6-8}
Dataset & $\alpha$ & PIVOTS & Direct & Unstabilized & PIVOTS & Direct & Unstabilized\\\midrule
CODRNA & 1 & $\mathbf{76.49}\,{\scriptstyle\pm 9.6}$ & $73.63\,{\scriptstyle\pm 11.2}$ & $74.17\,{\scriptstyle\pm 11.8}$ & $\mathbf{80.75}\,{\scriptstyle\pm 12.5}$ & $79.10\,{\scriptstyle\pm 13.4}$ & $78.80\,{\scriptstyle\pm 14.2}$ \\
 & 2 & $\mathbf{78.15}\,{\scriptstyle\pm 9.6}$ & $74.85\,{\scriptstyle\pm 11.7}$ & $75.75\,{\scriptstyle\pm 11.2}$ & $\mathbf{82.05}\,{\scriptstyle\pm 11.3}$ & $80.59\,{\scriptstyle\pm 12.5}$ & $80.07\,{\scriptstyle\pm 13.1}$ \\
 & 3 & $\mathbf{78.44}\,{\scriptstyle\pm 9.3}$ & $75.37\,{\scriptstyle\pm 11.3}$ & $76.35\,{\scriptstyle\pm 10.7}$ & $\mathbf{82.46}\,{\scriptstyle\pm 11.2}$ & $80.17\,{\scriptstyle\pm 12.7}$ & $80.80\,{\scriptstyle\pm 12.3}$ \\
 & 4 & $\mathbf{78.64}\,{\scriptstyle\pm 8.8}$ & $75.43\,{\scriptstyle\pm 11.3}$ & $76.13\,{\scriptstyle\pm 11.1}$ & $\mathbf{82.12}\,{\scriptstyle\pm 11.8}$ & $80.76\,{\scriptstyle\pm 12.7}$ & $81.16\,{\scriptstyle\pm 12.6}$ \\
\specialrule{0.3pt}{2pt}{2pt}
SVMG1 & 1 & $89.75\,{\scriptstyle\pm 8.9}$ & $89.26\,{\scriptstyle\pm 10.5}$ & $\mathbf{89.76}\,{\scriptstyle\pm 8.3}$ & $\mathbf{90.48}\,{\scriptstyle\pm 7.1}$ & $89.68\,{\scriptstyle\pm 8.8}$ & $90.34\,{\scriptstyle\pm 7.3}$ \\
 & 2 & $89.80\,{\scriptstyle\pm 8.6}$ & $\mathbf{89.91}\,{\scriptstyle\pm 8.2}$ & $89.55\,{\scriptstyle\pm 9.1}$ & $90.42\,{\scriptstyle\pm 6.8}$ & $\mathbf{90.69}\,{\scriptstyle\pm 6.7}$ & $90.59\,{\scriptstyle\pm 6.3}$ \\
 & 3 & $\mathbf{89.65}\,{\scriptstyle\pm 9.9}$ & $88.55\,{\scriptstyle\pm 12.3}$ & $89.44\,{\scriptstyle\pm 10.1}$ & $\mathbf{91.10}\,{\scriptstyle\pm 5.8}$ & $90.95\,{\scriptstyle\pm 6.3}$ & $90.90\,{\scriptstyle\pm 6.4}$ \\
 & 4 & $\mathbf{90.00}\,{\scriptstyle\pm 8.8}$ & $89.24\,{\scriptstyle\pm 10.3}$ & $89.65\,{\scriptstyle\pm 9.3}$ & $\mathbf{91.38}\,{\scriptstyle\pm 5.1}$ & $90.70\,{\scriptstyle\pm 6.8}$ & $91.20\,{\scriptstyle\pm 5.8}$ \\
\specialrule{0.3pt}{2pt}{2pt}
MAGIC & 1 & $\mathbf{64.18}\,{\scriptstyle\pm 4.7}$ & $62.89\,{\scriptstyle\pm 5.8}$ & $63.11\,{\scriptstyle\pm 5.3}$ & $\mathbf{67.66}\,{\scriptstyle\pm 4.9}$ & $66.20\,{\scriptstyle\pm 6.0}$ & $66.69\,{\scriptstyle\pm 5.6}$ \\
 & 2 & $\mathbf{64.58}\,{\scriptstyle\pm 4.7}$ & $63.36\,{\scriptstyle\pm 5.8}$ & $63.67\,{\scriptstyle\pm 5.2}$ & $\mathbf{68.11}\,{\scriptstyle\pm 4.9}$ & $66.44\,{\scriptstyle\pm 6.0}$ & $66.94\,{\scriptstyle\pm 5.9}$ \\
 & 3 & $\mathbf{65.53}\,{\scriptstyle\pm 3.9}$ & $63.95\,{\scriptstyle\pm 5.4}$ & $64.19\,{\scriptstyle\pm 5.3}$ & $\mathbf{68.67}\,{\scriptstyle\pm 4.8}$ & $66.76\,{\scriptstyle\pm 6.0}$ & $67.38\,{\scriptstyle\pm 5.6}$ \\
 & 4 & $\mathbf{65.79}\,{\scriptstyle\pm 4.0}$ & $64.42\,{\scriptstyle\pm 5.6}$ & $64.55\,{\scriptstyle\pm 5.0}$ & $\mathbf{69.00}\,{\scriptstyle\pm 4.5}$ & $68.07\,{\scriptstyle\pm 5.5}$ & $67.81\,{\scriptstyle\pm 5.1}$ \\
\specialrule{0.3pt}{2pt}{2pt}
SKIN & 1 & $\mathbf{94.52}\,{\scriptstyle\pm 2.0}$ & $93.71\,{\scriptstyle\pm 3.0}$ & $94.25\,{\scriptstyle\pm 2.3}$ & $\mathbf{94.62}\,{\scriptstyle\pm 2.0}$ & $94.27\,{\scriptstyle\pm 2.8}$ & $94.58\,{\scriptstyle\pm 2.0}$ \\
 & 2 & $\mathbf{94.81}\,{\scriptstyle\pm 1.8}$ & $94.49\,{\scriptstyle\pm 2.1}$ & $94.51\,{\scriptstyle\pm 2.2}$ & $94.49\,{\scriptstyle\pm 2.2}$ & $\mathbf{94.64}\,{\scriptstyle\pm 2.0}$ & $94.46\,{\scriptstyle\pm 2.1}$ \\
 & 3 & $\mathbf{94.43}\,{\scriptstyle\pm 2.1}$ & $94.21\,{\scriptstyle\pm 2.1}$ & $94.33\,{\scriptstyle\pm 2.0}$ & $94.22\,{\scriptstyle\pm 2.4}$ & $\mathbf{94.34}\,{\scriptstyle\pm 2.1}$ & $94.27\,{\scriptstyle\pm 2.1}$ \\
 & 4 & $\mathbf{94.40}\,{\scriptstyle\pm 2.2}$ & $94.23\,{\scriptstyle\pm 2.3}$ & $94.24\,{\scriptstyle\pm 2.3}$ & $94.45\,{\scriptstyle\pm 2.1}$ & $\mathbf{94.47}\,{\scriptstyle\pm 2.1}$ & $94.33\,{\scriptstyle\pm 2.1}$ \\
\specialrule{0.3pt}{2pt}{2pt}
PHONEME & 1 & $\mathbf{73.03}\,{\scriptstyle\pm 1.2}$ & $72.00\,{\scriptstyle\pm 2.4}$ & $72.23\,{\scriptstyle\pm 2.4}$ & $\mathbf{73.85}\,{\scriptstyle\pm 1.6}$ & $73.43\,{\scriptstyle\pm 2.1}$ & $73.12\,{\scriptstyle\pm 2.2}$ \\
 & 2 & $\mathbf{73.49}\,{\scriptstyle\pm 1.1}$ & $72.15\,{\scriptstyle\pm 2.4}$ & $72.39\,{\scriptstyle\pm 2.2}$ & $\mathbf{73.97}\,{\scriptstyle\pm 1.4}$ & $73.04\,{\scriptstyle\pm 2.3}$ & $73.31\,{\scriptstyle\pm 2.4}$ \\
 & 3 & $\mathbf{73.53}\,{\scriptstyle\pm 1.2}$ & $72.50\,{\scriptstyle\pm 2.4}$ & $72.93\,{\scriptstyle\pm 2.2}$ & $\mathbf{74.28}\,{\scriptstyle\pm 1.3}$ & $73.49\,{\scriptstyle\pm 1.6}$ & $73.92\,{\scriptstyle\pm 1.5}$ \\
 & 4 & $\mathbf{73.54}\,{\scriptstyle\pm 1.4}$ & $72.77\,{\scriptstyle\pm 2.3}$ & $72.88\,{\scriptstyle\pm 2.5}$ & $\mathbf{74.51}\,{\scriptstyle\pm 1.1}$ & $73.73\,{\scriptstyle\pm 1.5}$ & $73.95\,{\scriptstyle\pm 1.6}$ \\
\specialrule{0.3pt}{2pt}{2pt}
WATER & 1 & $50.42\,{\scriptstyle\pm 1.7}$ & $\mathbf{50.44}\,{\scriptstyle\pm 1.6}$ & $50.42\,{\scriptstyle\pm 1.8}$ & $50.15\,{\scriptstyle\pm 1.2}$ & $\mathbf{50.34}\,{\scriptstyle\pm 1.3}$ & $50.17\,{\scriptstyle\pm 1.2}$ \\
 & 2 & $\mathbf{50.45}\,{\scriptstyle\pm 2.1}$ & $50.28\,{\scriptstyle\pm 1.8}$ & $50.41\,{\scriptstyle\pm 1.8}$ & $50.13\,{\scriptstyle\pm 1.2}$ & $\mathbf{50.18}\,{\scriptstyle\pm 1.4}$ & $50.14\,{\scriptstyle\pm 1.2}$ \\
 & 3 & $50.44\,{\scriptstyle\pm 2.0}$ & $50.44\,{\scriptstyle\pm 1.8}$ & $\mathbf{50.60}\,{\scriptstyle\pm 1.7}$ & $50.13\,{\scriptstyle\pm 1.2}$ & $\mathbf{50.21}\,{\scriptstyle\pm 1.4}$ & $50.07\,{\scriptstyle\pm 1.1}$ \\
 & 4 & $\mathbf{50.54}\,{\scriptstyle\pm 2.0}$ & $50.54\,{\scriptstyle\pm 1.6}$ & $50.44\,{\scriptstyle\pm 1.7}$ & $50.18\,{\scriptstyle\pm 1.3}$ & $\mathbf{50.36}\,{\scriptstyle\pm 1.3}$ & $50.12\,{\scriptstyle\pm 1.1}$ \\
\specialrule{0.3pt}{2pt}{2pt}
CALIF & 1 & $\mathbf{69.07}\,{\scriptstyle\pm 8.8}$ & $68.14\,{\scriptstyle\pm 10.1}$ & $68.52\,{\scriptstyle\pm 9.4}$ & $\mathbf{72.71}\,{\scriptstyle\pm 8.2}$ & $71.01\,{\scriptstyle\pm 10.2}$ & $71.95\,{\scriptstyle\pm 9.1}$ \\
 & 2 & $\mathbf{68.78}\,{\scriptstyle\pm 9.2}$ & $68.12\,{\scriptstyle\pm 10.1}$ & $68.36\,{\scriptstyle\pm 9.9}$ & $\mathbf{72.16}\,{\scriptstyle\pm 8.9}$ & $71.82\,{\scriptstyle\pm 9.3}$ & $71.63\,{\scriptstyle\pm 9.6}$ \\
 & 3 & $\mathbf{69.70}\,{\scriptstyle\pm 8.9}$ & $69.50\,{\scriptstyle\pm 9.2}$ & $69.64\,{\scriptstyle\pm 9.1}$ & $\mathbf{72.78}\,{\scriptstyle\pm 8.6}$ & $71.73\,{\scriptstyle\pm 9.5}$ & $72.28\,{\scriptstyle\pm 9.1}$ \\
 & 4 & $\mathbf{70.36}\,{\scriptstyle\pm 8.6}$ & $69.57\,{\scriptstyle\pm 9.1}$ & $70.35\,{\scriptstyle\pm 8.8}$ & $\mathbf{73.46}\,{\scriptstyle\pm 7.7}$ & $72.39\,{\scriptstyle\pm 9.0}$ & $72.79\,{\scriptstyle\pm 8.5}$ \\
\specialrule{0.3pt}{2pt}{2pt}
HOUSE8L & 1 & $\mathbf{72.31}\,{\scriptstyle\pm 5.1}$ & $70.05\,{\scriptstyle\pm 5.8}$ & $71.12\,{\scriptstyle\pm 5.9}$ & $\mathbf{74.16}\,{\scriptstyle\pm 4.2}$ & $72.00\,{\scriptstyle\pm 6.8}$ & $73.28\,{\scriptstyle\pm 4.8}$ \\
 & 2 & $\mathbf{72.67}\,{\scriptstyle\pm 5.2}$ & $70.95\,{\scriptstyle\pm 6.2}$ & $71.82\,{\scriptstyle\pm 6.6}$ & $\mathbf{74.16}\,{\scriptstyle\pm 4.3}$ & $73.53\,{\scriptstyle\pm 4.6}$ & $73.73\,{\scriptstyle\pm 4.8}$ \\
 & 3 & $\mathbf{71.71}\,{\scriptstyle\pm 5.3}$ & $69.69\,{\scriptstyle\pm 7.4}$ & $70.34\,{\scriptstyle\pm 6.8}$ & $\mathbf{73.40}\,{\scriptstyle\pm 4.7}$ & $72.65\,{\scriptstyle\pm 6.0}$ & $73.29\,{\scriptstyle\pm 4.8}$ \\
 & 4 & $\mathbf{71.70}\,{\scriptstyle\pm 5.6}$ & $70.04\,{\scriptstyle\pm 6.8}$ & $71.27\,{\scriptstyle\pm 5.9}$ & $\mathbf{73.64}\,{\scriptstyle\pm 4.9}$ & $72.43\,{\scriptstyle\pm 6.6}$ & $73.41\,{\scriptstyle\pm 5.2}$ \\
\specialrule{0.3pt}{2pt}{2pt}
PUMPKIN & 1 & $\mathbf{82.45}\,{\scriptstyle\pm 3.0}$ & $81.61\,{\scriptstyle\pm 3.8}$ & $80.96\,{\scriptstyle\pm 5.1}$ & $\mathbf{84.93}\,{\scriptstyle\pm 1.3}$ & $83.95\,{\scriptstyle\pm 2.3}$ & $84.22\,{\scriptstyle\pm 2.0}$ \\
 & 2 & $\mathbf{82.86}\,{\scriptstyle\pm 3.0}$ & $81.50\,{\scriptstyle\pm 4.1}$ & $81.30\,{\scriptstyle\pm 4.8}$ & $\mathbf{84.92}\,{\scriptstyle\pm 1.3}$ & $83.90\,{\scriptstyle\pm 2.5}$ & $84.22\,{\scriptstyle\pm 2.1}$ \\
 & 3 & $\mathbf{83.27}\,{\scriptstyle\pm 2.9}$ & $81.63\,{\scriptstyle\pm 4.3}$ & $81.50\,{\scriptstyle\pm 5.0}$ & $\mathbf{84.99}\,{\scriptstyle\pm 1.2}$ & $83.91\,{\scriptstyle\pm 2.5}$ & $84.31\,{\scriptstyle\pm 2.1}$ \\
 & 4 & $\mathbf{83.41}\,{\scriptstyle\pm 2.8}$ & $81.74\,{\scriptstyle\pm 4.6}$ & $81.69\,{\scriptstyle\pm 4.7}$ & $\mathbf{85.00}\,{\scriptstyle\pm 1.2}$ & $83.94\,{\scriptstyle\pm 2.5}$ & $84.49\,{\scriptstyle\pm 1.6}$ \\
\bottomrule\end{tabular*}\end{minipage}\end{center}
\clearpage
\subsubsection{Semi-LDP}
{
\raggedleft\footnotesize Semi-LDP / Downstream BA\par
}
\begin{center}\begin{minipage}{\linewidth}\centering
\captionsetup{hypcap=false,font=footnotesize,skip=3pt,labelfont={color=black},textfont={color=black}}
\captionof{table}{Downstream balanced accuracy (\%). Mean $\pm$ split SD; the highest mean among the three methods is bold.}
\fontsize{8.5}{9.5}\selectfont
\setlength{\tabcolsep}{1.3pt}\renewcommand{\arraystretch}{1.08}
\begin{tabular*}{\linewidth}{@{\extracolsep{\fill}}lcrrrrrr@{}}\toprule
& & \multicolumn{3}{c}{Mislabel (25\%)} & \multicolumn{3}{c}{Feature corruption (25\%)}\\
\cmidrule(lr){3-5}\cmidrule(lr){6-8}
Dataset & $\alpha$ & PIVOTS & Direct & Unstabilized & PIVOTS & Direct & Unstabilized\\\midrule
CODRNA & 1 & $\mathbf{74.24}\,{\scriptstyle\pm 9.5}$ & $71.10\,{\scriptstyle\pm 12.0}$ & $71.53\,{\scriptstyle\pm 11.2}$ & $\mathbf{85.36}\,{\scriptstyle\pm 6.9}$ & $83.12\,{\scriptstyle\pm 9.3}$ & $83.15\,{\scriptstyle\pm 9.5}$ \\
 & 2 & $\mathbf{74.31}\,{\scriptstyle\pm 9.5}$ & $70.73\,{\scriptstyle\pm 12.0}$ & $72.00\,{\scriptstyle\pm 10.6}$ & $\mathbf{85.41}\,{\scriptstyle\pm 6.9}$ & $82.42\,{\scriptstyle\pm 10.2}$ & $83.04\,{\scriptstyle\pm 9.3}$ \\
 & 3 & $\mathbf{74.47}\,{\scriptstyle\pm 9.5}$ & $70.99\,{\scriptstyle\pm 11.5}$ & $72.05\,{\scriptstyle\pm 10.9}$ & $\mathbf{84.92}\,{\scriptstyle\pm 7.5}$ & $83.31\,{\scriptstyle\pm 9.0}$ & $82.72\,{\scriptstyle\pm 9.4}$ \\
 & 4 & $\mathbf{73.97}\,{\scriptstyle\pm 10.0}$ & $71.09\,{\scriptstyle\pm 11.4}$ & $71.46\,{\scriptstyle\pm 11.4}$ & $\mathbf{83.33}\,{\scriptstyle\pm 8.8}$ & $82.00\,{\scriptstyle\pm 10.5}$ & $82.34\,{\scriptstyle\pm 9.6}$ \\
\specialrule{0.3pt}{2pt}{2pt}
SVMG1 & 1 & $90.56\,{\scriptstyle\pm 6.0}$ & $90.52\,{\scriptstyle\pm 5.1}$ & $\mathbf{90.62}\,{\scriptstyle\pm 5.5}$ & $91.23\,{\scriptstyle\pm 7.0}$ & $\mathbf{91.67}\,{\scriptstyle\pm 6.1}$ & $90.98\,{\scriptstyle\pm 8.0}$ \\
 & 2 & $90.47\,{\scriptstyle\pm 7.2}$ & $89.95\,{\scriptstyle\pm 8.6}$ & $\mathbf{90.53}\,{\scriptstyle\pm 7.1}$ & $91.31\,{\scriptstyle\pm 7.2}$ & $91.30\,{\scriptstyle\pm 7.8}$ & $\mathbf{91.85}\,{\scriptstyle\pm 5.7}$ \\
 & 3 & $90.45\,{\scriptstyle\pm 7.6}$ & $90.25\,{\scriptstyle\pm 8.1}$ & $\mathbf{90.54}\,{\scriptstyle\pm 7.2}$ & $91.85\,{\scriptstyle\pm 5.5}$ & $91.78\,{\scriptstyle\pm 6.3}$ & $\mathbf{91.88}\,{\scriptstyle\pm 5.5}$ \\
 & 4 & $90.32\,{\scriptstyle\pm 8.4}$ & $\mathbf{90.91}\,{\scriptstyle\pm 6.3}$ & $90.18\,{\scriptstyle\pm 8.8}$ & $91.57\,{\scriptstyle\pm 6.2}$ & $\mathbf{92.00}\,{\scriptstyle\pm 5.6}$ & $91.79\,{\scriptstyle\pm 5.9}$ \\
\specialrule{0.3pt}{2pt}{2pt}
MAGIC & 1 & $\mathbf{64.95}\,{\scriptstyle\pm 4.9}$ & $64.06\,{\scriptstyle\pm 5.8}$ & $64.00\,{\scriptstyle\pm 5.7}$ & $\mathbf{68.12}\,{\scriptstyle\pm 5.8}$ & $67.84\,{\scriptstyle\pm 6.4}$ & $67.66\,{\scriptstyle\pm 6.0}$ \\
 & 2 & $\mathbf{64.70}\,{\scriptstyle\pm 5.3}$ & $64.46\,{\scriptstyle\pm 5.6}$ & $64.20\,{\scriptstyle\pm 5.6}$ & $\mathbf{67.98}\,{\scriptstyle\pm 5.6}$ & $67.34\,{\scriptstyle\pm 6.3}$ & $67.26\,{\scriptstyle\pm 6.3}$ \\
 & 3 & $\mathbf{65.01}\,{\scriptstyle\pm 5.1}$ & $64.46\,{\scriptstyle\pm 5.9}$ & $64.40\,{\scriptstyle\pm 5.4}$ & $\mathbf{68.15}\,{\scriptstyle\pm 5.6}$ & $67.32\,{\scriptstyle\pm 6.0}$ & $67.43\,{\scriptstyle\pm 5.8}$ \\
 & 4 & $\mathbf{65.64}\,{\scriptstyle\pm 5.0}$ & $64.69\,{\scriptstyle\pm 5.4}$ & $64.73\,{\scriptstyle\pm 5.4}$ & $\mathbf{68.37}\,{\scriptstyle\pm 5.7}$ & $67.52\,{\scriptstyle\pm 6.0}$ & $67.75\,{\scriptstyle\pm 6.0}$ \\
\specialrule{0.3pt}{2pt}{2pt}
SKIN & 1 & $\mathbf{94.86}\,{\scriptstyle\pm 1.9}$ & $94.35\,{\scriptstyle\pm 2.3}$ & $94.73\,{\scriptstyle\pm 1.9}$ & $\mathbf{94.77}\,{\scriptstyle\pm 1.9}$ & $94.67\,{\scriptstyle\pm 2.0}$ & $94.71\,{\scriptstyle\pm 2.0}$ \\
 & 2 & $\mathbf{94.87}\,{\scriptstyle\pm 1.8}$ & $94.65\,{\scriptstyle\pm 1.9}$ & $94.77\,{\scriptstyle\pm 1.8}$ & $\mathbf{94.79}\,{\scriptstyle\pm 1.9}$ & $94.67\,{\scriptstyle\pm 2.0}$ & $94.70\,{\scriptstyle\pm 1.9}$ \\
 & 3 & $\mathbf{94.77}\,{\scriptstyle\pm 1.9}$ & $94.58\,{\scriptstyle\pm 2.0}$ & $94.70\,{\scriptstyle\pm 2.0}$ & $94.62\,{\scriptstyle\pm 2.0}$ & $94.50\,{\scriptstyle\pm 2.2}$ & $\mathbf{94.64}\,{\scriptstyle\pm 2.0}$ \\
 & 4 & $\mathbf{94.70}\,{\scriptstyle\pm 1.9}$ & $94.56\,{\scriptstyle\pm 2.1}$ & $94.65\,{\scriptstyle\pm 2.0}$ & $\mathbf{94.42}\,{\scriptstyle\pm 2.1}$ & $94.35\,{\scriptstyle\pm 2.1}$ & $94.41\,{\scriptstyle\pm 2.1}$ \\
\specialrule{0.3pt}{2pt}{2pt}
PHONEME & 1 & $\mathbf{72.94}\,{\scriptstyle\pm 1.6}$ & $72.43\,{\scriptstyle\pm 3.2}$ & $72.31\,{\scriptstyle\pm 2.4}$ & $\mathbf{73.99}\,{\scriptstyle\pm 1.3}$ & $73.29\,{\scriptstyle\pm 3.3}$ & $73.34\,{\scriptstyle\pm 2.0}$ \\
 & 2 & $\mathbf{73.37}\,{\scriptstyle\pm 1.1}$ & $72.69\,{\scriptstyle\pm 2.2}$ & $72.45\,{\scriptstyle\pm 1.3}$ & $\mathbf{74.41}\,{\scriptstyle\pm 1.1}$ & $73.68\,{\scriptstyle\pm 2.2}$ & $73.60\,{\scriptstyle\pm 1.5}$ \\
 & 3 & $\mathbf{73.79}\,{\scriptstyle\pm 1.2}$ & $72.63\,{\scriptstyle\pm 2.5}$ & $72.44\,{\scriptstyle\pm 2.1}$ & $\mathbf{74.52}\,{\scriptstyle\pm 1.1}$ & $73.55\,{\scriptstyle\pm 1.8}$ & $73.72\,{\scriptstyle\pm 0.8}$ \\
 & 4 & $\mathbf{73.73}\,{\scriptstyle\pm 1.4}$ & $72.35\,{\scriptstyle\pm 2.7}$ & $72.51\,{\scriptstyle\pm 2.1}$ & $\mathbf{74.52}\,{\scriptstyle\pm 1.2}$ & $73.66\,{\scriptstyle\pm 0.9}$ & $73.83\,{\scriptstyle\pm 0.8}$ \\
\specialrule{0.3pt}{2pt}{2pt}
WATER & 1 & $50.43\,{\scriptstyle\pm 1.1}$ & $50.49\,{\scriptstyle\pm 1.2}$ & $\mathbf{50.65}\,{\scriptstyle\pm 0.9}$ & $\mathbf{50.38}\,{\scriptstyle\pm 1.2}$ & $50.16\,{\scriptstyle\pm 1.3}$ & $50.34\,{\scriptstyle\pm 1.1}$ \\
 & 2 & $50.59\,{\scriptstyle\pm 1.0}$ & $50.45\,{\scriptstyle\pm 1.4}$ & $\mathbf{50.67}\,{\scriptstyle\pm 0.8}$ & $50.40\,{\scriptstyle\pm 1.0}$ & $50.14\,{\scriptstyle\pm 1.4}$ & $\mathbf{50.40}\,{\scriptstyle\pm 1.1}$ \\
 & 3 & $50.65\,{\scriptstyle\pm 0.9}$ & $50.47\,{\scriptstyle\pm 1.3}$ & $\mathbf{50.67}\,{\scriptstyle\pm 1.0}$ & $\mathbf{50.45}\,{\scriptstyle\pm 1.0}$ & $50.14\,{\scriptstyle\pm 1.3}$ & $50.32\,{\scriptstyle\pm 1.1}$ \\
 & 4 & $50.48\,{\scriptstyle\pm 1.1}$ & $50.44\,{\scriptstyle\pm 1.5}$ & $\mathbf{50.57}\,{\scriptstyle\pm 0.8}$ & $50.39\,{\scriptstyle\pm 1.3}$ & $50.20\,{\scriptstyle\pm 1.4}$ & $\mathbf{50.48}\,{\scriptstyle\pm 1.1}$ \\
\specialrule{0.3pt}{2pt}{2pt}
CALIF & 1 & $\mathbf{68.68}\,{\scriptstyle\pm 7.0}$ & $68.53\,{\scriptstyle\pm 7.4}$ & $67.36\,{\scriptstyle\pm 8.2}$ & $\mathbf{75.20}\,{\scriptstyle\pm 5.2}$ & $73.44\,{\scriptstyle\pm 6.9}$ & $74.39\,{\scriptstyle\pm 6.1}$ \\
 & 2 & $\mathbf{68.71}\,{\scriptstyle\pm 6.7}$ & $68.03\,{\scriptstyle\pm 7.7}$ & $67.92\,{\scriptstyle\pm 7.5}$ & $\mathbf{75.27}\,{\scriptstyle\pm 4.9}$ & $73.50\,{\scriptstyle\pm 6.7}$ & $74.55\,{\scriptstyle\pm 5.9}$ \\
 & 3 & $\mathbf{69.74}\,{\scriptstyle\pm 6.3}$ & $67.86\,{\scriptstyle\pm 7.8}$ & $68.56\,{\scriptstyle\pm 7.2}$ & $\mathbf{75.89}\,{\scriptstyle\pm 4.3}$ & $74.01\,{\scriptstyle\pm 6.4}$ & $75.45\,{\scriptstyle\pm 4.8}$ \\
 & 4 & $\mathbf{70.34}\,{\scriptstyle\pm 5.8}$ & $68.41\,{\scriptstyle\pm 7.1}$ & $69.37\,{\scriptstyle\pm 6.7}$ & $\mathbf{75.95}\,{\scriptstyle\pm 4.4}$ & $74.76\,{\scriptstyle\pm 5.4}$ & $75.65\,{\scriptstyle\pm 4.8}$ \\
\specialrule{0.3pt}{2pt}{2pt}
HOUSE8L & 1 & $\mathbf{70.68}\,{\scriptstyle\pm 4.9}$ & $69.35\,{\scriptstyle\pm 6.7}$ & $70.34\,{\scriptstyle\pm 5.2}$ & $\mathbf{73.94}\,{\scriptstyle\pm 4.2}$ & $73.71\,{\scriptstyle\pm 5.3}$ & $73.27\,{\scriptstyle\pm 4.8}$ \\
 & 2 & $\mathbf{71.30}\,{\scriptstyle\pm 4.1}$ & $69.65\,{\scriptstyle\pm 5.8}$ & $70.90\,{\scriptstyle\pm 4.4}$ & $\mathbf{74.09}\,{\scriptstyle\pm 4.3}$ & $73.16\,{\scriptstyle\pm 5.6}$ & $73.31\,{\scriptstyle\pm 4.9}$ \\
 & 3 & $\mathbf{71.54}\,{\scriptstyle\pm 3.8}$ & $70.57\,{\scriptstyle\pm 4.8}$ & $71.13\,{\scriptstyle\pm 4.1}$ & $\mathbf{74.75}\,{\scriptstyle\pm 3.4}$ & $73.56\,{\scriptstyle\pm 4.8}$ & $73.80\,{\scriptstyle\pm 4.6}$ \\
 & 4 & $\mathbf{71.77}\,{\scriptstyle\pm 4.3}$ & $70.61\,{\scriptstyle\pm 5.4}$ & $71.22\,{\scriptstyle\pm 5.1}$ & $\mathbf{75.04}\,{\scriptstyle\pm 3.3}$ & $73.60\,{\scriptstyle\pm 4.9}$ & $74.39\,{\scriptstyle\pm 4.0}$ \\
\specialrule{0.3pt}{2pt}{2pt}
PUMPKIN & 1 & $78.63\,{\scriptstyle\pm 5.7}$ & $\mathbf{78.67}\,{\scriptstyle\pm 5.0}$ & $76.30\,{\scriptstyle\pm 6.6}$ & $\mathbf{82.43}\,{\scriptstyle\pm 2.9}$ & $81.57\,{\scriptstyle\pm 3.9}$ & $81.40\,{\scriptstyle\pm 3.7}$ \\
 & 2 & $\mathbf{78.76}\,{\scriptstyle\pm 5.5}$ & $78.15\,{\scriptstyle\pm 5.3}$ & $76.32\,{\scriptstyle\pm 6.4}$ & $\mathbf{82.40}\,{\scriptstyle\pm 2.8}$ & $81.67\,{\scriptstyle\pm 3.5}$ & $81.37\,{\scriptstyle\pm 3.4}$ \\
 & 3 & $\mathbf{78.81}\,{\scriptstyle\pm 5.4}$ & $77.59\,{\scriptstyle\pm 5.7}$ & $76.25\,{\scriptstyle\pm 6.3}$ & $\mathbf{82.38}\,{\scriptstyle\pm 2.8}$ & $81.62\,{\scriptstyle\pm 3.3}$ & $81.31\,{\scriptstyle\pm 3.3}$ \\
 & 4 & $\mathbf{79.00}\,{\scriptstyle\pm 5.1}$ & $77.06\,{\scriptstyle\pm 6.1}$ & $76.22\,{\scriptstyle\pm 6.2}$ & $\mathbf{82.26}\,{\scriptstyle\pm 2.8}$ & $81.60\,{\scriptstyle\pm 3.3}$ & $81.22\,{\scriptstyle\pm 3.4}$ \\
\bottomrule\end{tabular*}\end{minipage}\end{center}
\endgroup
\clearpage

\begingroup
\setlength{\intextsep}{6pt plus 1pt minus 1pt}
\setlength{\textfloatsep}{7pt plus 1pt minus 1pt}
\setlength{\floatsep}{6pt plus 1pt minus 1pt}
\captionsetup[figure]{font=small,skip=3pt}
\captionsetup[table]{font=small,skip=3pt}
\section{Additional Simulation Results}
\label{app:simulation}

\subsection{Shared setup}
\label{app:simulation-setup}
The population model and 2D settings are specified in Section~\ref{subsec:simulation}.
The 1D study uses full LDP with the same $\alpha$ and $N$ grids, $M=1024N$, and $\tau_N=N^{-1/4}$.
We average squared errors across sampled providers and use 2000 outer repetitions in 1D and 200 in 2D. Non-private targets use the original feature distances at each $\tau_N$.
The 2D semi-LDP estimator bins only private features; the 2D label-LDP estimator uses randomized response and exact feature neighborhoods.

\subsection{Risk and uncertainty}
\label{app:simulation-risk}
For $a_i=\mathbb E_Q\widetilde\phi_i$ and $b_i=\mathbb E_Q\widetilde\phi_i^2$, conditional risk is
\begin{equation}
\mathbb E[(\widetilde\Phi_i-\Phi_i^\star)^2\mid D,W]
=(a_i-\Phi_i^\star)^2+(b_i-a_i^2)/M.
\label{eq:sim-risk-decomposition}
\end{equation}
Write $B_i=(a_i-\Phi_i^\star)^2$ and $V_i=b_i-a_i^2$; validation-size curves use their outer averages $\bar B+\bar V/M$. Integrals are analytic in 1D and estimated with independent scrambled Sobol samples in 2D. The $N$-curves show mean $\pm1$ outer SE; slope intervals use a paired outer bootstrap.

\subsection{Validation-size plateau}
\label{app:validation-plateau}
At $N=32768$, we vary $M$ on a geometric grid and plot $\bar B+\bar V/M$. The full-LDP panel in Figure~\ref{fig:sim-main-2d} and semi-LDP curves in Figure~\ref{fig:sim-m-other-2d} approach a non-validation error floor; some label-LDP curves remain validation-limited over the plotted range.
\begin{figure}[H]
\centering
\includegraphics[width=0.89\linewidth]{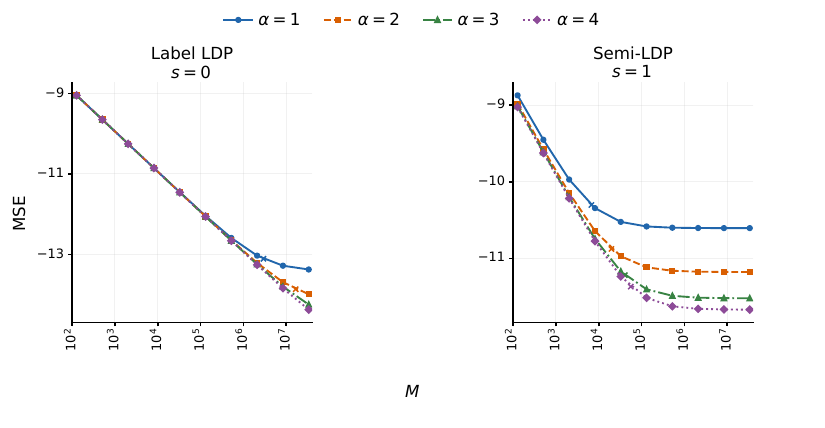}
\caption{\textbf{Validation-size scaling in 2D under label LDP and semi-LDP.} Mean $B+V/M$ at $N=32768$ for $s=0,1$. Crosses mark $M=\overline V/\overline B$. Vertical tick labels are base-10 exponents; panels have separate MSE scales.}
\label{fig:sim-m-other-2d}
\end{figure}
\FloatBarrier

\subsection{One-dimensional results}
\label{app:simulation-1d}
The full-LDP slopes in Figure~\ref{fig:sim_nrate_1d} are near $-2.1$ across privacy budgets. The selected-bandwidth rate has polynomial exponent $\gamma(d,s)=2+\frac{2}{s+2}(1-\frac{d+s}{4d})$; finite-range slopes also reflect logarithms, grid rounding, and validation error.

\begin{figure}[H]
\centering
\begin{minipage}[t]{0.475\linewidth}
\centering
\vspace{0pt}
\includegraphics[width=\linewidth]{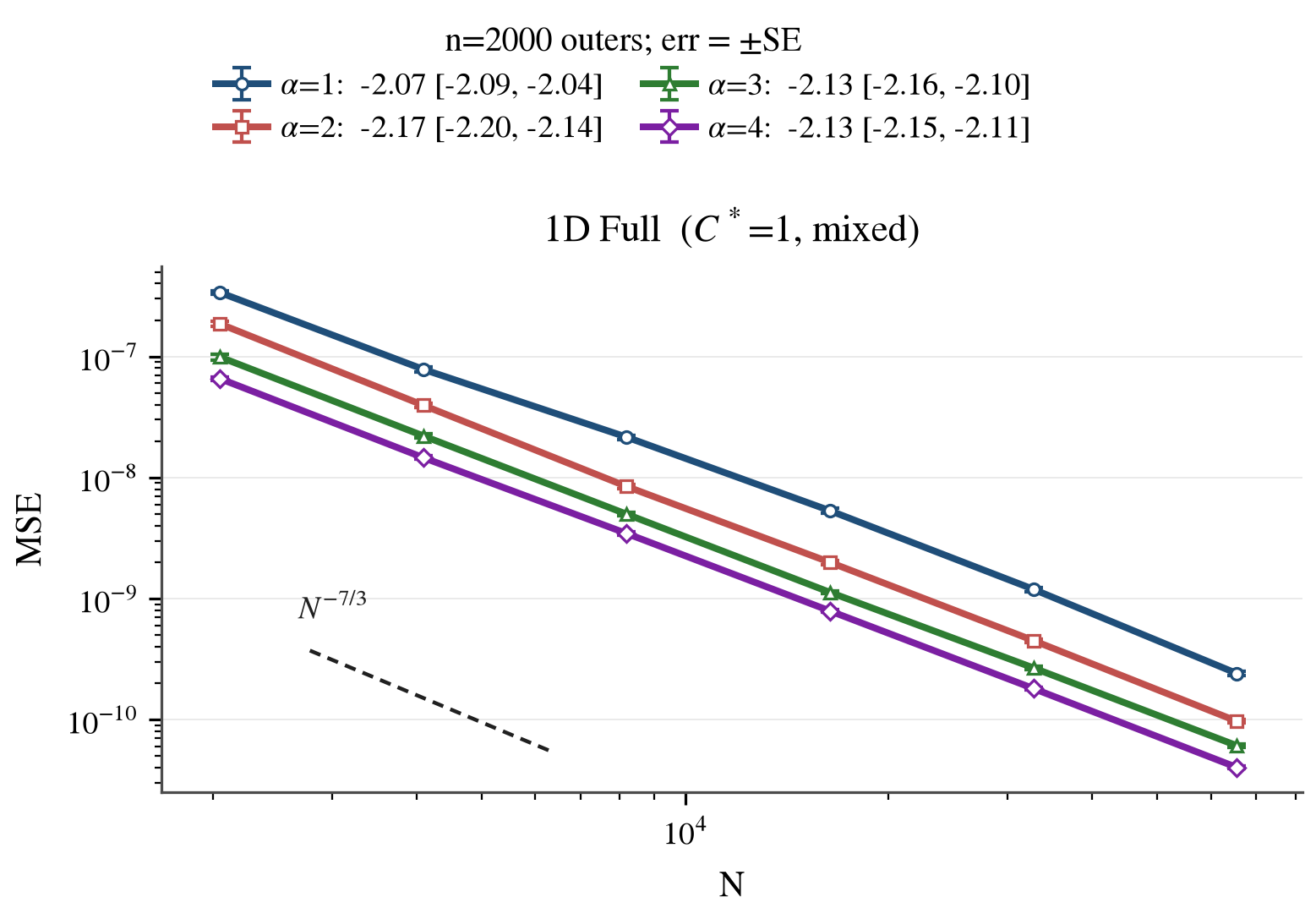}
\caption{\textbf{1D Full LDP: provider-sample scaling.} The shared setup applies. Legends give slopes and 95\% bootstrap intervals.}
\label{fig:sim_nrate_1d}
\end{minipage}\hfill
\begin{minipage}[t]{0.475\linewidth}
\centering
\vspace{0pt}
\vspace{8.6pt}\includegraphics[width=\linewidth]{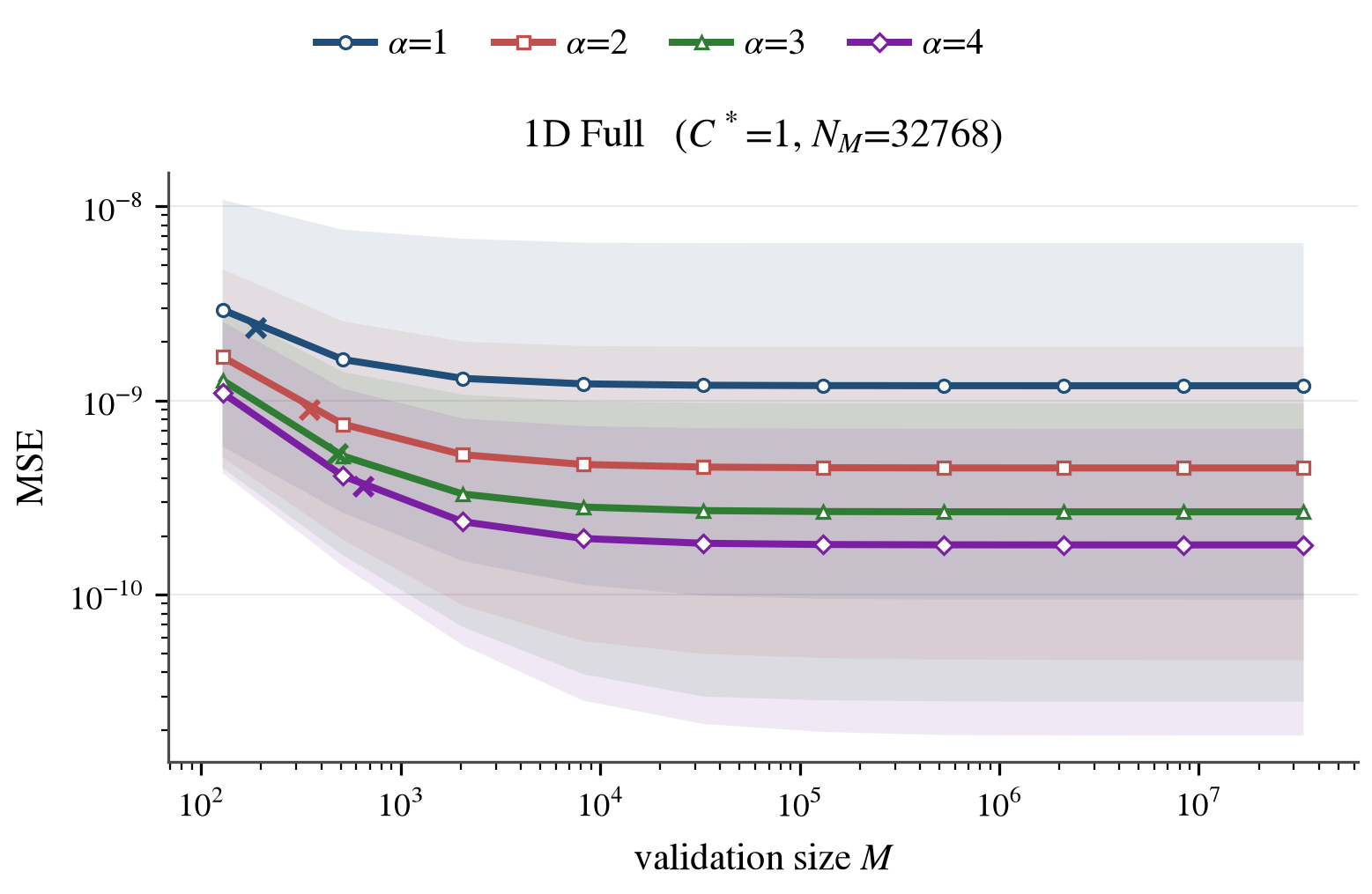}
\caption{\textbf{1D Full LDP: validation-size plateau.} Bands show outer-repetition ranges, not confidence intervals for the mean.}
\label{fig:sim_mplat_1d}
\end{minipage}
\end{figure}
\FloatBarrier

\subsection{Controlled count ablation}
\label{app:controlled-ablation}
Direct plug-in, joint fitting, and PIVOTS use the same 1D full-LDP records, reports, and targets at $N\in\{2048,8192,32768\}$ and $\alpha\in\{1,3,4\}$. Direct plug-in clips and rounds raw counts; joint fitting enforces feasible integer label counts; PIVOTS additionally stabilizes the fitted total.
A false zero has a positive non-private binned count but a zero estimated count. At $N=8192$ and $\alpha=1$, its observed query-mass frequency is $6.82\%$, $2.33\%$, and $0\%$ for the three methods, respectively. PIVOTS has the lowest mean MSE in Figures~\ref{fig:controlled-ablation} and~\ref{fig:count-alpha3}; the gap narrows as $\alpha$ increases.
\begin{figure}[H]
\centering
\includegraphics[width=0.74\linewidth]{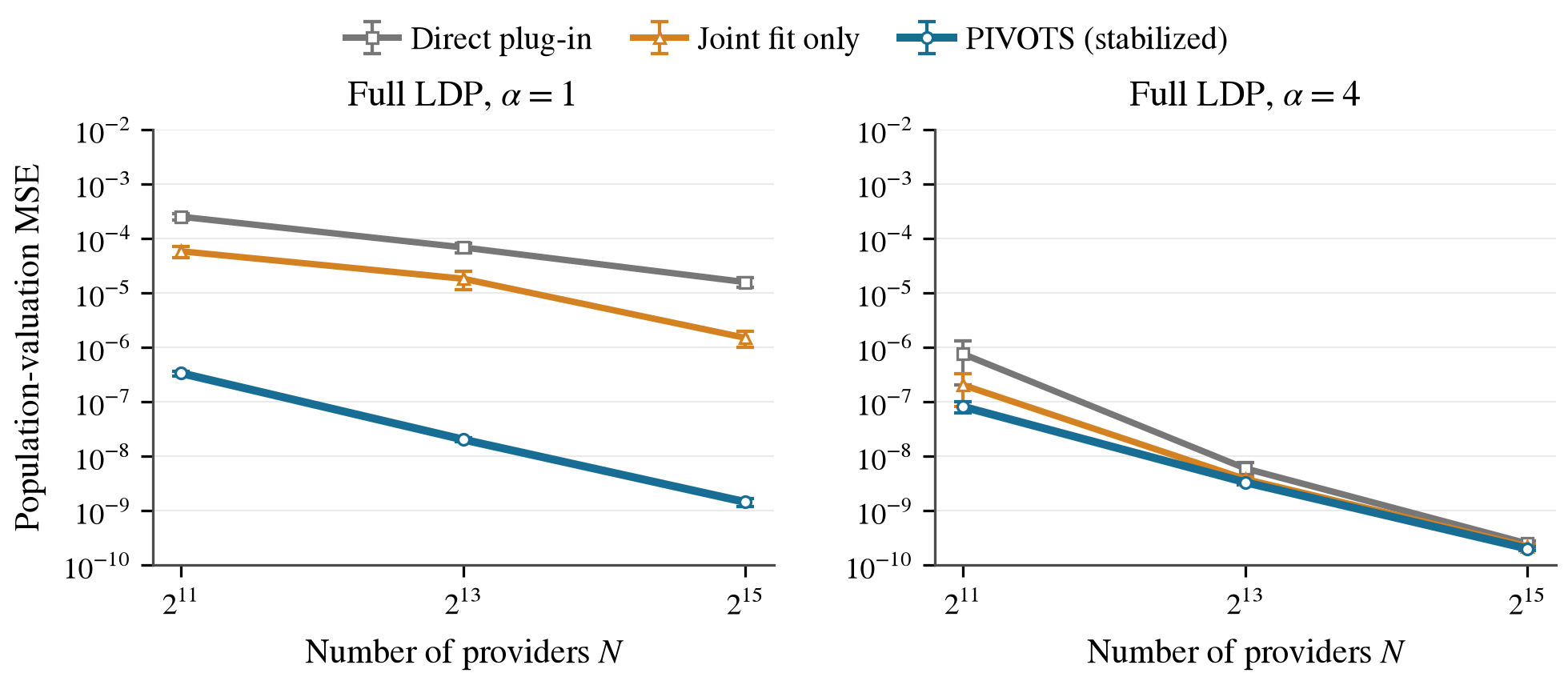}
\caption{\textbf{Stabilization ablation under 1D Full LDP.} Mean MSE $\pm1$ outer SE over 200 repetitions. All methods share records, reports, and targets.}
\label{fig:controlled-ablation}
\end{figure}
\begin{figure}[H]
\centering
\includegraphics[width=0.74\linewidth]{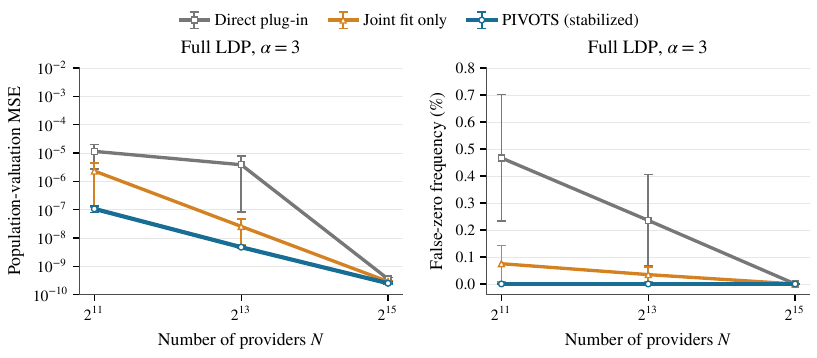}
\caption{\textbf{Count ablation at $\alpha=3$.} Identical reports across methods, with $\pm1$ outer SE.}
\label{fig:count-alpha3}
\end{figure}
\FloatBarrier

\Needspace{225pt}
\subsection{Scaling without stabilization}
\label{app:nrate-ablation}
We remove only anchor mixing from the joint-fit estimator and compare paired runs. Mean MSE rises in all 72 feature-private settings; label-LDP results coincide because their neighborhood counts are exact. Table~\ref{tab:nrate-anchor-ablation-slopes} reports finite-sample slopes; these comparisons do not establish an asymptotic advantage.

\begin{figure}[H]
\centering
\includegraphics[width=0.465\linewidth]{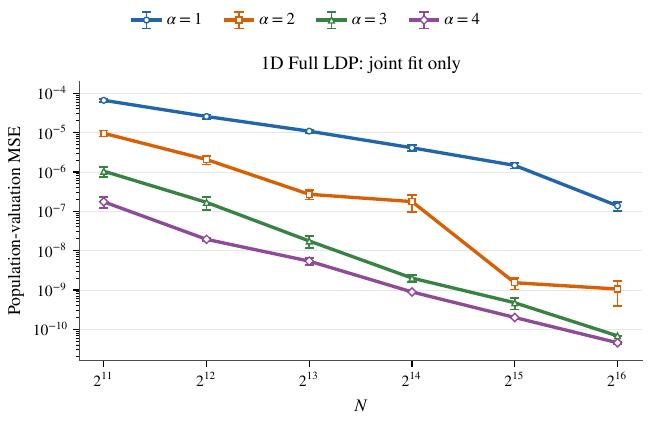}
\caption{\textbf{1D Full LDP without stabilization.} Compare with Figure~\ref{fig:sim_nrate_1d}. All ablation curves use four budgets and $\pm1$ outer SE.}
\label{fig:nrate-unstabilized-1d-full}\label{fig:cached-ablation}
\end{figure}
\begin{figure}[H]
\centering
\begin{minipage}[t]{0.465\linewidth}
\centering
\vspace{0pt}
\includegraphics[width=\linewidth]{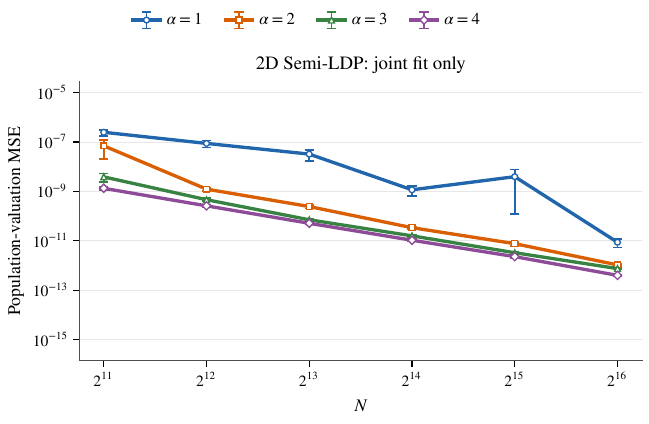}
\caption{\textbf{2D Semi-LDP without stabilization.} Compare with Figure~\ref{fig:sim-main-2d}.}
\label{fig:nrate-unstabilized-2d-semi}
\end{minipage}\hfill
\begin{minipage}[t]{0.465\linewidth}
\centering
\vspace{0pt}
\includegraphics[width=\linewidth]{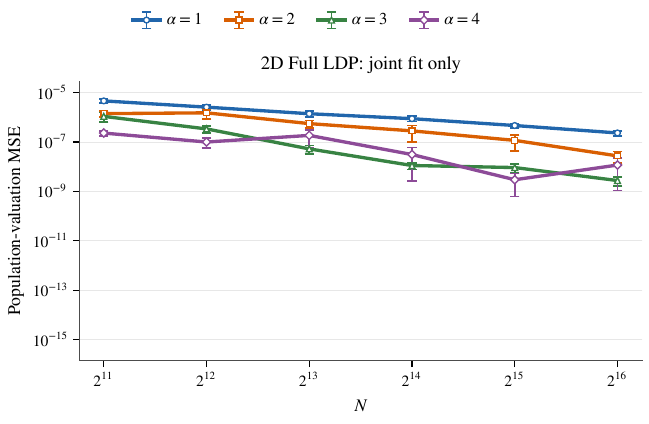}
\caption{\textbf{2D Full LDP without stabilization.} Compare with Figure~\ref{fig:sim-main-2d}.}
\label{fig:nrate-unstabilized-2d-full}
\end{minipage}
\end{figure}
\FloatBarrier

\begin{table}[!htbp]
\centering
\caption{\textbf{N-rate slopes with and without anchor mixing.} Slopes regress log mean population-valuation MSE on log $N$ over the six original sample sizes. Brackets are paired outer-bootstrap 95\% percentile intervals (5000 resamples). The last column gives the range of joint-only/PIVOTS mean-MSE ratios across these sizes. These are finite-range descriptive slopes for a changing-$\tau_N$ target, not tests of a minimax exponent.}
\label{tab:nrate-anchor-ablation-slopes}
\small
\setlength{\tabcolsep}{4pt}
\begin{tabular}{@{}llrrr@{}}
\toprule
Setting & $\alpha$ & Without anchor mixing & PIVOTS & MSE ratio range \\
\midrule
1D Full & 1 & -1.67 [-1.79, -1.55] & -2.07 [-2.09, -2.04] & 196--1.23e+03 \\
1D Full & 2 & -2.79 [-3.28, -2.56] & -2.17 [-2.20, -2.15] & 3.4--88.6 \\
1D Full & 3 & -2.80 [-2.95, -2.62] & -2.13 [-2.16, -2.10] & 1.12--10.6 \\
1D Full & 4 & -2.34 [-2.45, -2.20] & -2.13 [-2.15, -2.11] & 1.11--2.65 \\
2D $s=0$ & 1 & -2.51 [-2.57, -2.45] & -2.51 [-2.57, -2.45] & 1--1 \\
2D $s=0$ & 2 & -2.54 [-2.58, -2.51] & -2.54 [-2.58, -2.51] & 1--1 \\
2D $s=0$ & 3 & -2.59 [-2.62, -2.57] & -2.59 [-2.62, -2.57] & 1--1 \\
2D $s=0$ & 4 & -2.59 [-2.60, -2.58] & -2.59 [-2.60, -2.58] & 1--1 \\
2D $s=1$ & 1 & -2.63 [-3.27, -2.39] & -2.18 [-2.26, -2.10] & 2.48--158 \\
2D $s=1$ & 2 & -3.00 [-3.21, -2.59] & -2.43 [-2.52, -2.32] & 1.08--14.1 \\
2D $s=1$ & 3 & -2.43 [-2.57, -2.26] & -2.29 [-2.37, -2.20] & 1.06--2.01 \\
2D $s=1$ & 4 & -2.32 [-2.39, -2.25] & -2.29 [-2.36, -2.23] & 1.05--1.18 \\
2D $s=2$ & 1 & -0.85 [-1.00, -0.69] & -1.90 [-1.97, -1.83] & 302--1.25e+04 \\
2D $s=2$ & 2 & -1.16 [-1.53, -0.89] & -1.91 [-1.99, -1.83] & 158--2.38e+03 \\
2D $s=2$ & 3 & -1.74 [-2.04, -1.45] & -1.94 [-2.03, -1.86] & 74.7--273 \\
2D $s=2$ & 4 & -1.12 [-2.19, -0.80] & -1.90 [-2.02, -1.78] & 31--1.03e+03 \\
\bottomrule
\end{tabular}
\end{table}

\FloatBarrier
\endgroup

\Needspace{7\baselineskip}
\section{Extended Related Work}
\label{app:related-work}

\subsection{Data Valuation and Tractable Shapley Computation}
\label{app:rw-data-valuation}

\citet{ghorbani2019data} develop Data Shapley for supervised learning, and \citet{jia2019towards} study computational approximations to Shapley-based data valuation.
\citet{kwon2022beta} propose Beta Shapley by changing the weights assigned to subset sizes, \citet{wang2023banzhaf} analyze the robustness of Data Banzhaf to noisy utility evaluations, and \citet{kwon2023dataoob} estimate data values from out-of-bag evaluations of bagging models.

\citet{jia2019efficient} compute Shapley values for nearest-neighbor utilities using distance ordering and recursion.
\citet{wang2023knnnote} study alternative KNN utility definitions and derive corresponding Shapley formulas, while \citet{wang2023privacy} introduce TKNN-Shapley and its local-count closed form.
\citet{wang2025inrun} attribute data contributions along a model's training trajectory.
\citet{ghorbani2020distributional} define Distributional Shapley by averaging a record's value over sampled training datasets.
{\citet{wang2024rethinking} study Shapley-based data selection under fixed subset budgets, including selecting 50\%
of the available records, and analyze when Shapley-based
selection is effective.}

\subsection{Privacy-Preserving Valuation and Pre-Acquisition Appraisal}
\label{app:rw-private-valuation}

\citet{wang2023privacy} show that KNN-Shapley scores can reveal information about other records and develop DP-TKNN-Shapley by perturbing counts held by a trusted curator.
\citet{xu2022appraisal} combine secure computation with forward influence functions to appraise candidate datasets before acquisition.
\citet{tian2022private} use a learned utility predictor and multiparty computation for private Shapley-based valuation and payment.

Privacy guarantees for rankings depend on what is protected and who observes the scores.
\citet{xia2026rank} estimate scores and ranks while protecting each pairwise comparison under edge differential privacy.
In \textsc{PIVOTS}, each provider sends a locally private report to the buyer and computes its own score locally.
Disclosing these scores or a ranking of providers would require a separate privacy analysis.

\subsection{Locally Private Statistical Estimation}
\label{app:rw-local-estimation}

\citet{duchi2018minimax} develop information-theoretic lower-bound techniques for local privacy and characterize optimal rates for several estimation problems.
\citet{kairouz2016extremal} study the design of local randomizers for information-theoretic utility criteria.
\citet{wang2017frequency} develop frequency-estimation protocols based on optimized unary encoding and local hashing, and \citet{acharya2019hadamard} introduce Hadamard Response for distribution estimation with low communication cost.

\citet{berrett2021consistent} construct universally consistent regression and classification procedures from privatized partition statistics.
\citet{gyorfi2025rate} analyze a partition-based private regression estimator and establish matching rates under their nonparametric assumptions.
For regression, \citet{ma2023publictree} use public samples to choose a tree partition before fitting the model to private reports.
For classification, \citet{ma2024publicclassification} derive minimax rates when the class probabilities differ between the public and private samples.
Public unlabeled samples can also aid non-interactive estimation of generalized linear models \citep{wang2021publicglm}.
When auxiliary samples are themselves private, \citet{ma2026bandits} use them to guide exploration in contextual bandits under covariate shift.

The number of observations held by each provider also matters.
With several observations per user, \citet{zhao2024user} use private mean estimates for classification and regression, and \citet{ma2024sparse} select candidate variables before fitting a sparse model.
\citet{kent2026user} characterize how estimation rates depend on both the number of users and the number of observations per user.
Here each provider holds a single record, and its value depends on which other records lie near the buyer's validation points.

Private histograms also arise in data synthesis.
\citet{li2023marginals} analyze the accuracy of synthetic data generated from noisy marginals, and \citet{jia2026prada} combine marginal estimates with adversarial training in a Bayesian network.
In \textsc{PIVOTS}, the buyer reuses the same noisy cell counts across overlapping validation neighborhoods.
Lemma~\ref{lem:count-stability} shows why a given count error can have a larger effect on a record's value in a sparsely populated neighborhood.

\Needspace{5\baselineskip}
\subsection{Public Features, Partial Privacy, and Label Privacy}
\label{app:rw-public-features}

\citet{curmei2023matrix} use public item features in private matrix factorization.
\citet{krichene2024publicfeatures} study private learning with joined public and private features, including linear regression.
\citet{chua2024semisensitive} study ad prediction with semi-sensitive features.
\citet{shen2023partial} study classification with a designated private feature block and public labels.

A public sample supplies additional observations, whereas public features reveal selected coordinates of each candidate record.
\citet{ma2025semifeature} formalize this distinction for nonparametric regression under semi-feature LDP.
The extended analysis covers density estimation and classification as well as user-specific choices of private coordinates \citep{ma2026publicfeatures}.
In our semi-LDP protocol, the exact distance along public coordinates determines which private cell centers fall within the validation radius.

\citet{chaudhuri2011sample} study sample-complexity distinctions associated with label privacy.
\citet{ghazi2021label} develop randomized response using label priors for private deep learning, and \citet{malek2021antipodes} study Laplace-based Bayesian inference and a PATE-based approach.
\citet{ghazi2023regression} use randomized response on bins for regression, while \citet{badanidiyuru2023unbiased} develop unbiased label randomizers.
\citet{ghazi2024labeldppro} use public-feature projections in a central-DP training procedure, and \citet{zhao2025vector} study vector approximation under label privacy.

\citet{wang2019sparse} contrast sparse regression with private features and responses against regression with only private responses.
\citet{xu2023locallabel} study binary classification under local label privacy using randomized response.
\citet{zhao2025limits} establish theoretical limits for label-private nonparametric classification and regression in both local and central models.
\citet{busafekete2023release} examine label privacy in private training-data release and the role of feature--label dependence.

\begingroup

\ifdefined\hypersetup
  \hypersetup{citecolor=black, linkcolor=black, urlcolor=black}
\fi

\subsection{{Incentives, Verification, and Robustness}}
\label{app:rw-incentives-verification}

\citet{prelec2004bayesian} introduces a Bayesian truth serum for eliciting subjective information.
\citet{miller2005eliciting} develop peer-prediction mechanisms for truthful feedback.
\citet{jurca2009mechanisms} analyze reward mechanisms for truthful reporting under different collusion scenarios.
\citet{ghosh2014buying} study differentially private peer prediction for acquiring unverifiable information from privacy-sensitive agents.
\citet{kong2019information} develop information-theoretic payment rules based on mutual information between reports.
\citet{chen2020truthful} study truthful data acquisition using peer prediction.
\citet{gao2019incentivizing} study peer prediction and spot checking with limited access to ground-truth evaluations.

\citet{corrigan2017prio} use secret-shared non-interactive proofs to validate encoded client submissions in private aggregation.
\citet{kato2021preventing} develop verifiable local randomization mechanisms against output manipulation.
\citet{davidow2023transactions} study privacy-preserving transactions with verifiable local randomization.
\citet{bellclark2026verity} develop verifiable LDP protocols against report manipulation, including an authenticated-input variant.

\citet{li2023martfl} combine quality-aware aggregation with zero-knowledge verification in a federated data marketplace.
\citet{wong2026privade} study private data evaluation using secure computation and random audits based on zero-knowledge proofs.
\citet{liu2026enabling} propose zero-knowledge verification of claimed Gradient Shapley scores.
\citet{wang2026zkvalue} develop a zero-knowledge system for verifying data valuations computed by a marketplace operator.

Corruption can occur in the underlying records or in the reports sent to the server.
\citet{li2023robustldp} study minimax estimation under Huber contamination and local privacy.
Our detection experiments ask whether low valuations identify records corrupted before privatization.
\citet{cheu2021manipulation} analyze manipulation attacks against local differential privacy protocols.
\citet{cao2021poisoning} study poisoning attacks against locally private frequency estimation and heavy-hitter identification.
\citet{huang2024ldpguard} estimate fake-user proportions and mitigate poisoning attacks in locally private frequency estimation.
\citet{li2025mitigating} study malicious-report detection, attack-pattern identification, and recovery of corrupted frequency estimates.
\citet{zhao2025attackagnostic} develop robust local differential privacy protocols for frequency and mean estimation under adversarial reports.

\par
\endgroup
\end{document}